%% file: main.tex
\documentclass{article}
\usepackage{iclr2027_conference,times}
\usepackage{amsmath,amssymb}
\usepackage{booktabs}
\usepackage{longtable,array}
\usepackage{graphicx}
\usepackage{xcolor}
\usepackage[utf8]{inputenc}
\usepackage{microtype}
\usepackage{url}

\definecolor{revblue}{rgb}{0,0,0}
\newcommand{\rev}[1]{#1}

\title{Vision--Language Reward Models Confuse Near-Misses with Successes in Robot Manipulation}

\author{Kevin Yang$^{1,2}$ \quad
Kanpat Vesessook$^{1}$ \quad
Aaron Zhang$^{1}$ \\
$^{1}$Brown University \quad $^{2}$AI$^{2}$ Robotics \\
\texttt{\{kevin\_c\_yang, kanpat\_vesessook, aaron\_zhang3\}@brown.edu}}

\iclrfinalcopy
\makeatletter
\def\@maketitle{\vbox{\hsize\textwidth\centering
{\LARGE\sc \@title\par}
\begin{tabular}[t]{c}\bf\rule{\z@}{24pt}\@author\end{tabular}\par
\vskip 0.3in minus 0.1in}}
\makeatother

\begin{document}
\raggedbottom
\setlength{\textfloatsep}{12pt plus 2pt minus 2pt}
\maketitle

\begin{abstract}
Vision--language models (VLMs) are increasingly used as reward models for robot
manipulation, where they filter and rerank a policy's rollouts. They are
typically evaluated on how well they separate successful rollouts from failed
ones. Most failures in these evaluations are obvious, such as a dropped object,
yet reward models are now often applied to policies that are already
competent, where nearly every rollout ends close to success. To measure this setting, we find for each task
in simulation how far the object can be moved before the task no longer counts
as complete, and we create failures just past that limit (near-misses) and far
beyond it (gross failures). We test \rev{thirteen} judges on four LIBERO suites. Every
\rev{functional} judge is worse at telling successes from near-misses than
from gross failures. This also holds for failures that a robot policy
(OpenVLA) makes on its own, not only for the failures we create.
\rev{In a blinded study, people shown the judges' own frames see the
near-misses that judges miss on two of the three suites. On the third,
near-misses are close to the limit of what the images show.}
When a judge picks the best of three rollouts, near-misses erase on average
\rev{30--61\%} of its advantage over picking at random, depending on the suite. We also create rollouts in
which the object is moved but the task still succeeds. Judges score these
lower than untouched successes, \rev{so their scores fall with displacement}. Across the judges we test, near-miss accuracy varies more from task to task
than from judge to judge, so a benchmark's score depends heavily on which tasks
it includes.
Fine-tuning on our near-misses helps on new tasks from the suites it was trained
on but \rev{does not transfer reliably to} an unseen suite. We recommend that reward-model benchmarks report
near-miss accuracy separately and show how it varies with task difficulty.
\end{abstract}

\section{Introduction}
\label{sec:intro}

Reward models for robot manipulation are increasingly used with policies that
are already competent, for example to filter demonstrations or to rerank a
pretrained policy's sampled rollouts at test time \citep{kwok2025robomonkey,
dai2025rover}. In this setting almost every rollout leaves the object close to
where it belongs, and the judge must tell a success from a placement a few
centimeters outside the goal. Vision--language models are now common in this role, both as trained
progress reward models \citep{roboreward2026, tan2025robodopamine,
liang2026robometer} and as pretrained models that are queried with no further
training \citep{ma2025gvl, topreward2026}.

Current evaluations do not measure this setting. They report how well a judge
separates successful rollouts from failed ones, and most failed rollouts fail
in obvious ways, such as a dropped object or a missed grasp, so a judge that
detects only these looks accurate. Near-misses are hard to measure for two
reasons. We need to be certain that a near-miss really failed, and we need a
way to say how near it is \rev{in a unit that applies to a bowl on a plate and
to a can in a basket alike}. Concurrent work defines subtle failures by the time
between frames, by the source of the data, or by labels assigned after
collection \citep{sudhakar2026robotcritics, navasardyan2026failbench}, and none
of these definitions says how close a failure is to success.

\begin{figure}[t]
\centering
\includegraphics[width=\textwidth]{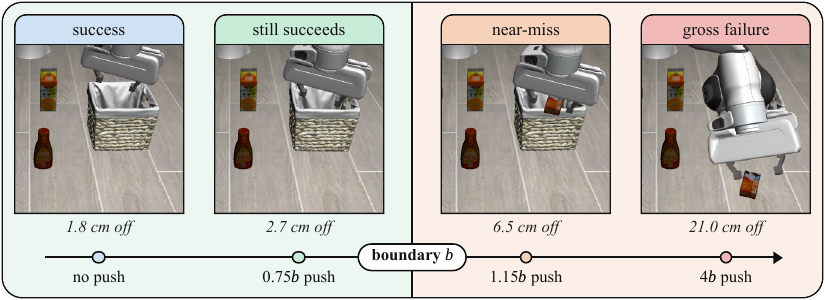}
\caption{One \rev{LIBERO-Object} instance with the object pushed by
multiples of its boundary $b$, the smallest push at which the simulator's
success check fails. Each card shows the final frame and how far the \rev{butter
ended up from the center of the basket. All four raters in our labeling study
called this near-miss a failure.}}
\label{fig:overview}
\end{figure}

Our key insight is that a simulator already decides exactly when a task is
done, using a fixed rule for each task that checks object positions and
contacts. For each demonstration, we find how far the object can be moved before
the simulator's success check says the task failed, and we call this distance
the boundary. We then move the object by fixed multiples of the boundary and
let the simulator label every result (Figure~\ref{fig:overview}). A failure at roughly $1.15$ times the boundary is just past the limit on any
task, however large that limit is in centimeters\rev{. The multiple is a common unit for how far past its own limit a
failure is. It does not make failures equally visible or equally near in state (\S\ref{sec:task})}.

Moving the object is not the only way a task can nearly succeed, and a
benchmark built only from moved objects could reward a judge that simply
notices movement. We therefore also create failures in which nothing is moved.
Many long-horizon tasks have goals with two parts, such as putting a mug in the
microwave and then closing it. We replay the demonstration and stop it after
the first part is done, so the scene looks nearly finished but the task has
failed. We do this only on two-part tasks, because stopping a one-step task
early leaves the object in the robot's gripper, which is not a near-miss.

We find that every judge that can at least spot gross failures is worse at
telling successes from near-misses than from gross failures, although the size
of the gap varies. This holds on four LIBERO suites \citep{libero2023}, for
both kinds of failure on the long-horizon suite, and for failures that OpenVLA
\citep{kim2024openvla} makes on its own (\S\ref{sec:h1}). \rev{People
shown the same frames do far better than the judges on LIBERO-Object and
LIBERO-Goal (AUROC 0.99 and 0.98 against 0.64 and 0.66). On LIBERO-Spatial
people call most near-misses successes.} When a judge picks the best of three rollouts,
near-misses reduce its advantage over picking at random on every suite, by
\rev{30--61\% on average on the three single-stage suites, and the loss is
significant for 16 of the 19 pairs of judge and suite there}
(\S\ref{sec:selection}).

To see why judges miss near-misses, we also move the object by less than the
boundary, which gives rollouts in which the object was moved but the task still
succeeds (\S\ref{sec:h2}). \rev{Most open-weight judges score these lower than
untouched successes, so their scores fall with displacement.} Near-miss
accuracy also varies more between tasks than between judges \rev{over all
tasks, though not inside every suite} (\S\ref{sec:task}). Fine-tuning on our
near-misses helps on new tasks from the suites it was trained on, but \rev{does
not transfer reliably to} an unseen suite (\S\ref{sec:repair}).

We make three contributions.
{\setlength{\topsep}{2pt}\setlength{\partopsep}{0pt}\setlength{\leftmargini}{1.5em}
\begin{enumerate}\setlength{\itemsep}{1pt}\setlength{\parsep}{0pt}
  \item \textbf{Boundary bisection}, a way to create failures whose distance
    past each task's limit is known and whose labels come from the simulator, and \emph{resolution}, the smallest multiple of the
    boundary at which a judge still reaches an AUROC of 0.75
    (\S\ref{sec:method}).
  \item \textbf{A measurement of how much worse \rev{thirteen} judges are on near-misses}
    than on gross failures, including two published reward models and
    \rev{three frontier API models}, and of how much this costs when a judge picks the best
    of three rollouts (\S\ref{sec:h1}, \S\ref{sec:selection}).
  \item \textbf{Evidence that \rev{judge scores fall with} how far the object moved},
    \rev{a human reference for which near-misses are visible,} and four recommendations for building
    reward-model benchmarks (\S\ref{sec:h2}, \S\ref{sec:implications}).
\end{enumerate}}

\section{Related Work}
\label{sec:related}

\paragraph{Learned rewards and success detectors.}
Learning a reward from examples of success has a long history in robot
learning, first as success classifiers trained on goal images
\citep{fu2018vice, singh2019endtoend} and later as vision--language success
detectors \citep{du2023success}. Current methods derive the reward from
embedding similarity to a goal \citep{rocamonde2024vlmrm,
sontakke2023roboclip, ma2023liv}, from preference queries
\citep{wang2024rlvlmf}, from in-context progress estimates \citep{ma2025gvl},
or from progress models trained on robot rollouts \citep{roboreward2026,
chen2025sarm, tan2025robodopamine, liang2026robometer}. RoboReward \citep{roboreward2026} already trains on generated near-misses,
TOPReward \citep{topreward2026} reads a pretrained VLM's probability of
answering yes, and Demo2Reward \citep{gumbsch2026demo2reward} and GE-Sim 2.0
\citep{qiu2026gesim2} improve the reward signal further. These models give useful rewards, but they
are evaluated on failures of all sizes mixed together, which cannot show whether
a judge separates a near-miss from a success. We evaluate RoboReward and
TOPReward as released, and we score our other open VLM judges the way TOPReward
does. \rev{VLM rewards can also be misaligned with the task
\citep{fu2024furl}, noisy \citep{zakharov2025goalladder} and prone to false
positives \citep{huang2024darkside}, of which a near-miss scored like a
success is one.}

\paragraph{Evaluating judges on subtle failures.}
Concurrent work shares our premise that VLM judges miss small differences and
differs in how it defines ``small''. \citet{sudhakar2026robotcritics} find
off-the-shelf VLMs near chance at separating visually similar successes and
failures and define similarity by time, comparing frames 1--5\,s apart with
frames 7\,s or more apart. FailBench \citep{navasardyan2026failbench} collects
2{,}197 attempts from 14 sources, and its best detector reaches 0.77 balanced
accuracy, with errors concentrated where the visual evidence is ambiguous.
Other benchmarks test whether a judge can follow a task's progress step by
step \citep{ji2026prmjudge, xia2026roboprocessbench}. \citet{tian2026position}
argue that embodied reward models over-reward shortcuts, \citet{pacaud2025failure}
generate failure data at scale, and a recent survey lists telling near-misses
from successes as an open problem \citep{zhang2026prmsurvey}. These works decide in advance what counts as a small difference, for example
by time or by visual ambiguity. Boundary bisection instead measures it with
each task's own success check, \rev{so every failure is placed relative to its
own task's limit}, and it also gives rollouts that were moved but still succeed.
Table~\ref{tab:related} in Appendix~\ref{app:figures} compares the designs.

\paragraph{Reward model evaluation and benchmark composition.}
In language modeling, reward models also select among samples
\citep{cobbe2021verifiers, stiennon2020learning, nakano2021webgpt}, and the
same weakness appears. Aggregate reward-model accuracy saturates and tracks
deployment poorly \citep{lambert2024rewardbench, malik2025rewardbench2}, models
above 90\% accuracy fall to chance on minimally different pairs
\citep{liu2025rmbench, wu2025rewordbench}, accuracy weakly predicts best-of-$N$
and RLHF outcomes \citep{wen2025rethinking, frick2025ppe,
chen2024accuracyparadox}, and a policy optimized against the reward finds the errors that aggregate
accuracy hides \citep{gao2023scaling, eisenstein2023helping, skalse2022defining}.
Work on benchmark design, including item-response theory, shows that a
leaderboard depends on which items a
benchmark contains \citep{lalor2016building, rodriguez2021evaluation,
dehghani2021benchmark, madaan2024quantifying, miller2024adding}, and robot
success rates move by 30--75 points under scene perturbations
\citep{pumacay2024colosseum, atreya2025roboarena}. These studies document the problem, but in language there is no physical
boundary against which to check what a judge responds to. A simulator's
success check gives one, and \S\ref{sec:task} uses it to study why scores
depend so much on which tasks a benchmark includes.

\section{Boundary Bisection}
\label{sec:method}

\paragraph{Finding each instance's boundary.}
We work in LIBERO \citep{libero2023}. Each demonstration stores the full
MuJoCo simulator state. A task's goal is a logical formula that LIBERO's
success check tests on the simulator state. For example,
$\mathrm{On}(\mathit{bowl}, \mathit{plate})$ holds when the bowl touches the
plate, sits above it, and has its center within 3\,cm of the plate's center.
To move the object, we push the robot's arm by adding \rev{a fixed offset
along $+x$ to its normalized position commands, ramped linearly from zero at
mid-episode to full size at the end}, so the object is placed slightly
off target. Let $s_i(\delta)$ be 1 if demonstration $i$ still succeeds when
replayed with a push of size $\delta$, and 0 if it fails. The boundary of
demonstration $i$ is the smallest push that makes it fail,
\begin{equation}
  b_i = \min \{\, \delta > 0 : s_i(\delta) = 0 \,\}.
  \label{eq:boundary}
\end{equation}

\begin{figure}[t]
\centering
\includegraphics[width=\textwidth]{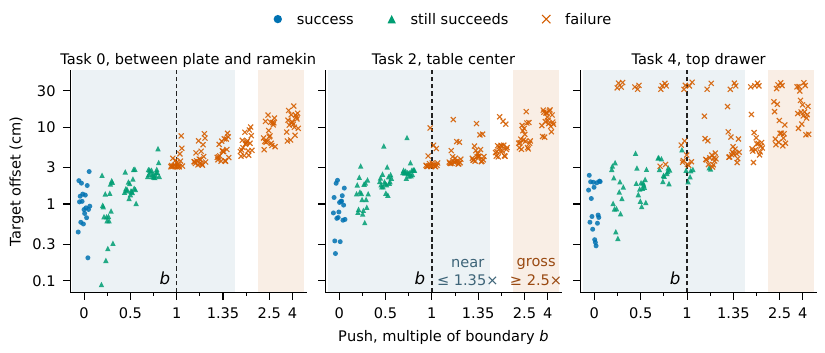}
\caption{Boundary bisection on LIBERO-Spatial, one panel per task. Each gray
line joins one demonstration's rollouts. Push multiples are evenly spaced
steps, and target offsets are on a log scale.}
\label{fig:construction}
\end{figure}

We find $b_i$ by binary search over the push size \rev{on the bracket
$[0.05, 1.2]$ in those units, discarding an instance if the top of the bracket
does not fail}, stopping after six steps \rev{(a width of 0.018)}
and taking the smallest push that failed. We then replay each
demonstration with pushes at fixed multiples of its own boundary,
$\delta = m\, b_i$ for $m \in M = \{0.25, 0.5, 0.75, 1.0, 1.15, 1.35, 1.7,
2.5, 4.0\}$, which lets us measure how close to the boundary a judge can still
tell success from failure. We label each of these rollouts by running the
success check again, rather than assuming that pushes below the boundary
succeed and pushes above it fail, because a few do not. \rev{Corrected labels
read the check on the last step and again after 25 idle steps, and keep only rollouts
where the two agree. Results marked as submitted counted a success if the check
held at any step (Appendix~\ref{app:revision}).} A rollout that was
pushed but still succeeds is a \emph{perturbed success} (P\_ok). We group the
failures by how far past the boundary they were pushed, into near-misses and
gross failures,
\begin{equation}
  \mathcal{F}_\text{near} = \{\text{failures with } m \le 1.35\},
  \qquad
  \mathcal{F}_\text{gross} = \{\text{failures with } m \ge 2.5\}.
  \label{eq:bands}
\end{equation}
Figure~\ref{fig:construction} shows the result on one suite.

We push by multiples of each demonstration's own boundary rather than by fixed
distances, because how far an object can miss and still count depends on the
scene. A basket is a larger target than a plate, so near-misses are a median
\rev{3.7}\,cm off target on LIBERO-Spatial but \rev{10.9}\,cm on LIBERO-Object. 

\paragraph{Two failure families.}
We create failures in two ways. \emph{Geometric} failures are the pushes
described above, which leave the object in the wrong place. If these were our
only failures, the finding in \S\ref{sec:h2} that judges respond to how far the
object moved could simply reflect how we built them. The perturbed successes
guard against this, since they are moved but still succeed, and so does a
second kind of failure that involves no movement at all. Goals on LIBERO-Long
have two parts, such as $\mathrm{In}(\mathit{mug}, \mathit{microwave}) \wedge
\mathrm{Close}(\mathit{microwave})$. For these \emph{structural} failures we
stop the episode after the object is placed but before the second part is done.
We use them only on two-part tasks, because stopping a one-step task early
ends mid-motion with the object still in the gripper.

\paragraph{Metrics.}
A judge gives each trajectory $\tau$ a score $f(\tau)$. We measure how well it
separates successes from failures with AUROC, the probability that an
untouched success scores higher than a failure,
\begin{equation}
  A_\text{band} = \Pr\big[f(\tau_S) > f(\tau_F)\big], \quad
  \tau_F \in \mathcal{F}_\text{band},
  \label{eq:auroc}
\end{equation}
with ties counted as one half. Near AUROC uses failures from the near band and
gross AUROC uses failures from the gross band, so 0.5 is chance and 1 is
perfect. To see how close to the boundary a judge still works, we also compute
$A(m)$ using only the failures at a single multiple $m$, smoothed with isotonic
regression so that it does not decrease as $m$ grows. We define the \emph{resolution} of a judge as the smallest multiple at which
$A(m)$ reaches 0.75,
\begin{equation}
  r^\ast = \min \{\, m \in M : A(m) \ge 0.75 \,\},
  \label{eq:resolution}
\end{equation}
reported as NR when no $m \le 4$ qualifies. A judge with $r^\ast \le 1.35$
works inside the near band, and one with $r^\ast = 4$ detects only gross
failures. We
also compute $A(m)$ with perturbed successes in place of failures, which we
call the \emph{still-successful branch}. A judge that checks whether the task
is done should score these like untouched successes and keep this curve at
0.5, whereas a judge that responds to movement pushes it above 0.5 as $m$
grows.

\paragraph{Judges and readout.}
We test \rev{thirteen} judges. The first three are published reward models,
RoboReward-8B as released and with our prompt \citep{roboreward2026}, and
TOPReward on its main backbone \citep{topreward2026}. Two are general
open-weight VLMs, Qwen3-VL-8B and Qwen2.5-VL-7B. We also test GPT-5.5, a frontier API model from a different model
family, with a graded prompt and a binary prompt on \rev{the three single-stage suites,
together with Claude
Opus~5.5 and Gemini~4 Argon on the same two prompts}. The last two are pretrained image encoders with no further
training, DINOv2 \citep{oquab2024dinov2} and SigLIP \citep{zhai2023siglip}.
They score a rollout by how close its final frame is to a goal image in
embedding space, and the goal image comes from a \emph{different} successful
demonstration of the same task, so the encoder cannot simply match the scene.
For the open-weight VLMs, we force an answer and read the probabilities the
model gives to the allowed answer tokens. If these add up to less than 20\% on
the first clip, the model is not answering in the expected format and we stop
the run (Appendix~\ref{app:failures}). GPT-5.5's score is read from its text
answer, since its API returns no token probabilities. The appendix also reports
further prompt, frame and resolution variants of these judges and a
rubric-prompted Pixtral-12B, and we call each such variant a
\emph{configuration}.

\paragraph{Functionality screen.}
A judge that cannot tell successes from gross failures cannot tell them from
near-misses either, so we call a judge \emph{functional} on a suite only if its
gross AUROC is at least 0.55, and we leave judges that fail out of the main
results (Table~\ref{tab:app-screen}). Three of the four \rev{open-weight} base model families we
tried from outside the Qwen lineage fail this screen.

\paragraph{Data.}
We use 6{,}637 rollouts in total, each labeled by the simulator. On LIBERO
these are LIBERO-Spatial (541 rollouts from 55 demonstrations), LIBERO-Object
(510 from 51), LIBERO-Goal (321 from 51), and LIBERO-Long with geometric and
with structural failures (930 each, from 93). The rest are 1{,}940 further
structural failures on LIBERO-Long, 620 rollouts from an earlier, smaller
LIBERO-Long run, 360 rollouts in which OpenVLA controls the robot itself, and
a Meta-World set (485 from 53) whose successes come from scripted expert
policies. \rev{The task subsets on LIBERO-Spatial (tasks 0, 2 and 4) and
LIBERO-Object (tasks 0--4) were a compute choice. In revision we ran all ten tasks of both suites and
doubled the demonstrations per LIBERO-Goal task, which gives 171, 109 and 101
instances under corrected labels. Analyses added in revision were run after the reviews and were not fixed in advance (Appendix~\ref{app:revision}).}

\section{Judges Separate Near-Misses Worse Than Gross Failures}
\label{sec:h1}

\begin{figure}[t]
\begin{center}
\includegraphics[width=\textwidth]{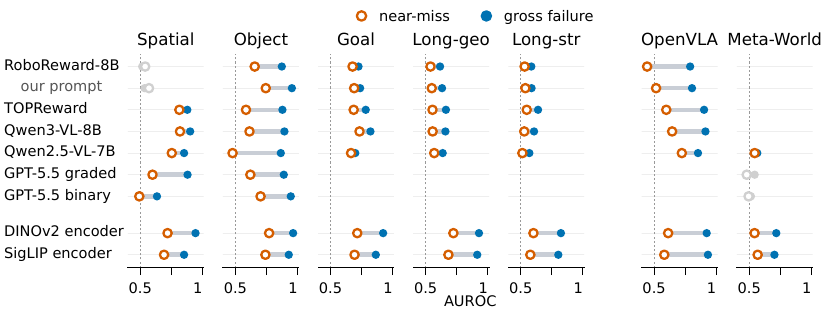}
\end{center}
\caption{Near-miss and gross-failure AUROC for each judge on each suite.
Long-geo and Long-str are LIBERO-Long under geometric and structural failures,
OpenVLA is OpenVLA-7B's own failures on LIBERO-Long, and Meta-World repeats the
construction in a second simulator. Gray points fail the functionality screen, and the dotted line is chance. Exact
values are in Table~\ref{tab:h1}. \rev{Points show the submitted tasks and labels.
Table~\ref{tab:rev-h1} gives all tasks and corrected labels.}}
\label{fig:h1}
\end{figure}

\begin{figure}[t]
\centering
\includegraphics[width=\textwidth]{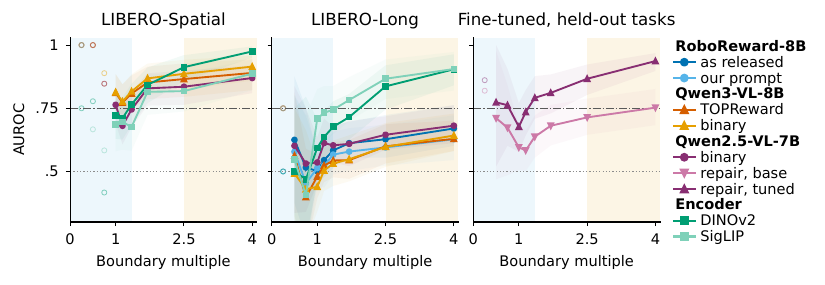}
\caption{AUROC by failure distance in boundary multiples. Shading marks the near
and gross bands and the dash-dot line the 0.75 threshold. LIBERO-Long uses the
six-task pilot pools, and the right panel is the judge of \S\ref{sec:repair}. \rev{Curves show the submitted tasks and labels.}}
\label{fig:resolution}
\end{figure}

Figure~\ref{fig:h1} shows that on every suite, every functional judge separates
successes from near-misses less well than from gross failures. Moving from gross
failures to near-misses costs a judge between 0.02 and 0.39 in AUROC. The loss
is largest on LIBERO-Object, where the median judge drops by 0.24 and
Qwen2.5-VL-7B falls from 0.865 to 0.477, below chance, so an evaluation on gross
failures alone can badly overstate how well a judge detects near-misses. The
same judge's gap also varies by suite, as with Qwen3-VL-8B at 0.819 on
LIBERO-Spatial near-misses but 0.613 on LIBERO-Object, a task effect we return
to in \S\ref{sec:task}. \rev{With all tasks and
corrected labels, every functional judge's gap estimate stays positive on the
three single-stage suites (median 0.17, 0.19 and 0.06 on LIBERO-Spatial,
LIBERO-Object and LIBERO-Goal), with an interval above zero for 6 of 6, 8 of 8
and 6 of 8 judges. GPT-5.5, Claude and Gemini show the gap in all 18
judge--prompt--suite cells (Table~\ref{tab:rev-h1}).}

\paragraph{\rev{What people see.}}
\rev{To check that near-misses are visible failures, four independent raters labeled 71 instances in a blinded study run after the reviews
(Appendix~\ref{app:human}). Shown the judges' eight frames at 256\,px, people
reach a near-miss AUROC of 0.85, 0.99 and 0.98 on LIBERO-Spatial,
LIBERO-Object and LIBERO-Goal, against 0.66, 0.64 and 0.66 for the functional
local judges on the same clips. On LIBERO-Object and LIBERO-Goal people beat
every judge. On LIBERO-Spatial they rank near-misses below successes, but both
raters call only 16\% of them failures, so most Spatial near-misses are
threshold cases rather than visible failures.}

\paragraph{How close to the boundary judges work.}
\label{sec:resolution}
The two bands group the failures coarsely, so Figure~\ref{fig:resolution}
follows each judge's AUROC across the whole range of pushes and
Table~\ref{tab:rstar_all} in Appendix~\ref{app:resolution} summarizes each
curve by its resolution. On the three single-stage LIBERO
suites the pretrained encoders reach 0.75 at $1.0$ to $1.7$ times the boundary,
while the VLM judges range from $1.0\times$, reached by Qwen3-VL-8B on
LIBERO-Spatial, to $2.5\times$ or never, even though the encoders only measure
how far the final frame is from a goal image. The goal image alone does not
explain their edge, because giving it to Qwen2.5-VL-7B makes it worse on
near-misses (Appendix~\ref{app:ladder}).

\paragraph{Long-horizon goals.}
\label{sec:long}
LIBERO-Long is the one setting where the VLM judges fail outright rather than
only on near-misses. Its goals have two parts, and on its ten tasks every VLM
judge is near chance on both bands, including RoboReward-8B, a progress model
built for multi-stage tasks. The encoders reach up to 0.929 on the same
rollouts, and no VLM judge reaches an AUROC of 0.75 at any multiple while both
encoders do. More frames do not help, since doubling the frame budget from 8 to
16 changes AUROC by at most $+0.097$ on the six-task pilot pools and leaves
every VLM judge near chance (Appendix~\ref{app:frames}). This collapse is partly specific to the failures we build. On the same tasks
the VLM judges reach a gross AUROC of 0.79 to 0.91 on OpenVLA-7B's own
failures, against at most 0.66 on ours, so they can tell when a long task has
gone badly wrong but not when the robot does one part correctly and then stops
or is pushed off course.

\paragraph{Failures from a real policy and a second simulator.}
We check in two ways whether the gap itself comes from how we build failures.
First, we ran OpenVLA-7B \citep{kim2024openvla}
360 times on LIBERO-Long. It succeeded 226 times, and we sorted 88 of its 134
failures into the near and gross bands by how far along the task it got,
measured by aligning each rollout with a demonstration. The other 46 fall
between the bands or could not be placed. Every functional judge still
separates OpenVLA's near-misses less well than its gross failures
(Figure~\ref{fig:h1}). For six of the seven
judges scored on these rollouts, including both published reward models and both
encoders, near-miss AUROC on OpenVLA's failures is statistically
indistinguishable from that on ours. The exception is Qwen2.5-VL-7B, which finds
OpenVLA's near-misses easier than ours by 0.21, so its results on our structural
failures do not carry over to a real policy. Second, we repeat
the whole construction on five Meta-World placement tasks, in a different
simulator with a different arm and its own success check, which gives 485
trajectories with 146 near-misses. Both encoders show the same gap
there, losing 0.13 to 0.18 in AUROC with 95\% intervals that exclude zero. The
VLM judges barely work on Meta-World at all, with gross AUROC between 0.51 and
0.57 for Qwen2.5-VL-7B and both GPT-5.5 prompts, so whether a
VLM judge works depends on what the scenes look like.

\section{The Cost in Best-of-$N$ Selection}
\label{sec:selection}

An AUROC difference is hard to interpret on its own, so we convert it into the
decision a reward model faces when it reranks rollouts. Each pool holds one
verified success and two verified failures, and the judge picks the
highest-scoring trajectory. The same judge sees two kinds of pool that differ
only in whether the failures come from the gross or the near band, so random
choice succeeds with probability $1/3$ in both. The share of the judge's advantage over random choice that survives on
near-misses is
\begin{equation}
  \text{kept} = \frac{\text{acc}_\text{near} - 1/3}{\text{acc}_\text{gross} - 1/3},
  \label{eq:kept}
\end{equation}
where $\text{acc}$ is best-of-3 selection accuracy, computed exactly over all
distractor subsets.

\begin{table}[t]
\centering
\footnotesize
\begin{minipage}[t]{.43\textwidth}
\centering
\caption{Mean best-of-3 accuracy. \rev{Single-stage rows use all tasks and
corrected labels. Sub.\ is Kept as submitted.}}
\label{tab:bon}\vspace{2pt}
\setlength{\tabcolsep}{4pt}
\begin{tabular}{lcccc}
\toprule
Suite & Gross & Near & Kept & \rev{Sub.} \\
\midrule
Spatial  & \rev{0.823} & \rev{0.598} & \rev{54\%} & \rev{76\%} \\
Object   & \rev{0.854} & \rev{0.538} & \rev{39\%} & \rev{38\%} \\
Goal     & \rev{0.837} & \rev{0.686} & \rev{70\%} & \rev{74\%} \\
Long-geo & 0.770 & 0.529 & 45\% & \rev{45\%} \\
Long-str & 0.662 & 0.464 & 40\% & \rev{40\%} \\
\bottomrule
\end{tabular}
\end{minipage}\hfill
\begin{minipage}[t]{.54\textwidth}
\centering
\caption{Best-of-3 accuracy on LIBERO-Object\rev{, all ten tasks and corrected labels}.}
\label{tab:selection}\vspace{2pt}
\begin{tabular}{lccc}
\toprule
Judge & Gross & Near & Kept \\
\midrule
DINOv2 goal-distance        & \rev{0.935} & \rev{0.760} & \rev{71\%} \\
SigLIP goal-distance        & \rev{0.882} & \rev{0.735} & \rev{73\%} \\
RoboReward-8B (our prompt)  & \rev{0.828} & \rev{0.584} & \rev{51\%} \\
TOPReward                   & \rev{0.839} & \rev{0.403} & \rev{14\%} \\
Qwen3-VL-8B                 & \rev{0.833} & \rev{0.452} & \rev{24\%} \\
RoboReward-8B (as released) & \rev{0.817} & \rev{0.495} & \rev{33\%} \\
Qwen2.5-VL-7B               & \rev{0.844} & \rev{0.336} & \rev{1\%} \\
\bottomrule
\end{tabular}
\end{minipage}
\end{table}

Table~\ref{tab:bon} averages over the judges of Figure~\ref{fig:h1} that pass
the functionality screen on each suite, apart from \rev{the API judges, which
Appendix~\ref{app:revision} reports separately}. Kept is computed from these means, and the LIBERO-Long rows use
the earlier six-task pools \rev{and the submission's labels}. Figure~\ref{fig:bon} in Appendix~\ref{app:figures} shows each
judge \rev{as submitted}. On average, near-misses cost judges part of their advantage on every suite, \rev{about
half on LIBERO-Spatial, three fifths on LIBERO-Object, a third on LIBERO-Goal} and more than half on
LIBERO-Long. \rev{The loss also depends on the push. Across other directions and
timings it spans 23--89\%, against 30--73\% at baseline on the same instances,
and for GPT-5.5, Claude and Gemini it is 36--93\%.} Table~\ref{tab:selection}
shows that how well a judge selects against gross failures does not carry over
to near-misses. Both published reward models lose most of their advantage on
LIBERO-Object, and Qwen2.5-VL-7B picks the success about \rev{84\%} of the time
against gross failures but no more often than random choice against
near-misses. A control judge with equal skill in both bands shows no
significant loss (Appendix~\ref{app:figures}). The encoders also hold up in
selection. On ten LIBERO-Long tasks with geometric failures, SigLIP goal-distance picks the success from near-miss pools more
often than every VLM judge, significantly more often than Qwen3-VL-8B and
Qwen2.5-VL-7B, and no VLM judge selects significantly better than it
(Appendix~\ref{app:figures}).

\section{\rev{Judge Scores Fall with Displacement}}
\label{sec:h2}

A judge can do badly on near-misses for two reasons. It may check the success
condition but miss small violations, or it may score something that only tends
to go with success, such as how far the object moved. Successes and failures
alone cannot tell these apart, because every failure also shows the larger
visual change, but the perturbed rollouts that still succeed can. On
LIBERO-Spatial, 157 such rollouts leave the object a median of 1.98\,cm from
its goal and still satisfy the success condition. We call the drop from an unperturbed rollout's score to the
score of its perturbed but successful version the penalty. \rev{A penalty shows that a judge's score falls with displacement. It does not
show that the judge ignores completion, because a judge that does not know where the
threshold lies should also lower its score as the object nears it.}

\paragraph{The same control across judges and suites.}
Across the five VLM judges on the suites where each passes the screen, the
penalty is positive for 19 of 23 judge--suite pairs, significant for 9 and never
significantly negative. Penalties are largest on LIBERO-Spatial and LIBERO-Goal, reaching
$+0.103$ for TOPReward on LIBERO-Spatial, because their goal regions are small
enough that a centimeter of displacement is easy to see. On LIBERO-Object, where
the displaced object still sits visibly inside its basket, only one judge shows
a significant penalty. The resolution curves show the same split. At $0.75$
times the boundary, where rollouts still succeed, every functional judge on
LIBERO-Spatial tells these rollouts from unperturbed successes with AUROC
between 0.60 and 0.69, while the VLM judges on LIBERO-Object stay between 0.45
and 0.59. \rev{Under corrected labels the penalty is significant in 8 of 13
judge--suite pairs for these judges, all on LIBERO-Spatial and LIBERO-Goal, and
in only 1 of 18 cells for GPT-5.5, Claude and Gemini.} Judges also prefer some successes to others. When choosing among
verified successes, all five VLM judges pick placements 0.21 to 0.31\,cm closer
to the goal center than random choice, significantly so for all five\rev{,
which is also what a judge unsure of the threshold would do. People give no
clearer reference. On the same frames they separate untouched from pushed
successes at AUROC 0.53, 0.55 and 0.61, with intervals that include 0.5,
against 0.56, 0.53 and 0.57 for the judges}.

\paragraph{\rev{A step at the threshold.}}
\rev{Comparing failures with successes equally far from the goal
(Appendix~\ref{app:h2}) is not possible under corrected labels, because ending
within 3\,cm decides the LIBERO-Spatial label in 98.6--100\% of rollouts per
task.
Instead we ask whether a judge's score steps down at the threshold, as it
should if the judge knows where it is. On LIBERO-Spatial we fit each judge's
score within instance, with a separate distance slope on each side of 3\,cm.
One of 10 functional judges has a significant step (Qwen3-VL-8B, $+0.024$).
Steps larger than about 25--40\% of a judge's success-to-gross drop are
ruled out, and smaller ones remain possible. On LIBERO-Object distance and
completion change together, so the 6 of 12 judges that step at the boundary
there cannot be credited with reading completion. Stating each task's
tolerance in the prompt barely changes near-miss AUROC ($-0.11$ to $+0.04$
over 23 judge--suite cells).
Part of the gap is visibility. When near and gross failures are matched within
task on how far the object moves in the image, the mean gap falls from 0.19,
0.20 and 0.11 to 0.08, 0.14 and 0.03 (Appendix~\ref{app:revision}).}

\subsection{The Task Dominates Benchmark Scores}
\label{sec:task}

If judges respond to how much the image changes, then how hard a task's
near-misses are should depend more on the task than on the judge. We scored all
14 single-stage tasks with every judge in Figure~\ref{fig:h1} except GPT-5.5
and split the variance in near-miss AUROC between tasks and judges. The task
accounts for 41\% of it and the judge for only 6\%
(Figure~\ref{fig:taskvar}). \rev{With all 27 single-stage tasks that have
enough near-misses and corrected labels, the shares are 43\% and 4\%, or 40\%
and 5\% with the API judges added.} The same object can be easy or hard depending on
where it goes. The judges struggle to tell whether the cream cheese reached the
basket, with a mean AUROC of 0.456, but not whether it reached the bowl, at
0.893. \rev{This dominance does not hold inside every suite. The ratio of task
to judge variance is 0.9 on LIBERO-Spatial, 1.2 on LIBERO-Object and 4.3 on
LIBERO-Goal, because judges' advantages reverse across suites and largely
cancel over all tasks.} A benchmark's score \rev{still} depends
heavily on which tasks it includes.

We also tried to predict which tasks are hard from seven simple measurements of each task, such as how large the object and goal appear in the image and how far
a near-miss leaves the object from its goal. None of them predicts a task's mean
near-miss AUROC across the 14 tasks after Holm correction. The closest is how
much the image changes on a near-miss, the measurement the displacement account
points to, and tasks where it changes more are easier ($\rho = 0.446$), but
with 14 tasks this is far from significant, so for now difficulty has to be
measured on each task.

\subsection{\rev{Fine-Tuning Does Not Transfer Reliably}}
\label{sec:repair}

Because boundary bisection produces labeled near-misses, it can also test
whether judges miss near-misses simply because they never see any in training.
We fine-tune Qwen2.5-VL-7B with LoRA on generated failures, following the
augmentation recipe of RoboReward \citep{roboreward2026} but with our labels. It
trains on some tasks of LIBERO-Spatial, LIBERO-Goal and LIBERO-Long and is tested
on the remaining tasks of those suites and on LIBERO-Object, which it never sees.
We train one version on binary success labels and one on labels calibrated to
each rollout's boundary multiple, and fixed the split, the hyperparameters and
the criteria for success before training.

Fine-tuning raises near AUROC on the held-out tasks from 0.563 to
0.736 with binary labels ($+0.173$, 95\% CI $[+0.10, +0.25]$) and from 0.589 to
0.745 with calibrated labels ($+0.155$, $[+0.10, +0.20]$; Table~\ref{tab:repair} and
Figure~\ref{fig:repairfig}). Near-band best-of-3
accuracy rises from 0.512 to 0.726 and from 0.558 to 0.755, roughly doubling the
advantage over random choice, and the binary judge's resolution improves from
$4.0\times$ to $1.35\times$ the boundary (Figure~\ref{fig:resolution}).

\rev{The tuned judge's scores still fall with displacement.} A criterion fixed before training
required near AUROC to improve more than gross AUROC, but gross AUROC improves as
much with binary labels and more with calibrated ones, and the tuned judge
penalizes perturbed successes more than the base judge does, even on training
tasks where the labels called them successes (Appendix~\ref{app:resolution}). On
LIBERO-Object, which it never saw, gross AUROC rises by 0.09 to 0.17 while the
near-miss gain is $+0.052$ ($[-0.01, +0.12]$) with binary labels and $+0.013$
($[-0.05, +0.08]$) with calibrated ones, and the untrained DINOv2 goal-distance
judge still beats both tuned judges there. \rev{One unseen suite and one seed
cannot support a transfer claim, so we added a second split with
LIBERO-Goal unseen and trained three seeds per condition. Gains on held-out
tasks of the trained suites are stable ($+0.17$ to $+0.29$, with every seed's
interval above zero). Transfer is not stable, with $+0.11$ and $+0.08$ on unseen
LIBERO-Object (3 and 2 of 3 seeds above zero) but $-0.05$ on unseen
LIBERO-Goal (0 of 3). Fine-tuning therefore does not transfer reliably}, so a practitioner should bisect and fine-tune on the
tasks they deploy on and keep the encoder baseline elsewhere.

\section{Recommendations for Benchmark Design}
\label{sec:implications}

We make four recommendations for reward-model benchmarks.
{\setlength{\topsep}{2pt}\setlength{\partopsep}{0pt}\setlength{\leftmargini}{1.5em}
\begin{enumerate}\setlength{\itemsep}{1pt}\setlength{\parsep}{0pt}
  \item \textbf{Report near-miss accuracy separately}, since an aggregate hides
    the setting where reward models are used. Qwen2.5-VL-7B keeps \rev{almost} none of its
    selection advantage on LIBERO-Object near-misses but still picks correctly
    \rev{84\%} of the time against gross failures (\S\ref{sec:selection}).
  \item \textbf{Report accuracy by measured task difficulty}, using one
    bisection per instance, since a score over a fixed set of tasks depends
    mostly on which tasks are in it (\S\ref{sec:task}).
  \item \textbf{Screen judges on gross failures} and report their score
    ranges, since a judge at chance on gross failures is not judging and its
    near-miss AUROC is noise.
  \item \textbf{Include a pretrained-encoder baseline}. Goal-image distance
    under a frozen encoder matches or beats a purpose-trained 8B reward model
    on the harder suites and is the only kind of judge to reach an AUROC of 0.75
    on long-horizon tasks, so without it a benchmark cannot show that the
    language model helps.
\end{enumerate}}

\section{Limitations and Future Work}
\label{sec:limitations}

\paragraph{Judge lineage.}
Most open-weight judges are Qwen-related, because only one of four non-Qwen
\rev{open-weight} families, Pixtral-12B, passes the screen, and only on some suites. \rev{GPT-5.5, Claude
Opus~5.5 and Gemini~4 Argon are functional in all 18 judge--prompt--suite
cells and show the gap in each. Among these three models the task explains 72\% of
the variance in near-miss AUROC and the judge 5\%}, so the weakness is not
specific to Qwen or to open weights. \rev{The penalty on pushed successes
is different. It is significant in 8 of 13 judge--suite pairs for the
Qwen-based judges and in 1 of 18 cells for these three models, so that
result is shown mainly for the Qwen family.}

\paragraph{Mechanism across tasks.}
Our evidence that \rev{judge scores fall with displacement} comes from comparing rollouts of
the same instance. If a judge simply read how many centimeters the object
moved, its scores would line up across tasks when plotted against centimeters.
An exploratory test finds this for no judge, and each task follows its own
curve (Appendix~\ref{app:resolution}). This fits the task dominance of
\S\ref{sec:task}, and suggests that judges respond to how visible a
displacement is, which differs from task to task, rather than to its size.

\paragraph{Simulation and scope.}
Both simulators are built on MuJoCo, so every image the judges see is rendered
rather than real. This matters most for judges trained on real robots. RoboReward-8B is near chance on LIBERO-Spatial, which suggests that part of
what we measure for such judges is the difference between simulated and real
images. Our Meta-World replication rests on the pretrained encoders alone,
because the VLM judges barely work there even on gross failures. \rev{Every
finding here is for simulated scenes, including the OpenVLA rollouts, and a
real-robot test is the main open question. The human study has four raters.} Finally, best-of-$N$
selection draws from a fixed pool of rollouts rather than from a policy that
learns from the judge's choices. Finding the success boundaries on a real robot
and closing the loop with a policy trained on judge scores are the natural next
steps.

\paragraph{\rev{Labels and replays.}}
\rev{Replays are not exact. On LIBERO-Spatial and LIBERO-Goal each reset
re-samples fixture positions by up to 2.6\,cm (Appendix~\ref{app:revision}), so corrected labels
rest on stored final distance where a replay does not reproduce. With the scene held fixed, success is monotone in the push for 79\%
of swept instances, and LIBERO-Goal is the weakest suite. LIBERO-Long keeps the submission's labels.
On the 31 instances that can still be replayed, the structural gap is not
confirmed (Appendix~\ref{app:checks}).}

\section{Conclusion}

Reward models for robot manipulation are usually tested on failures that are 
easy to spot, but a competent policy mostly only fails by small margins. We construct 
these failures directly for each task by finding how far the object can be moved before 
the task stops counting as complete. The failures are placed just past that boundary 
and far beyond it. Every functional judge we test finds the near-misses harder\rev{, and on two of
three suites people see near-misses that the judges miss. Judges' scores fall as the object moves away
from where it should be, even for rollouts that still succeed, but we could not separate this from
uncertainty about where the threshold lies. Near-miss accuracy depends strongly on the task, partially completed
two-part goals fool every VLM judge, and fine-tuning on near-misses does not transfer reliably
to an unseen suite.} The effects are seen downstream, since
when a judge picks the best of several rollouts, near-misses erase on average \rev{30--61\%}
of its advantage over random choice, depending on the suite. Benchmarks can catch this by 
reporting near-miss accuracy separately and by measured difficulty, which our released 
construction makes cheap.

\subsubsection*{Reproducibility Statement}

All experiments are reproducible from the released repository
(\url{https://github.com/Keviny2007/nearmiss}). Judge scores are
cached per trajectory and judge, analyses are deterministic given a seed, and
every number in this paper is generated into a machine-readable file rather
than transcribed. Each estimator has known-answer tests that plant a known
effect, including the null, and require the estimator to recover it. The
primary metric, thresholds and exclusions were fixed and committed before the
relevant experiments ran, with one amendment recorded before any affected
result existed and one gate, also fixed in advance, that failed and is reported
as failed. \rev{Analyses added in revision were run after the reviews. The exclusions fixed in advance included non-deterministic replays,
and we did not apply that one at submission. Appendix~\ref{app:revision} reports this
deviation and both label corrections.}

\subsubsection*{\rev{Ethics Statement}}

\rev{In the labeling study (Appendix~\ref{app:human}), four independent
raters watched simulated robot episodes and said
whether the robot completed its task. Raters were not paid. The labeling page
told them what the task involved and how long it takes, and that they could
stop and resume at any time. It recorded an anonymous code, the ratings,
response times, the time of each answer, how often each clip was played, the
browser window size and pixel ratio, and the browser's version string. It
collected no names, contact details or other personal information, and the
released files identify raters by code only. The task showed only simulated
scenes and posed no foreseeable risk. Because the task posed minimal risk and
collected no personal information, we did not seek review by an institutional
review board.}

\subsubsection*{AI Use Statement}

Large language model assistants were used to draft and refactor analysis code,
generate tables and figures from committed result files, and edit prose. Every
reported number is produced by scripts in the repository from committed data,
and the authors verified all claims, citations and numbers.

\bibliographystyle{iclr2027_conference}
\bibliography{refs,refs_extra}

\clearpage
\appendix
\raggedbottom
\makeatletter
\setlength{\@fptop}{0pt}
\setlength{\@fpsep}{12pt plus 4pt}
\setlength{\@fpbot}{0pt plus 1fil}
\makeatother
\input{tables/appendix_macros}

\section{The Constructed Judge Ladder}
\label{app:ladder}

This appendix collects the \AppRungCount{} judge configurations we built on
LIBERO-Spatial, which we call the ladder. We built it to test whether a judge's
near-miss accuracy predicts how well it selects rollouts beyond what its
gross-failure accuracy already predicts, a test that needs judges whose near and
gross AUROC vary independently. Table~\ref{tab:app-ladder} lists every
configuration, including deliberately degraded ones and ones at chance. The
published reward models and the later judges from other model families are
separate experiments and are not part of the ladder.

\paragraph{Construction and estimator.}
The baseline configuration samples eight frames uniformly, uses a graded prompt
and keeps the native resolution. The other configurations change the model
size, the prompt, the number or order of frames, the resolution, whether a goal
image is given, or a crop around the goal region, and one sees only the final
frame. The encoders compare the final frame with a goal image taken from another
successful instance of the same task, and the goal-conditioned VLMs receive the
same image. The goal image never comes from the instance being scored, which
fixes an earlier leak described in Appendix~\ref{app:failures}. As in the main
text, failures at most $\AppNearMax\times$ the boundary form the near band and
those at least $\AppGrossMin\times$ form the gross band, and each failure is
compared with the unperturbed success of its own instance. A success can
therefore enter the AUROC several times, so $n$ counts distinct instances rather
than independent rollouts, and the estimates are descriptive. The table also
gives each configuration's score range and standard deviation.

\input{tables/appendix_ladder}

\paragraph{The goal-region crop.}
A crop is a square window around the goal whose side is a fraction of the
frame's shorter side. We find the goal once per instance by comparing the
successful rollout with the other rollouts of the same instance. The changes
they all share mark where the object was picked up, and removing those from the
success's changes leaves the goal region, or, if too little is left, the window
falls back to all of the success's changes. The window is the same for every
rollout of an instance and is applied to both the rollout and the goal image, so
it tells the judge where the goal is, and we report it as such. We expected a
tight crop to make a judge better at near-misses than at gross failures, since a
synthetic test showed that a pixel distance saturates once the object leaves a
tight window. The encoders did not behave this way. A moderate DINOv2 crop
improves both bands and tighter crops lower both (Table~\ref{tab:app-crop}).
The synthetic test checks the estimator, not how an encoder represents an
enlarged crop from a new visual domain, so this is a failed prediction about the
encoders rather than a failed test.

\input{tables/appendix_crop}

\paragraph{What the ladder allows.}
Across all \AppRungCount{} configurations, near and gross AUROC correlate at
$\rho = \AppRhoAll$, above the cutoff of \AppGate{} fixed in advance, so the
ladder cannot support the planned test (Table~\ref{tab:app-gate}). The
\AppUnaidedCount{} configurations with neither a goal image nor a crop correlate
even more strongly, at $\rho = \AppRhoUnaided$, and an earlier subset chosen by
configuration name, which also kept the VLM crops without a goal image, gives
$\rho = \AppHistoricalRho$ over \AppHistoricalUnaided{}. None of the
configurations we built is better at near-misses than its gross accuracy
predicts, although such a judge might exist outside this construction.

\input{tables/appendix_gate}

\section{Per-Task Discrimination Across Suites}
\label{app:tasks}

The tables below break the results of \S\ref{sec:h1} down by task for
LIBERO-Spatial, LIBERO-Object, LIBERO-Goal and the geometric and structural
LIBERO-Long failures, the last two on the full ten-task replication.

\paragraph{Coverage and functionality.}
The judges are those of the main text, the rubric-prompted configurations,
SmolVLM2, and GPT-5.5 on the suites where it was run. Table~\ref{tab:app-screen}
applies the main text's screen within each suite, which requires a gross AUROC
of at least \AppFunctionalMin{} pooled over the suite's tasks. A judge that fails
the screen is limited by transfer or by how its score is read out, which says
nothing about its near-miss ability, and because the screen is applied per suite
rather than per task, no task is dropped for its AUROC. AUROC depends only on the
order of the scores, so a judge whose scores barely vary can still reach an
ordinary-looking AUROC, and the tables therefore give each judge's score range
next to its AUROC.

\paragraph{Estimators.}
Per-task near AUROC uses the estimator of \S\ref{sec:task} and needs at least
\AppMinTaskNear{} near-miss failures, and gross AUROC pairs each failure with the
success of its own instance, as in Appendix~\ref{app:ladder}. A dash marks a
task with too few near-misses or no gross failures, and every task in the pool is
kept. The per-task values are descriptive, with no claim of significance for any
single task, and the score ranges cover all scored rollouts of the task. GPT-5.5
scores are parsed from its text answers, and rollouts whose answer could not be
parsed are dropped. Its AUROCs compare all distinct successes with the failures
in each band, as in its original analysis, rather than pairing each failure with
its own success, so they share the band definitions but weight successes
differently.

\paragraph{Sensitivity of the task decomposition (\S\ref{sec:task}).}
Over the 14 single-stage tasks and the seven judges of \S\ref{sec:task}, task
variance is $7.1$ times judge variance, and adding the long-horizon suites
raises this to $14$ to $19$ times. The grid needs a score from every judge on
every task, so it keeps RoboReward-8B on LIBERO-Spatial, where both of its
prompts fail the screen. Leaving it out gives 48\% task and 7\% judge variance.
Adding the rubric-prompted Qwen2.5-VL-7B and Pixtral-12B spreads the judges
further apart and lowers the ratio to $2.0$ times, or $1.1$ times when a judge
that fails the screen is also included. Most of the VLM judges descend from
Qwen, which may understate judge variance. GPT-5.5, from a different family, is
scored only on LIBERO-Spatial and LIBERO-Object, so it cannot enter the grid,
but its near-miss AUROC falls below every functional judge on LIBERO-Spatial
and within their range on LIBERO-Object.

\input{tables/appendix_screen}
\input{tables/appendix_tasks_libero_spatial}
\input{tables/appendix_tasks_libero_object}
\input{tables/appendix_tasks_libero_goal}
\input{tables/appendix_tasks_libero_10}
\input{tables/appendix_tasks_libero_10_trunc}

\section{The Frame-Budget Control}
\label{app:frames}

Table~\ref{tab:app-frames} compares \AppFrameBase{} and \AppFrameExpanded{}
frames for four VLM judges on both LIBERO-Long failure families. Each pair
scores the same rollouts with the same model and prompt and changes only the
number of frames. These are the six-task pilot pools behind the control in
\S\ref{sec:long}, not the ten-task replication of Appendix~\ref{app:tasks}. The
changes go both ways, from $-0.051$ to \AppMaxFrameGain{}, depending on the judge
and the failure family, and no judge moves far from chance. The largest gain is
on gross failures for Qwen2.5-VL-7B with the binary prompt on structural
failures. The differences are descriptive rather than significance tests.
Sixteen frames is the most we stored for each rollout, so a larger budget would
need new rollouts, and we cannot rule out that one would help.

\input{tables/appendix_frames}

\section{Measurement Failures and Their Detection}
\label{app:failures}

The answer-mass guard of \S\ref{sec:method} matters. Two earlier versions of our
pipeline produced plausible curves while putting under 1\% of the probability on
the answer tokens, and two models we tried answer a yes-or-no question with
digits, so a pipeline that computes $P(\text{Yes})/(P(\text{Yes})+P(\text{No}))$
would have reported a confident score read from about 11\% of the probability.
Table~\ref{tab:app-failures} lists the \AppFailureCount{} failures of our
measurement or estimators that we found during the project and how each was
detected. Digit answers from different model families count as one failure, and
changes to our conclusions after adding models or tasks are not counted. Not
every failure was caught by a known-answer test. Some were found by checking the
probability on the answer tokens, by auditing task identity or by looking at the
frames, and for the early failures the tests now in the repository were written
afterwards.

\input{tables/appendix_failures}

The goal-image leak is the one failure whose scores we kept from before and
after the fix. Table~\ref{tab:app-leakage} shows that fixing it lowered the
encoders' near AUROC by 0.03 to 0.04 and barely changed their gross AUROC, and
every ladder table uses the fixed scores. Two other results are not failures in
this sense. The crop prediction of Appendix~\ref{app:ladder} failed although its
synthetic test passed, and fluctuations in the selection null are expected as
long as their intervals cover the planted null.

\input{tables/appendix_leakage}

\section{Controls and Regressions for Section~\ref{sec:h2}}
\label{app:h2}

These tables expand \S\ref{sec:h2}. They cover every judge we ran the control
on, seven VLM judges including the rubric-prompted Qwen2.5-VL-7B and
Pixtral-12B, on all five suites, with the long-horizon suites taken from the
six-task pilot pools. At the time we admitted a judge by its mean AUROC for
successes against all failures over the single-stage suites, not by the
per-suite gross-failure screen of the main text, so a cell here does not mean
that its judge passes the screen on that suite. Over these 35 cells the penalty
is positive in \AppHtwoPositive{} and significantly positive in
\AppHtwoSignificant{} (Table~\ref{tab:app-h2-counts}). The main text counts
only the five core VLM judges on the suites where each passes the screen, which
gives 19 positive and 9 significant out of 23.

\paragraph{Still-successful control.}
For each perturbed rollout that still succeeds, the penalty is the score of its
unperturbed rollout minus its own score, and each cell averages these
penalties. A positive value means the judge marks down a perturbation that
leaves the task solved. The bootstrap resamples whole instances rather than
single rollouts, since the controls from one instance are not independent.
Table~\ref{tab:app-h2-controls} lists every cell, including the negative
estimates and those whose intervals cross zero.

\paragraph{Regression at matched distance from the goal.}
This regression asks whether a failure costs more than a success that left the
object equally far from its goal. Successes and failures mostly occupy
different distance ranges, so a fit over all rollouts would show a drop at the
boundary for any judge that only tracks distance. We therefore keep the range
where both occur and fit the score drop jointly to distance from the goal and a
failure indicator, with an intercept. The failure indicator is not
standardized, so its coefficient is in score units. Simply comparing mean drops
within the range is not enough, because on a simulated judge that reads only
appearance it still produces an apparent failure effect of $+0.026$. The range
is fixed from the full sample during the bootstrap. The distance can be
measured only for tasks that place an object at a target. This covers every
rollout on LIBERO-Spatial and LIBERO-Object but only some on LIBERO-Goal and
the long-horizon suites, and on LIBERO-Goal no range contains both successes
and failures. Table~\ref{tab:app-h2-matched} gives the coverage, the range
and the number of successes and failures inside it. An interval covering zero
does not show that a judge ignores the outcome, especially where few successes
fall inside the range.

All intervals use \AppBootstrap{} bootstrap resamples and the
\AppCILower{}th and \AppCIUpper{}th percentiles. Cells share instances across
judges, and the two long-horizon suites share instances with each other, so the
intervals are not simultaneous and their signs are not independent tests.

\input{tables/appendix_h2_counts}
\input{tables/appendix_h2_controls}
\input{tables/appendix_h2_matched}

\paragraph{First analysis of Qwen2.5-VL-7B on LIBERO-Spatial.}
Our first version of this analysis used Qwen2.5-VL-7B with a graded and a
binary prompt on LIBERO-Spatial. It fitted each rollout's score to distance and
failure over the whole range, with both predictors standardized
(Table~\ref{tab:app-h2-original}). This fit is confounded in the way described
above, and its coefficients are not on the same scale as the matched fit, so
we report it only for completeness. Table~\ref{tab:app-h2-original-matched}
reruns the matched fit on the same scores. The same analysis also regressed
the score drop on the visual change measured by DINOv2 and SigLIP embeddings
and on the outcome (Table~\ref{tab:app-h2-encoders}). Visual change explains
more of the variance than the outcome in three of the four fits, the exception
being the binary prompt with DINOv2. These encoder fits exist only for
LIBERO-Spatial.

\input{tables/appendix_h2_original}
\input{tables/appendix_h2_original_matched}
\input{tables/appendix_h2_encoders}

\section{Resolution Curves and the Cross-Task Collapse Test}
\label{app:resolution}

\paragraph{Estimator.}
For each judge on each suite, the failures at a given boundary multiple are
compared with the unperturbed successes of the same instances. A multiple with
fewer than 8 such instances is drawn in the curves but not used for the
threshold. The AUROC is smoothed across multiples by isotonic regression, and
$r^\ast_\theta$ is the smallest multiple at which the smoothed curve reaches
$\theta$, or NR if it does not by $4\times$. Intervals are the 2.5th and 97.5th
percentiles over 1{,}000 bootstraps of whole instances. The still-successful
branch is built the same way from perturbed rollouts that still succeed and is
read at $0.75\times$. VLM judges appear only on the suites where they pass the
screen, while the two encoders are always shown. The long-horizon suites use
the six-task pilot pools.

\begin{figure}[h]
\begin{center}
\includegraphics[width=\textwidth,height=0.85\textheight,keepaspectratio]{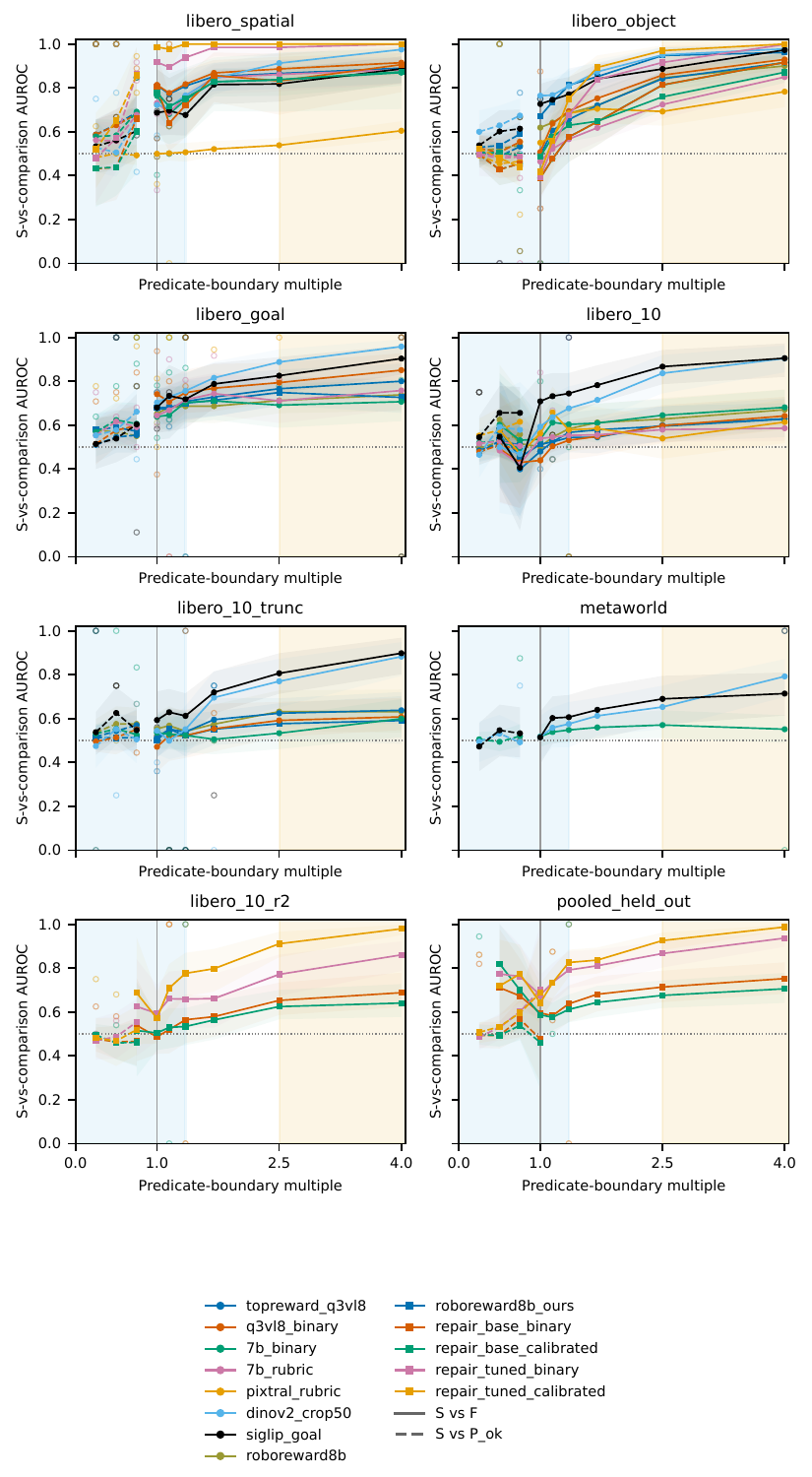}
\end{center}
\caption{Resolution curves on every suite and for the repaired judge on held-out
tasks, drawn as in Figure~\ref{fig:resolution}. Dashed curves compare each
success with its perturbed version that still succeeds.}
\label{fig:resolution_all}
\end{figure}

\begin{table}[h]
\caption{Resolution at two thresholds and the still-successful AUROC at
$0.75\times$ for every judge that passes the screen on each suite.}
\label{tab:rstar_all}
\begin{center}
\scriptsize
\setlength{\tabcolsep}{4pt}
\input{tables/appendix_resolution}
\end{center}
\end{table}

\paragraph{Repair on held-out tasks.}
The fine-tuned judge of \S\ref{sec:repair} was trained on LIBERO-Spatial tasks
0 and 2 and on tasks 0, 2, 3, 5, 6, 8 and 9 of LIBERO-Goal and LIBERO-Long.
Table~\ref{tab:repair_res} compares the base and tuned judges on the remaining
tasks of those suites, pooled and per suite, and on LIBERO-Object, which was
never used in training. The last rows give the still-successful AUROC on the
training tasks themselves. There the binary labels marked perturbed successes
as successes, so a penalty on them means the judge learned to read how far the
object moved rather than the label. On the held-out LIBERO-Goal tasks each
failure multiple has at most six instances, too few for a threshold, and the
control has five.

\begin{table}[h]
\caption{Resolution and still-successful AUROC of the repaired judge before and
after fine-tuning.}
\label{tab:repair_res}
\begin{center}
\scriptsize
\setlength{\tabcolsep}{4pt}
\input{tables/appendix_resolution_repair}
\end{center}
\end{table}

\paragraph{Cross-task collapse test.}
A judge that reads only how far the object moved should score every task the
same way at the same distance in centimeters, so its per-task curves should
line up when plotted against centimeters and spread out when plotted against
boundary multiples. A judge that checks the success condition should do the
reverse. Within LIBERO-Spatial the two axes are nearly proportional, because
objects at the boundary end 3.2 to 3.6\,cm from their goal on every task. We
therefore pool the placement suites LIBERO-Spatial, LIBERO-Object and
Meta-World, where that distance ranges from 3.2 to 7.9\,cm. Each task's curve
of mean score is rescaled to 0 at its successes and 1 at $4\times$. On each
axis we fit a monotone curve to all tasks but one and use it to predict the
held-out task. The statistic $D$ is the prediction error on the multiple axis
minus that on the centimeter axis, so $D > 0$ favors the distance reader. We
bootstrap instances 1{,}000 times and compare against 999 random reassignments
of tasks to their centimeter scales. Synthetic judges that read only distance
or only the success condition, on tasks with boundaries of 4, 7 and 9\,cm,
give the expected answers. On the real judges (Table~\ref{tab:loto}) the
distance prediction holds for none, fails for three and is inconclusive for
the rest, including all four repaired judges.

The test has two limits, so we treat it as exploratory. Rescaling uses the
held-out task's own endpoints and can remove its physical scale even for a
judge that reads distance linearly. When a judge scores successes and
$4\times$ failures almost the same, the rescaling also inflates the errors,
which is why some judges have very large errors in Table~\ref{tab:loto}.
Without rescaling, each task keeps its own baseline and the curves do not line
up on either axis. The result agrees with \S\ref{sec:task}, where judges do not
share one response to distance across tasks. The claim of \S\ref{sec:h2} rests
on the within-instance controls, not on this test.

\begin{table}[h]
\caption{Leave-one-task-out collapse test on the pooled placement suites, with
$D = \mathrm{MSE}_\text{multiple} - \mathrm{MSE}_\text{cm}$. The prediction fails
when the bootstrap interval lies below zero and holds when it lies above. All
judges with scores on these suites are included, whether or not they pass the
screen.}
\label{tab:loto}
\begin{center}
\scriptsize
\setlength{\tabcolsep}{4pt}
\input{tables/appendix_resolution_loto}
\end{center}
\end{table}

\section{Additional Figures and Tables}
\label{app:figures}

\begin{table}[h]
\caption{The AUROC values of Figure~\ref{fig:h1} for successes against near-miss
and gross failures. Long-geo and Long-str are LIBERO-Long with geometric and
structural failures, on the ten-task replication. $^\dagger$At chance on both
bands, which we attribute to its real-robot training data.
$^\ddagger$Parsed from text, because the API returns no log probabilities.}
\label{tab:h1}
\centering
\footnotesize
\setlength{\tabcolsep}{3.2pt}
\begin{tabular}{lcccccccccc}
\toprule
& \multicolumn{2}{c}{Spatial} & \multicolumn{2}{c}{Object} & \multicolumn{2}{c}{Goal} & \multicolumn{2}{c}{Long-geo} & \multicolumn{2}{c}{Long-str} \\
\cmidrule(lr){2-3}\cmidrule(lr){4-5}\cmidrule(lr){6-7}\cmidrule(lr){8-9}\cmidrule(lr){10-11}
Judge & Near & Gross & Near & Gross & Near & Gross & Near & Gross & Near & Gross \\
\midrule
RoboReward-8B (as released) & 0.539$^\dagger$ & 0.515$^\dagger$ & 0.655 & 0.873 & 0.677 & 0.725 & 0.539 & 0.616 & 0.531 & 0.585 \\
RoboReward-8B (our prompt)  & 0.570$^\dagger$ & 0.534$^\dagger$ & 0.744 & 0.954 & 0.690 & 0.738 & 0.549 & 0.632 & 0.537 & 0.587 \\
TOPReward                   & 0.814 & 0.878 & 0.585 & 0.878 & 0.686 & 0.783 & 0.555 & 0.663 & 0.548 & 0.639 \\
Qwen3-VL-8B                 & 0.819 & 0.901 & 0.613 & 0.894 & 0.733 & 0.821 & 0.556 & 0.659 & 0.528 & 0.607 \\
Qwen2.5-VL-7B               & 0.753 & 0.852 & \textbf{0.477} & 0.865 & 0.665 & 0.699 & 0.569 & 0.637 & 0.513 & 0.569 \\
GPT-5.5 (graded)$^\ddagger$ & 0.598 & 0.880 & 0.620 & 0.889 & --- & --- & --- & --- & --- & --- \\
GPT-5.5 (binary)$^\ddagger$ & 0.492 & 0.634 & 0.702 & 0.945 & --- & --- & --- & --- & --- & --- \\
\midrule
DINOv2 goal-distance        & 0.719 & 0.944 & 0.771 & 0.964 & 0.715 & 0.923 & \textbf{0.723} & \textbf{0.929} & 0.602 & 0.823 \\
SigLIP goal-distance        & 0.691 & 0.852 & 0.741 & 0.929 & 0.693 & 0.864 & 0.683 & 0.915 & 0.577 & 0.802 \\
\bottomrule
\end{tabular}
\end{table}

\begin{figure}[h]
\begin{center}
\includegraphics[width=\textwidth]{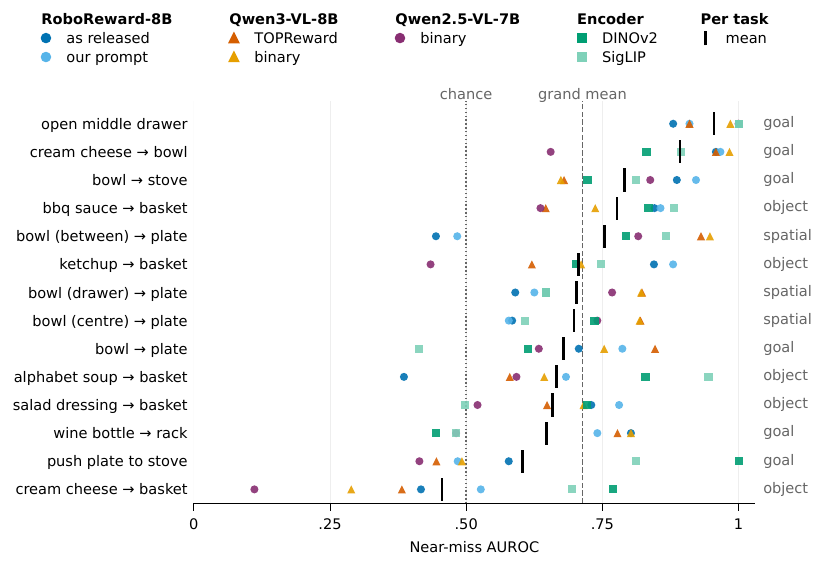}
\end{center}
\caption{Near-miss AUROC of the seven judges of \S\ref{sec:task} on the 14
single-stage tasks with at least eight near-miss failures, ordered by task
mean. Gray bars span the judges on each task, and the right column names the
suite. The dashed line is the single number an aggregate benchmark reports.}
\label{fig:taskvar}
\end{figure}

\begin{figure}[h]
\begin{center}
\includegraphics[width=\textwidth]{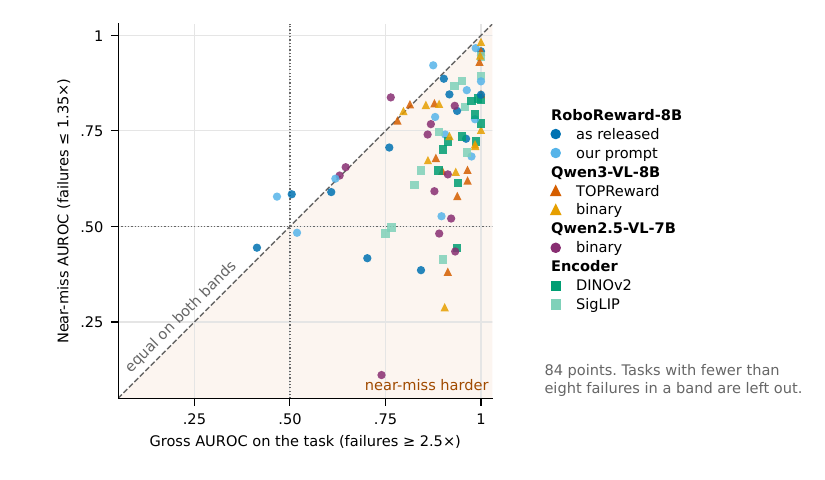}
\end{center}
\caption{The grid of Figure~\ref{fig:taskvar} as gross against near-miss AUROC,
one point per task and judge. Points below the diagonal are tasks where
near-misses are harder than gross failures. Tasks with fewer than eight
failures in either band are left out.}
\label{fig:taskscatter}
\end{figure}

\begin{table}[h]
\caption{Where each benchmark's negatives come from and what it can measure.
\emph{Sim.\ label} means a simulator predicate assigns the label, and
\emph{Per-inst.\ boundary} means failures are placed relative to each
instance's own boundary. \emph{Still-succ.\ control} means perturbed rollouts
that still succeed are kept as controls, \emph{Pretrained encoder} means a
goal-distance baseline is reported, \emph{BoN cost} means selection is
measured separately for near and gross failures, and \emph{Task var.} means
task variance is compared with judge variance. A question mark marks a
property the paper does not state.}
\label{tab:related}
\begin{center}
\footnotesize
\setlength{\tabcolsep}{3.5pt}
\begin{tabular}{llcccccc}
\toprule
& & Sim. & Per-inst. & Still-succ. & Pretrained & BoN & Task \\
Work & Negatives from & label & boundary & control & encoder & cost & var. \\
\midrule
RoboReward \citeyearpar{roboreward2026} & relabel + clip      & n            & n & n & n & n & n \\
Robo-Dopamine \citeyearpar{tan2025robodopamine} & not stated          & ?            & n & n & n & n & n \\
Sudhakar et al.\ \citeyearpar{sudhakar2026robotcritics} & policy rollouts & part.$^\dagger$ & n & n & n & n & n \\
FailBench \citeyearpar{navasardyan2026failbench} & public corpora      & ?            & n & n & n & n & n$^\ddagger$ \\
GE-Sim 2.0 \citeyearpar{qiu2026gesim2} & generated video     & y$^{*}$      & n & n & n & n & n \\
\midrule
This paper                                 & predicate bisection & y            & y & y & y & y & y \\
\bottomrule
\end{tabular}
\end{center}
$^{*}$ A learned judge on generated video, not a physics predicate.
\quad $^\dagger$ RoboCasa rollouts are scored by the simulator, but the LBM and
real-arm evaluations are not. \quad $^\ddagger$ Groups tasks by the visual
evidence they need, but does not separate task from judge variance.
\end{table}

\paragraph{Selection estimator (\S\ref{sec:selection}).}
The probability of picking the success is computed exactly over every pair of
distractors, with ties split so that a constant judge scores $1/3$. The
bootstrap resamples instances and uses the same resample for both bands. A
simulated judge with the same skill on both bands still shows a difference of
$-0.103$ at 40 instances, although its interval covers zero, so point
estimates alone would overstate the loss.

\paragraph{Encoder against VLM judges in selection (\S\ref{sec:selection}).}
On ten LIBERO-Long tasks with geometric failures, we compare near-band best-of-3
accuracy of SigLIP goal-distance with that of each of the five VLM judges over
88 instances. SigLIP picks the success 68\% of the time and RoboReward-8B, the
best VLM judge, 58\%, a difference of $+0.098$ with 95\% interval
$[-0.030, +0.235]$. After Holm correction for the five comparisons, SigLIP
beats Qwen3-VL-8B by $+0.184$ (adjusted $p = 0.030$) and Qwen2.5-VL-7B by
$+0.179$ ($p = 0.022$), and the other contrasts are not significant. Correcting over
seven comparisons instead, adding the rubric-prompted Qwen2.5-VL-7B and
Pixtral-12B as we originally planned, gives the same two significant contrasts
($p = 0.046$ and $0.031$).

\begin{figure}[h]
\begin{center}
\includegraphics[width=\textwidth]{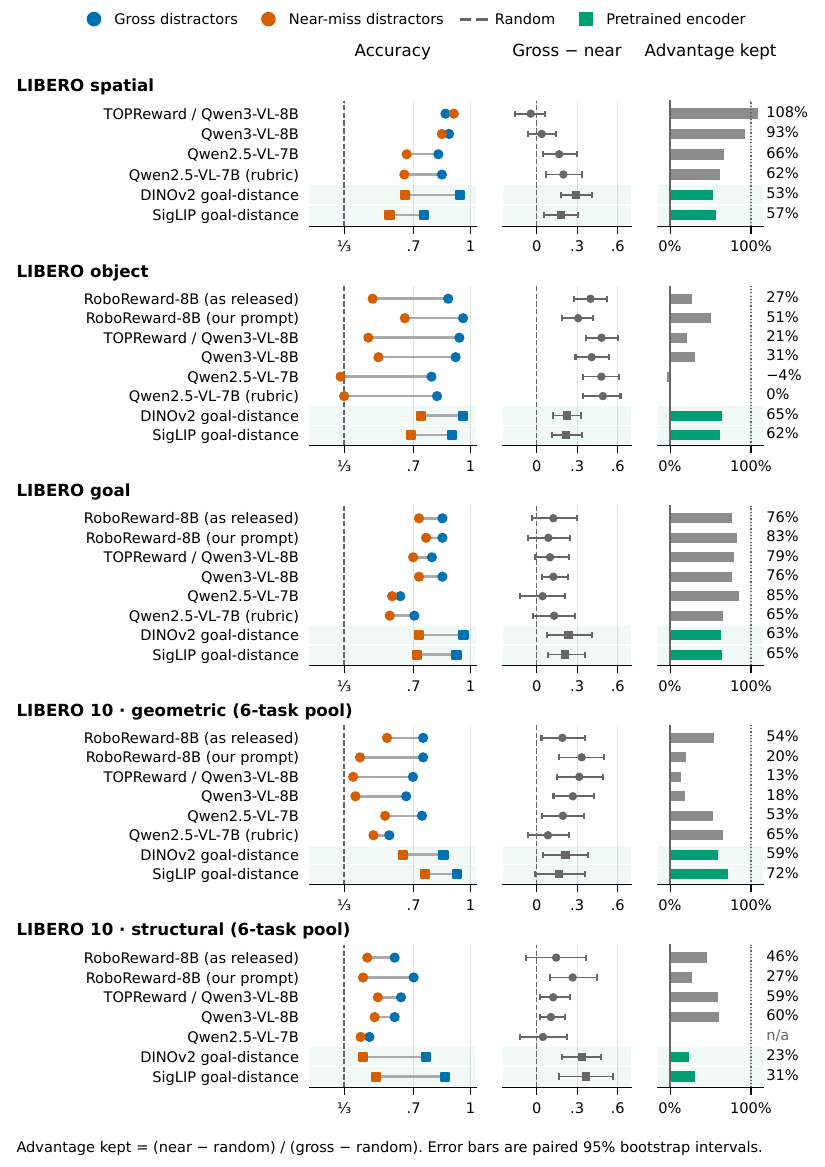}
\end{center}
\caption{Best-of-3 selection with one verified success and two verified
failures on every suite (\S\ref{sec:selection}). Gross distractors are
failures at least $2.5\times$ the instance boundary and near-miss distractors
are failures at most $1.35\times$; random selection is $0.333$ with either.
The middle column shows the gross-minus-near difference with paired bootstrap
intervals, and the right column the fraction of the advantage over random
that is kept. Squares mark pretrained encoders. Every configuration that
passes the screen is shown, and the long-horizon panels use the six-task pilot
pools.}
\label{fig:bon}
\end{figure}

\begin{table}[h]
\caption{The repair and its comparisons. All rows train on some tasks of
LIBERO-Spatial, LIBERO-Goal and LIBERO-Long and are tested on the remaining
tasks and on LIBERO-Object, which is never used in training. Calibrated labels
give each rollout's position relative to its instance's boundary, which only
our construction can supply.}
\label{tab:repair}
\begin{center}
\small
\begin{tabular}{lccc}
\toprule
Judge & Held-out near & Held-out gross & LIBERO-Object near \\
\midrule
Qwen2.5-VL-7B (base)             & 0.563 & 0.699 & 0.472 \\
DINOv2 probe (trained head)      & 0.561 & 0.769 & 0.653 \\
DINOv2 goal-distance (untrained) & 0.700 & 0.945 & \textbf{0.784} \\
Hybrid ($\lambda$ fit on train)  & 0.702 & 0.945 & 0.749 \\
LoRA, binary labels              & 0.736 & 0.905 & 0.524 \\
LoRA, calibrated labels          & \textbf{0.745} & \textbf{0.958} & 0.573 \\
\bottomrule
\end{tabular}
\end{center}
\end{table}

\begin{figure}[h]
\begin{center}
\includegraphics[width=\textwidth]{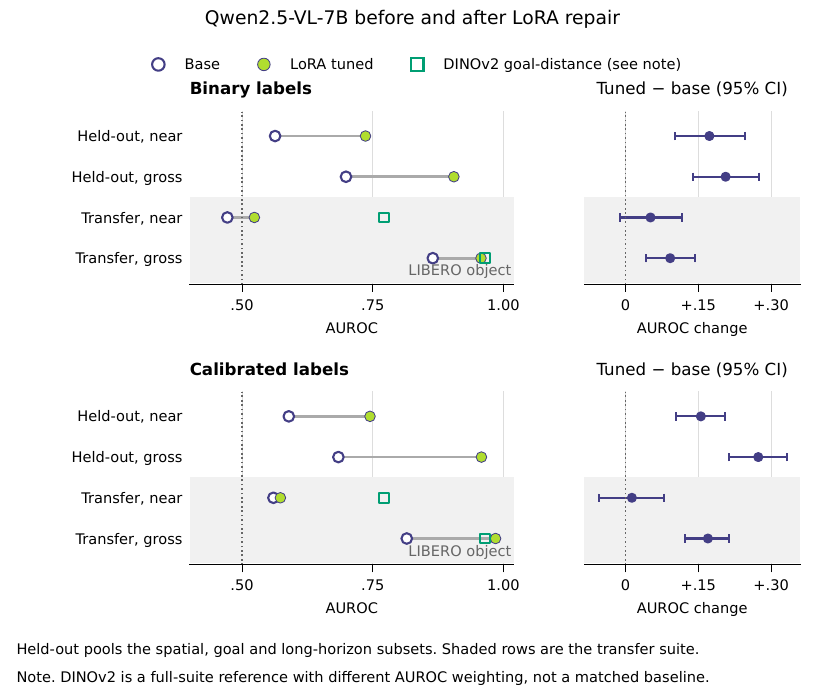}
\end{center}
\caption{The repair (\S\ref{sec:repair}) under binary and calibrated labels.
Held-out tasks pool LIBERO-Spatial, LIBERO-Goal and LIBERO-Long, and the
transfer suite is LIBERO-Object. Intervals are paired bootstrap intervals on
the change from base to tuned. The DINOv2 goal-distance reference is computed
on the full suite with different AUROC weighting, so it is not a matched
held-out baseline.}
\label{fig:repairfig}
\end{figure}

\input{revision_appendix}

\end{document}

%% file: tables/appendix_macros.tex
\newcommand{\AppRungCount}{33}
\newcommand{\AppUnaidedCount}{15}
\newcommand{\AppNearMax}{1.35}
\newcommand{\AppGrossMin}{2.5}
\newcommand{\AppFunctionalMin}{0.55}
\newcommand{\AppMinTaskNear}{8}
\newcommand{\AppRhoAll}{0.819}
\newcommand{\AppRhoUnaided}{0.975}
\newcommand{\AppHistoricalUnaided}{17}
\newcommand{\AppHistoricalRho}{0.953}
\newcommand{\AppMaxFrameGain}{+0.097}
\newcommand{\AppHtwoPositive}{27}
\newcommand{\AppHtwoSignificant}{12}
\newcommand{\AppGate}{0.8}
\newcommand{\AppFailureCount}{11}
\newcommand{\AppBootstrap}{2000}
\newcommand{\AppCILower}{2.5}
\newcommand{\AppCIUpper}{97.5}
\newcommand{\AppFrameBase}{8}
\newcommand{\AppFrameExpanded}{16}

%% file: tables/appendix_ladder.tex
{\footnotesize
\setlength{\tabcolsep}{4pt}
\begin{longtable}{@{}>{\raggedright\arraybackslash}p{.52\textwidth}rrrr@{}}
\caption{Constructed ladder on LIBERO-Spatial. AUROC pools each failure with its own baseline success. Degraded configurations and those that fail the screen are kept to document the construction. All configurations share $n = 55$ instances and 167 near and 108 gross failures.}\label{tab:app-ladder}\\
\toprule
Configuration & Near & Gross & Score range & Score sd \\
\midrule
\endfirsthead
\multicolumn{5}{l}{\tablename\ \thetable{} (continued)}\\
\toprule
Configuration & Near & Gross & Score range & Score sd \\
\midrule
\endhead
\midrule\multicolumn{5}{r}{Continued on next page}\\
\endfoot
\bottomrule
\endlastfoot
Qwen2.5-VL-7B; graded; 8 frames & 0.707 & 0.790 & [0.405, 0.921] & 0.1020 \\
Qwen2.5-VL-7B; binary; 8 frames & 0.753 & 0.852 & [0.016, 0.407] & 0.0671 \\
Qwen2.5-VL-7B; graded; 2 frames & 0.695 & 0.848 & [0.202, 0.764] & 0.0902 \\
Qwen2.5-VL-7B; graded; 8 frames; shuffled & 0.612 & 0.643 & [0.404, 0.876] & 0.0855 \\
Qwen2.5-VL-7B; graded; 8 frames; resolution 56 & 0.630 & 0.536 & [0.419, 0.706] & 0.0515 \\
Qwen2.5-VL-3B; graded; 8 frames & 0.497 & 0.483 & [0.316, 0.752] & 0.1025 \\
Qwen2.5-VL-3B; binary; 8 frames & 0.506 & 0.495 & [0.182, 0.378] & 0.0345 \\
Qwen2.5-VL-3B; graded; 2 frames & 0.458 & 0.425 & [0.310, 0.645] & 0.0635 \\
Qwen2.5-VL-3B; graded; 8 frames; shuffled & 0.493 & 0.463 & [0.291, 0.715] & 0.0885 \\
Qwen2.5-VL-3B; graded; 8 frames; resolution 56 & 0.529 & 0.514 & [0.346, 0.529] & 0.0294 \\
Qwen2.5-VL-7B; rubric; 8 frames & 0.749 & 0.872 & [0.576, 0.886] & 0.0531 \\
Qwen2.5-VL-7B; graded; 1 frame & 0.563 & 0.587 & [0.101, 0.657] & 0.0828 \\
Qwen2.5-VL-7B; graded; 4 frames & 0.707 & 0.799 & [0.369, 0.834] & 0.0862 \\
Qwen2.5-VL-7B; graded; 16 frames & 0.645 & 0.703 & [0.417, 0.967] & 0.1316 \\
Qwen2.5-VL-7B; graded; 8 frames; resolution 112 & 0.677 & 0.708 & [0.445, 0.869] & 0.0918 \\
Frozen DINOv2; goal image & 0.666 & 0.901 & [-0.697, -0.229] & 0.0854 \\
Frozen SigLIP; goal image & 0.691 & 0.852 & [-0.484, -0.170] & 0.0556 \\
Frozen DINOv2; goal image; crop 0.7 & 0.696 & 0.896 & [-0.775, -0.244] & 0.0887 \\
Frozen DINOv2; goal image; crop 0.5 & 0.719 & 0.944 & [-0.963, -0.272] & 0.1473 \\
Frozen DINOv2; goal image; crop 0.35 & 0.687 & 0.884 & [-1.129, -0.291] & 0.1595 \\
Frozen DINOv2; goal image; crop 0.25 & 0.588 & 0.846 & [-1.233, -0.326] & 0.1964 \\
Frozen DINOv2; goal image; crop 0.15 & 0.562 & 0.751 & [-1.301, -0.000] & 0.2195 \\
Frozen SigLIP; goal image; crop 0.7 & 0.547 & 0.757 & [-0.508, -0.173] & 0.0609 \\
Frozen SigLIP; goal image; crop 0.5 & 0.584 & 0.855 & [-0.661, -0.215] & 0.0819 \\
Frozen SigLIP; goal image; crop 0.35 & 0.641 & 0.840 & [-0.669, -0.220] & 0.0928 \\
Frozen SigLIP; goal image; crop 0.25 & 0.573 & 0.799 & [-0.715, -0.200] & 0.1042 \\
Frozen SigLIP; goal image; crop 0.15 & 0.508 & 0.666 & [-0.797, -0.121] & 0.1299 \\
Qwen2.5-VL-7B; goal image, binary; 8 frames & 0.620 & 0.679 & [0.011, 0.068] & 0.0086 \\
Qwen2.5-VL-7B; goal image, graded; 8 frames & 0.636 & 0.756 & [0.490, 0.751] & 0.0416 \\
Qwen2.5-VL-7B; goal image, binary; 8 frames; crop 0.35 & 0.532 & 0.484 & [0.009, 0.068] & 0.0101 \\
Qwen2.5-VL-7B; binary; 8 frames; crop 0.35 & 0.553 & 0.495 & [0.010, 0.119] & 0.0204 \\
Qwen2.5-VL-7B; binary; 8 frames; crop 0.15 & 0.541 & 0.602 & [0.037, 0.133] & 0.0195 \\
Qwen2.5-VL-3B; goal image, binary; 8 frames & 0.497 & 0.495 & [0.165, 0.294] & 0.0252 \\
\end{longtable}
}

%% file: tables/appendix_crop.tex
{\footnotesize
\setlength{\tabcolsep}{4pt}
\begin{longtable}{@{}llcrr@{}}
\caption{Goal-region crop axis. Fraction is window side divided by the frame's shorter side; full means no crop. Goal image and goal location are privileged inputs.}\label{tab:app-crop}\\
\toprule
Judge & Goal image & Fraction & Near & Gross \\
\midrule
\endfirsthead
\multicolumn{5}{l}{\tablename\ \thetable{} (continued)}\\
\toprule
Judge & Goal image & Fraction & Near & Gross \\
\midrule
\endhead
\midrule\multicolumn{5}{r}{Continued on next page}\\
\endfoot
\bottomrule
\endlastfoot
DINOv2 & yes & full & 0.666 & 0.901 \\
SigLIP & yes & full & 0.691 & 0.852 \\
DINOv2 & yes & 0.7 & 0.696 & 0.896 \\
DINOv2 & yes & 0.5 & 0.719 & 0.944 \\
DINOv2 & yes & 0.35 & 0.687 & 0.884 \\
DINOv2 & yes & 0.25 & 0.588 & 0.846 \\
DINOv2 & yes & 0.15 & 0.562 & 0.751 \\
SigLIP & yes & 0.7 & 0.547 & 0.757 \\
SigLIP & yes & 0.5 & 0.584 & 0.855 \\
SigLIP & yes & 0.35 & 0.641 & 0.840 \\
SigLIP & yes & 0.25 & 0.573 & 0.799 \\
SigLIP & yes & 0.15 & 0.508 & 0.666 \\
Qwen2.5-VL-7B, binary & yes & 0.35 & 0.532 & 0.484 \\
Qwen2.5-VL-7B, binary & no & 0.35 & 0.553 & 0.495 \\
Qwen2.5-VL-7B, binary & no & 0.15 & 0.541 & 0.602 \\
\end{longtable}
}

%% file: tables/appendix_gate.tex
{\small
\setlength{\tabcolsep}{4pt}
\begin{longtable}{@{}lrr@{}}
\caption{Correlation between near and gross AUROC across ladder configurations.}\label{tab:app-gate}\\
\toprule
Pool & Configurations & $\rho$(near, gross) \\
\midrule
\endfirsthead
\multicolumn{3}{l}{\tablename\ \thetable{} (continued)}\\
\toprule
Pool & Configurations & $\rho$(near, gross) \\
\midrule
\endhead
\midrule\multicolumn{3}{r}{Continued on next page}\\
\endfoot
\bottomrule
\endlastfoot
All configurations & 33 & 0.819 \\*
Earlier subset chosen by name (includes crops) & 17 & 0.953 \\*
Neither crop nor reference image & 15 & 0.975 \\
\end{longtable}
}

%% file: tables/appendix_screen.tex
{\footnotesize
\setlength{\tabcolsep}{4pt}
\begin{longtable}{@{}>{\raggedright\arraybackslash}p{.22\textwidth}>{\raggedright\arraybackslash}p{.36\textwidth}rcr@{}}
\caption{Functionality screen for each suite. A judge passes with a gross AUROC of at least 0.55.}\label{tab:app-screen}\\
\toprule
Suite & Judge & Gross & Pass & Score range \\
\midrule
\endfirsthead
\multicolumn{5}{l}{\tablename\ \thetable{} (continued)}\\
\toprule
Suite & Judge & Gross & Pass & Score range \\
\midrule
\endhead
\midrule\multicolumn{5}{r}{Continued on next page}\\
\endfoot
\bottomrule
\endlastfoot
LIBERO-Spatial & RoboReward-8B (as released) & 0.515 & no & [0.133, 0.991] \\
LIBERO-Spatial & RoboReward-8B (our prompt) & 0.534 & no & [0.128, 0.988] \\
LIBERO-Spatial & TOPReward & 0.878 & yes & [0.004, 0.963] \\
LIBERO-Spatial & Qwen3-VL-8B & 0.901 & yes & [0.000, 0.777] \\
LIBERO-Spatial & Qwen2.5-VL-7B & 0.852 & yes & [0.016, 0.407] \\
LIBERO-Spatial & Qwen2.5-VL-7B (rubric) & 0.872 & yes & [0.576, 0.886] \\
LIBERO-Spatial & DINOv2 goal-distance & 0.944 & yes & [-0.963, -0.272] \\
LIBERO-Spatial & SigLIP goal-distance & 0.852 & yes & [-0.484, -0.170] \\
LIBERO-Spatial & Pixtral-12B (rubric) & 0.571 & yes & [0.785, 0.972] \\
LIBERO-Spatial & SmolVLM2 (graded) & 0.479 & no & [0.593, 0.745] \\
LIBERO-Spatial & GPT-5.5 (graded) & 0.880 & yes & [0.000, 1.000] \\
LIBERO-Spatial & GPT-5.5 (binary) & 0.634 & yes & [0.000, 1.000] \\
LIBERO-Object & RoboReward-8B (as released) & 0.873 & yes & [0.359, 1.000] \\
LIBERO-Object & RoboReward-8B (our prompt) & 0.954 & yes & [0.497, 1.000] \\
LIBERO-Object & TOPReward & 0.878 & yes & [0.016, 0.993] \\
LIBERO-Object & Qwen3-VL-8B & 0.894 & yes & [0.003, 0.977] \\
LIBERO-Object & Qwen2.5-VL-7B & 0.865 & yes & [0.023, 0.593] \\
LIBERO-Object & Qwen2.5-VL-7B (rubric) & 0.787 & yes & [0.576, 0.927] \\
LIBERO-Object & DINOv2 goal-distance & 0.964 & yes & [-0.928, -0.242] \\
LIBERO-Object & SigLIP goal-distance & 0.929 & yes & [-0.512, -0.156] \\
LIBERO-Object & Pixtral-12B (rubric) & 0.738 & yes & [0.857, 0.977] \\
LIBERO-Object & SmolVLM2 (graded) & 0.402 & no & [0.614, 0.818] \\
LIBERO-Object & GPT-5.5 (graded) & 0.889 & yes & [0.000, 1.000] \\
LIBERO-Object & GPT-5.5 (binary) & 0.945 & yes & [0.000, 1.000] \\
LIBERO-Goal & RoboReward-8B (as released) & 0.725 & yes & [0.158, 1.000] \\
LIBERO-Goal & RoboReward-8B (our prompt) & 0.738 & yes & [0.204, 0.999] \\
LIBERO-Goal & TOPReward & 0.783 & yes & [0.004, 0.974] \\
LIBERO-Goal & Qwen3-VL-8B & 0.821 & yes & [0.001, 0.867] \\
LIBERO-Goal & Qwen2.5-VL-7B & 0.699 & yes & [0.013, 0.438] \\
LIBERO-Goal & Qwen2.5-VL-7B (rubric) & 0.734 & yes & [0.621, 0.859] \\
LIBERO-Goal & DINOv2 goal-distance & 0.923 & yes & [-1.046, -0.253] \\
LIBERO-Goal & SigLIP goal-distance & 0.864 & yes & [-0.512, -0.169] \\
LIBERO-Goal & Pixtral-12B (rubric) & 0.541 & no & [0.810, 0.963] \\
LIBERO-Goal & SmolVLM2 (graded) & 0.550 & no & [0.511, 0.736] \\
LIBERO-Long, geometric & RoboReward-8B (as released) & 0.616 & yes & [0.249, 0.985] \\
LIBERO-Long, geometric & RoboReward-8B (our prompt) & 0.632 & yes & [0.250, 0.999] \\
LIBERO-Long, geometric & TOPReward & 0.663 & yes & [0.009, 0.992] \\
LIBERO-Long, geometric & Qwen3-VL-8B & 0.659 & yes & [0.001, 0.967] \\
LIBERO-Long, geometric & Qwen2.5-VL-7B & 0.637 & yes & [0.009, 0.469] \\
LIBERO-Long, geometric & Qwen2.5-VL-7B (rubric) & 0.592 & yes & [0.508, 0.898] \\
LIBERO-Long, geometric & DINOv2 goal-distance & 0.929 & yes & [-1.100, -0.123] \\
LIBERO-Long, geometric & SigLIP goal-distance & 0.915 & yes & [-0.581, -0.151] \\
LIBERO-Long, geometric & Pixtral-12B (rubric) & 0.605 & yes & [0.754, 0.947] \\
LIBERO-Long, structural & RoboReward-8B (as released) & 0.585 & yes & [0.245, 0.996] \\
LIBERO-Long, structural & RoboReward-8B (our prompt) & 0.587 & yes & [0.258, 0.999] \\
LIBERO-Long, structural & TOPReward & 0.639 & yes & [0.007, 0.992] \\
LIBERO-Long, structural & Qwen3-VL-8B & 0.607 & yes & [0.001, 0.963] \\
LIBERO-Long, structural & Qwen2.5-VL-7B & 0.569 & yes & [0.016, 0.562] \\
LIBERO-Long, structural & Qwen2.5-VL-7B (rubric) & 0.541 & no & [0.524, 0.909] \\
LIBERO-Long, structural & DINOv2 goal-distance & 0.823 & yes & [-1.046, -0.104] \\
LIBERO-Long, structural & SigLIP goal-distance & 0.802 & yes & [-0.544, -0.149] \\
LIBERO-Long, structural & Pixtral-12B (rubric) & 0.405 & no & [0.718, 0.953] \\
\end{longtable}
}

%% file: tables/appendix_tasks_libero_spatial.tex
{\footnotesize
\setlength{\tabcolsep}{4pt}
\begin{longtable}{@{}>{\raggedright\arraybackslash}p{.43\textwidth}rrrrr@{}}
\caption{LIBERO-Spatial, per-task AUROC for the judges that pass the screen on this suite. $n$ is baseline instances and $N/G$ near and gross failures. A dash marks too few near-misses or no gross failures.}\label{tab:app-tasks-libero_spatial}\\
\toprule
Judge & Near & Gross & $n$ & $N/G$ & Score range \\
\midrule
\endfirsthead
\multicolumn{6}{l}{\tablename\ \thetable{} (continued)}\\
\toprule
Judge & Near & Gross & $n$ & $N/G$ & Score range \\
\midrule
\endhead
\midrule\multicolumn{6}{r}{Continued on next page}\\
\endfoot
\bottomrule
\endlastfoot
\midrule\multicolumn{6}{@{}p{\textwidth}@{}}{\textbf{Task 0: pick up the black bowl between the plate and the ramekin and place it on the plate}}\\*
TOPReward & 0.931 & 0.996 & 19 & 54/36 & [0.026, 0.777] \\*
Qwen3-VL-8B & 0.948 & 0.998 & 19 & 54/36 & [0.002, 0.321] \\*
Qwen2.5-VL-7B & 0.816 & 0.931 & 19 & 54/36 & [0.016, 0.223] \\*
Qwen2.5-VL-7B (rubric) & 0.763 & 0.942 & 19 & 54/36 & [0.576, 0.825] \\*
DINOv2 goal-distance & 0.793 & 0.985 & 19 & 54/36 & [-0.942, -0.272] \\*
SigLIP goal-distance & 0.867 & 0.931 & 19 & 54/36 & [-0.484, -0.193] \\*
Pixtral-12B (rubric) & 0.390 & 0.646 & 19 & 54/36 & [0.785, 0.908] \\*
GPT-5.5 (graded) & 0.557 & 0.906 & 19 & 54/35 & [0.000, 1.000] \\*
GPT-5.5 (binary) & 0.543 & 0.694 & 18 & 53/36 & [0.000, 1.000] \\
\midrule\multicolumn{6}{@{}p{\textwidth}@{}}{\textbf{Task 2: pick up the black bowl from table center and place it on the plate}}\\*
TOPReward & 0.820 & 0.814 & 18 & 54/36 & [0.014, 0.881] \\*
Qwen3-VL-8B & 0.818 & 0.856 & 18 & 54/36 & [0.001, 0.500] \\*
Qwen2.5-VL-7B & 0.741 & 0.860 & 18 & 54/36 & [0.026, 0.321] \\*
Qwen2.5-VL-7B (rubric) & 0.755 & 0.847 & 18 & 54/36 & [0.619, 0.848] \\*
DINOv2 goal-distance & 0.736 & 0.951 & 18 & 54/36 & [-0.963, -0.302] \\*
SigLIP goal-distance & 0.608 & 0.826 & 18 & 54/36 & [-0.399, -0.183] \\*
Pixtral-12B (rubric) & 0.547 & 0.691 & 18 & 54/36 & [0.906, 0.972] \\*
GPT-5.5 (graded) & 0.556 & 0.889 & 18 & 54/36 & [0.500, 1.000] \\*
GPT-5.5 (binary) & 0.444 & 0.625 & 18 & 54/36 & [0.000, 1.000] \\
\midrule\multicolumn{6}{@{}p{\textwidth}@{}}{\textbf{Task 4: pick up the black bowl in the top drawer of the wooden cabinet and place it on the plate}}\\*
TOPReward & 0.823 & 0.878 & 18 & 59/36 & [0.004, 0.963] \\*
Qwen3-VL-8B & 0.821 & 0.890 & 18 & 59/36 & [0.000, 0.777] \\*
Qwen2.5-VL-7B & 0.768 & 0.869 & 18 & 59/36 & [0.017, 0.407] \\*
Qwen2.5-VL-7B (rubric) & 0.768 & 0.864 & 18 & 59/36 & [0.622, 0.886] \\*
DINOv2 goal-distance & 0.647 & 0.889 & 18 & 59/36 & [-0.926, -0.321] \\*
SigLIP goal-distance & 0.647 & 0.843 & 18 & 59/36 & [-0.417, -0.170] \\*
Pixtral-12B (rubric) & 0.609 & 0.728 & 18 & 59/36 & [0.888, 0.958] \\*
GPT-5.5 (graded) & 0.683 & 0.853 & 18 & 59/36 & [0.000, 1.000] \\*
GPT-5.5 (binary) & 0.484 & 0.583 & 18 & 59/36 & [0.000, 1.000] \\
\end{longtable}
}

%% file: tables/appendix_tasks_libero_object.tex
{\footnotesize
\setlength{\tabcolsep}{4pt}
\begin{longtable}{@{}>{\raggedright\arraybackslash}p{.43\textwidth}rrrrr@{}}
\caption{LIBERO-Object, per-task AUROC for the judges that pass the screen on this suite. $n$ is baseline instances and $N/G$ near and gross failures. A dash marks too few near-misses or no gross failures.}\label{tab:app-tasks-libero_object}\\
\toprule
Judge & Near & Gross & $n$ & $N/G$ & Score range \\
\midrule
\endfirsthead
\multicolumn{6}{l}{\tablename\ \thetable{} (continued)}\\
\toprule
Judge & Near & Gross & $n$ & $N/G$ & Score range \\
\midrule
\endhead
\midrule\multicolumn{6}{r}{Continued on next page}\\
\endfoot
\bottomrule
\endlastfoot
\midrule\multicolumn{6}{@{}p{\textwidth}@{}}{\textbf{Task 0: pick up the alphabet soup and place it in the basket}}\\*
RoboReward-8B (as released) & 0.386 & 0.843 & 11 & 33/22 & [0.470, 0.995] \\*
RoboReward-8B (our prompt) & 0.683 & 0.975 & 11 & 33/22 & [0.570, 0.999] \\*
TOPReward & 0.580 & 0.938 & 11 & 33/22 & [0.020, 0.967] \\*
Qwen3-VL-8B & 0.643 & 0.934 & 11 & 33/22 & [0.003, 0.924] \\*
Qwen2.5-VL-7B & 0.592 & 0.878 & 11 & 33/22 & [0.023, 0.531] \\*
Qwen2.5-VL-7B (rubric) & 0.599 & 0.899 & 11 & 33/22 & [0.640, 0.919] \\*
DINOv2 goal-distance & 0.829 & 0.975 & 11 & 33/22 & [-0.875, -0.282] \\*
SigLIP goal-distance & 0.945 & 1.000 & 11 & 33/22 & [-0.497, -0.191] \\*
Pixtral-12B (rubric) & 0.751 & 0.831 & 11 & 33/22 & [0.919, 0.976] \\*
GPT-5.5 (graded) & 0.649 & 0.809 & 11 & 32/19 & [0.000, 1.000] \\*
GPT-5.5 (binary) & 0.824 & 0.900 & 10 & 33/22 & [0.000, 1.000] \\
\midrule\multicolumn{6}{@{}p{\textwidth}@{}}{\textbf{Task 1: pick up the cream cheese and place it in the basket}}\\*
RoboReward-8B (as released) & 0.417 & 0.702 & 11 & 34/22 & [0.597, 0.999] \\*
RoboReward-8B (our prompt) & 0.527 & 0.897 & 11 & 34/22 & [0.497, 1.000] \\*
TOPReward & 0.382 & 0.913 & 11 & 34/22 & [0.068, 0.967] \\*
Qwen3-VL-8B & 0.289 & 0.905 & 11 & 34/22 & [0.011, 0.915] \\*
Qwen2.5-VL-7B & 0.111 & 0.740 & 11 & 34/22 & [0.076, 0.407] \\*
Qwen2.5-VL-7B (rubric) & 0.278 & 0.775 & 11 & 34/22 & [0.585, 0.828] \\*
DINOv2 goal-distance & 0.770 & 1.000 & 11 & 34/22 & [-0.928, -0.308] \\*
SigLIP goal-distance & 0.694 & 0.963 & 11 & 34/22 & [-0.452, -0.162] \\*
Pixtral-12B (rubric) & 0.494 & 0.793 & 11 & 34/22 & [0.880, 0.967] \\*
GPT-5.5 (graded) & 0.500 & 0.977 & 11 & 34/22 & [0.500, 1.000] \\*
GPT-5.5 (binary) & 0.500 & 1.000 & 11 & 34/22 & [0.000, 1.000] \\
\midrule\multicolumn{6}{@{}p{\textwidth}@{}}{\textbf{Task 2: pick up the salad dressing and place it in the basket}}\\*
RoboReward-8B (as released) & 0.730 & 0.961 & 8 & 23/16 & [0.359, 1.000] \\*
RoboReward-8B (our prompt) & 0.781 & 0.984 & 8 & 23/16 & [0.530, 1.000] \\*
TOPReward & 0.648 & 0.965 & 8 & 23/16 & [0.060, 0.993] \\*
Qwen3-VL-8B & 0.716 & 0.984 & 8 & 23/16 & [0.016, 0.977] \\*
Qwen2.5-VL-7B & 0.521 & 0.922 & 8 & 23/16 & [0.047, 0.531] \\*
Qwen2.5-VL-7B (rubric) & 0.526 & 0.891 & 8 & 23/16 & [0.588, 0.927] \\*
DINOv2 goal-distance & 0.722 & 0.914 & 8 & 23/16 & [-0.831, -0.336] \\*
SigLIP goal-distance & 0.497 & 0.766 & 8 & 23/16 & [-0.491, -0.202] \\*
Pixtral-12B (rubric) & 0.684 & 0.867 & 8 & 23/16 & [0.925, 0.977] \\*
GPT-5.5 (graded) & 0.609 & 0.824 & 8 & 23/16 & [0.250, 1.000] \\*
GPT-5.5 (binary) & 0.785 & 0.906 & 8 & 23/16 & [0.000, 1.000] \\
\midrule\multicolumn{6}{@{}p{\textwidth}@{}}{\textbf{Task 3: pick up the bbq sauce and place it in the basket}}\\*
RoboReward-8B (as released) & 0.846 & 0.917 & 11 & 33/22 & [0.544, 1.000] \\*
RoboReward-8B (our prompt) & 0.857 & 0.963 & 11 & 33/22 & [0.533, 1.000] \\*
TOPReward & 0.646 & 0.899 & 11 & 33/22 & [0.016, 0.986] \\*
Qwen3-VL-8B & 0.737 & 0.917 & 11 & 33/22 & [0.003, 0.958] \\*
Qwen2.5-VL-7B & 0.636 & 0.913 & 11 & 33/22 & [0.026, 0.593] \\*
Qwen2.5-VL-7B (rubric) & 0.640 & 0.812 & 11 & 33/22 & [0.576, 0.913] \\*
DINOv2 goal-distance & 0.835 & 0.992 & 11 & 33/22 & [-0.803, -0.242] \\*
SigLIP goal-distance & 0.882 & 0.950 & 11 & 33/22 & [-0.458, -0.156] \\*
Pixtral-12B (rubric) & 0.579 & 0.804 & 11 & 33/22 & [0.857, 0.965] \\*
GPT-5.5 (graded) & 0.727 & 0.955 & 11 & 33/22 & [0.000, 1.000] \\*
GPT-5.5 (binary) & 0.758 & 0.977 & 11 & 33/22 & [0.000, 1.000] \\
\midrule\multicolumn{6}{@{}p{\textwidth}@{}}{\textbf{Task 4: pick up the ketchup and place it in the basket}}\\*
RoboReward-8B (as released) & 0.845 & 1.000 & 10 & 32/20 & [0.750, 1.000] \\*
RoboReward-8B (our prompt) & 0.880 & 1.000 & 10 & 32/20 & [0.749, 1.000] \\*
TOPReward & 0.621 & 0.965 & 10 & 32/20 & [0.037, 0.974] \\*
Qwen3-VL-8B & 0.711 & 0.985 & 10 & 32/20 & [0.004, 0.932] \\*
Qwen2.5-VL-7B & 0.435 & 0.932 & 10 & 32/20 & [0.037, 0.469] \\*
Qwen2.5-VL-7B (rubric) & 0.497 & 0.843 & 10 & 32/20 & [0.586, 0.903] \\*
DINOv2 goal-distance & 0.701 & 0.900 & 10 & 32/20 & [-0.800, -0.271] \\*
SigLIP goal-distance & 0.747 & 0.890 & 10 & 32/20 & [-0.512, -0.160] \\*
Pixtral-12B (rubric) & 0.570 & 0.755 & 10 & 32/20 & [0.880, 0.970] \\*
GPT-5.5 (graded) & 0.609 & 0.875 & 10 & 32/20 & [0.500, 1.000] \\*
GPT-5.5 (binary) & 0.672 & 0.925 & 10 & 32/20 & [0.000, 1.000] \\
\end{longtable}
}

%% file: tables/appendix_tasks_libero_goal.tex
{\footnotesize
\setlength{\tabcolsep}{4pt}
\begin{longtable}{@{}>{\raggedright\arraybackslash}p{.43\textwidth}rrrrr@{}}
\caption{LIBERO-Goal, per-task AUROC for the judges that pass the screen on this suite. $n$ is baseline instances and $N/G$ near and gross failures. A dash marks too few near-misses or no gross failures.}\label{tab:app-tasks-libero_goal}\\
\toprule
Judge & Near & Gross & $n$ & $N/G$ & Score range \\
\midrule
\endfirsthead
\multicolumn{6}{l}{\tablename\ \thetable{} (continued)}\\
\toprule
Judge & Near & Gross & $n$ & $N/G$ & Score range \\
\midrule
\endhead
\midrule\multicolumn{6}{r}{Continued on next page}\\
\endfoot
\bottomrule
\endlastfoot
\midrule\multicolumn{6}{@{}p{\textwidth}@{}}{\textbf{Task 0: open the middle drawer of the cabinet}}\\*
RoboReward-8B (as released) & 0.880 & 0.980 & 6 & 10/7 & [0.215, 0.728] \\*
RoboReward-8B (our prompt) & 0.910 & 1.000 & 6 & 10/7 & [0.204, 0.731] \\*
TOPReward & 0.910 & 0.959 & 6 & 10/7 & [0.009, 0.852] \\*
Qwen3-VL-8B & 0.985 & 1.000 & 6 & 10/7 & [0.001, 0.148] \\*
Qwen2.5-VL-7B & 1.000 & 1.000 & 6 & 10/7 & [0.018, 0.202] \\*
Qwen2.5-VL-7B (rubric) & 0.990 & 1.000 & 6 & 10/7 & [0.637, 0.835] \\*
DINOv2 goal-distance & 1.000 & 1.000 & 6 & 10/7 & [-1.046, -0.530] \\*
SigLIP goal-distance & 1.000 & 1.000 & 6 & 10/7 & [-0.468, -0.217] \\
\midrule\multicolumn{6}{@{}p{\textwidth}@{}}{\textbf{Task 1: put the bowl on the stove}}\\*
RoboReward-8B (as released) & 0.887 & 0.903 & 6 & 16/12 & [0.751, 1.000] \\*
RoboReward-8B (our prompt) & 0.922 & 0.875 & 6 & 16/12 & [0.747, 0.999] \\*
TOPReward & 0.680 & 0.882 & 6 & 16/12 & [0.060, 0.967] \\*
Qwen3-VL-8B & 0.674 & 0.861 & 6 & 16/12 & [0.004, 0.852] \\*
Qwen2.5-VL-7B & 0.838 & 0.764 & 6 & 16/12 & [0.042, 0.245] \\*
Qwen2.5-VL-7B (rubric) & 0.809 & 0.743 & 6 & 16/12 & [0.621, 0.818] \\*
DINOv2 goal-distance & 0.723 & 0.986 & 6 & 16/12 & [-0.813, -0.294] \\*
SigLIP goal-distance & 0.812 & 0.958 & 6 & 16/12 & [-0.385, -0.177] \\
\midrule\multicolumn{6}{@{}p{\textwidth}@{}}{\textbf{Task 2: put the wine bottle on top of the cabinet}}\\*
RoboReward-8B (as released) & --- & --- & 6 & 0/0 & [0.540, 0.852] \\*
RoboReward-8B (our prompt) & --- & --- & 6 & 0/0 & [0.535, 0.761] \\*
TOPReward & --- & --- & 6 & 0/0 & [0.076, 0.971] \\*
Qwen3-VL-8B & --- & --- & 6 & 0/0 & [0.008, 0.867] \\*
Qwen2.5-VL-7B & --- & --- & 6 & 0/0 & [0.076, 0.148] \\*
Qwen2.5-VL-7B (rubric) & --- & --- & 6 & 0/0 & [0.730, 0.776] \\*
DINOv2 goal-distance & --- & --- & 6 & 0/0 & [-0.674, -0.473] \\*
SigLIP goal-distance & --- & --- & 6 & 0/0 & [-0.348, -0.229] \\
\midrule\multicolumn{6}{@{}p{\textwidth}@{}}{\textbf{Task 3: open the top drawer and put the bowl inside}}\\*
RoboReward-8B (as released) & --- & 1.000 & 2 & 6/4 & [0.259, 0.735] \\*
RoboReward-8B (our prompt) & --- & 1.000 & 2 & 6/4 & [0.330, 0.747] \\*
TOPReward & --- & 1.000 & 2 & 6/4 & [0.004, 0.294] \\*
Qwen3-VL-8B & --- & 1.000 & 2 & 6/4 & [0.001, 0.148] \\*
Qwen2.5-VL-7B & --- & 1.000 & 2 & 6/4 & [0.023, 0.182] \\*
Qwen2.5-VL-7B (rubric) & --- & 1.000 & 2 & 6/4 & [0.637, 0.818] \\*
DINOv2 goal-distance & --- & 1.000 & 2 & 6/4 & [-1.001, -0.524] \\*
SigLIP goal-distance & --- & 1.000 & 2 & 6/4 & [-0.492, -0.322] \\
\midrule\multicolumn{6}{@{}p{\textwidth}@{}}{\textbf{Task 4: put the bowl on top of the cabinet}}\\*
RoboReward-8B (as released) & --- & --- & 5 & 0/0 & [0.753, 0.859] \\*
RoboReward-8B (our prompt) & --- & --- & 5 & 0/0 & [0.745, 0.751] \\*
TOPReward & --- & --- & 5 & 0/0 & [0.119, 0.852] \\*
Qwen3-VL-8B & --- & --- & 5 & 0/0 & [0.026, 0.469] \\*
Qwen2.5-VL-7B & --- & --- & 5 & 0/0 & [0.033, 0.133] \\*
Qwen2.5-VL-7B (rubric) & --- & --- & 5 & 0/0 & [0.638, 0.759] \\*
DINOv2 goal-distance & --- & --- & 5 & 0/0 & [-0.559, -0.301] \\*
SigLIP goal-distance & --- & --- & 5 & 0/0 & [-0.361, -0.238] \\
\midrule\multicolumn{6}{@{}p{\textwidth}@{}}{\textbf{Task 5: push the plate to the front of the stove}}\\*
RoboReward-8B (as released) & 0.578 & 0.611 & 3 & 8/6 & [0.757, 0.995] \\*
RoboReward-8B (our prompt) & 0.484 & 0.667 & 3 & 8/6 & [0.629, 0.969] \\*
TOPReward & 0.445 & 0.500 & 3 & 8/6 & [0.060, 0.731] \\*
Qwen3-VL-8B & 0.492 & 0.611 & 3 & 8/6 & [0.008, 0.269] \\*
Qwen2.5-VL-7B & 0.414 & 0.500 & 3 & 8/6 & [0.076, 0.133] \\*
Qwen2.5-VL-7B (rubric) & 0.586 & 0.611 & 3 & 8/6 & [0.648, 0.726] \\*
DINOv2 goal-distance & 1.000 & 0.944 & 3 & 8/6 & [-0.831, -0.253] \\*
SigLIP goal-distance & 0.812 & 0.889 & 3 & 8/6 & [-0.329, -0.183] \\
\midrule\multicolumn{6}{@{}p{\textwidth}@{}}{\textbf{Task 6: put the cream cheese in the bowl}}\\*
RoboReward-8B (as released) & 0.958 & 1.000 & 6 & 19/12 & [0.158, 0.990] \\*
RoboReward-8B (our prompt) & 0.967 & 0.986 & 6 & 19/12 & [0.263, 0.954] \\*
TOPReward & 0.958 & 1.000 & 6 & 19/12 & [0.007, 0.294] \\*
Qwen3-VL-8B & 0.983 & 1.000 & 6 & 19/12 & [0.001, 0.107] \\*
Qwen2.5-VL-7B & 0.655 & 0.646 & 6 & 19/12 & [0.013, 0.107] \\*
Qwen2.5-VL-7B (rubric) & 0.640 & 0.778 & 6 & 19/12 & [0.647, 0.799] \\*
DINOv2 goal-distance & 0.831 & 1.000 & 6 & 19/12 & [-0.824, -0.290] \\*
SigLIP goal-distance & 0.895 & 1.000 & 6 & 19/12 & [-0.512, -0.183] \\
\midrule\multicolumn{6}{@{}p{\textwidth}@{}}{\textbf{Task 7: turn on the stove}}\\*
RoboReward-8B (as released) & --- & --- & 6 & 0/0 & [0.271, 0.875] \\*
RoboReward-8B (our prompt) & --- & --- & 6 & 0/0 & [0.409, 0.981] \\*
TOPReward & --- & --- & 6 & 0/0 & [0.245, 0.974] \\*
Qwen3-VL-8B & --- & --- & 6 & 0/0 & [0.011, 0.818] \\*
Qwen2.5-VL-7B & --- & --- & 6 & 0/0 & [0.026, 0.294] \\*
Qwen2.5-VL-7B (rubric) & --- & --- & 6 & 0/0 & [0.729, 0.859] \\*
DINOv2 goal-distance & --- & --- & 6 & 0/0 & [-0.377, -0.286] \\*
SigLIP goal-distance & --- & --- & 6 & 0/0 & [-0.216, -0.169] \\
\midrule\multicolumn{6}{@{}p{\textwidth}@{}}{\textbf{Task 8: put the bowl on the plate}}\\*
RoboReward-8B (as released) & 0.707 & 0.760 & 5 & 15/10 & [0.524, 0.777] \\*
RoboReward-8B (our prompt) & 0.787 & 0.880 & 5 & 15/10 & [0.513, 0.776] \\*
TOPReward & 0.847 & 1.000 & 5 & 15/10 & [0.018, 0.852] \\*
Qwen3-VL-8B & 0.753 & 1.000 & 5 & 15/10 & [0.002, 0.469] \\*
Qwen2.5-VL-7B & 0.633 & 0.630 & 5 & 15/10 & [0.047, 0.294] \\*
Qwen2.5-VL-7B (rubric) & 0.620 & 0.620 & 5 & 15/10 & [0.633, 0.812] \\*
DINOv2 goal-distance & 0.613 & 0.940 & 5 & 15/10 & [-0.644, -0.285] \\*
SigLIP goal-distance & 0.413 & 0.900 & 5 & 15/10 & [-0.494, -0.215] \\
\midrule\multicolumn{6}{@{}p{\textwidth}@{}}{\textbf{Task 9: put the wine bottle on the rack}}\\*
RoboReward-8B (as released) & 0.802 & 0.938 & 6 & 9/8 & [0.518, 0.995] \\*
RoboReward-8B (our prompt) & 0.741 & 0.906 & 6 & 9/8 & [0.575, 0.937] \\*
TOPReward & 0.778 & 0.781 & 6 & 9/8 & [0.007, 0.963] \\*
Qwen3-VL-8B & 0.802 & 0.797 & 6 & 9/8 & [0.001, 0.755] \\*
Qwen2.5-VL-7B & 0.481 & 0.891 & 6 & 9/8 & [0.060, 0.438] \\*
Qwen2.5-VL-7B (rubric) & 0.543 & 0.812 & 6 & 9/8 & [0.655, 0.834] \\*
DINOv2 goal-distance & 0.444 & 0.938 & 6 & 9/8 & [-0.883, -0.387] \\*
SigLIP goal-distance & 0.481 & 0.750 & 6 & 9/8 & [-0.457, -0.223] \\
\end{longtable}
}

%% file: tables/appendix_tasks_libero_10.tex
{\footnotesize
\setlength{\tabcolsep}{4pt}
\begin{longtable}{@{}>{\raggedright\arraybackslash}p{.43\textwidth}rrrrr@{}}
\caption{LIBERO-Long, geometric, per-task AUROC for the judges that pass the screen on this suite. $n$ is baseline instances and $N/G$ near and gross failures. A dash marks too few near-misses or no gross failures.}\label{tab:app-tasks-libero_10}\\
\toprule
Judge & Near & Gross & $n$ & $N/G$ & Score range \\
\midrule
\endfirsthead
\multicolumn{6}{l}{\tablename\ \thetable{} (continued)}\\
\toprule
Judge & Near & Gross & $n$ & $N/G$ & Score range \\
\midrule
\endhead
\midrule\multicolumn{6}{r}{Continued on next page}\\
\endfoot
\bottomrule
\endlastfoot
\midrule\multicolumn{6}{@{}p{\textwidth}@{}}{\textbf{Task 0: put both the alphabet soup and the tomato sauce in the basket}}\\*
RoboReward-8B (as released) & 0.662 & 0.645 & 11 & 40/22 & [0.249, 0.337] \\*
RoboReward-8B (our prompt) & 0.760 & 0.727 & 11 & 40/22 & [0.251, 0.358] \\*
TOPReward & 0.882 & 0.895 & 11 & 40/22 & [0.009, 0.133] \\*
Qwen3-VL-8B & 0.934 & 0.942 & 11 & 40/22 & [0.001, 0.047] \\*
Qwen2.5-VL-7B & 0.811 & 0.921 & 11 & 40/22 & [0.009, 0.245] \\*
Qwen2.5-VL-7B (rubric) & 0.787 & 0.843 & 11 & 40/22 & [0.532, 0.758] \\*
DINOv2 goal-distance & 0.811 & 0.979 & 11 & 40/22 & [-1.092, -0.367] \\*
SigLIP goal-distance & 0.681 & 0.983 & 11 & 40/22 & [-0.427, -0.151] \\*
Pixtral-12B (rubric) & 0.461 & 0.643 & 11 & 40/22 & [0.846, 0.947] \\
\midrule\multicolumn{6}{@{}p{\textwidth}@{}}{\textbf{Task 1: put both the cream cheese box and the butter in the basket}}\\*
RoboReward-8B (as released) & 0.439 & 0.615 & 12 & 34/24 & [0.249, 0.496] \\*
RoboReward-8B (our prompt) & 0.250 & 0.517 & 12 & 34/24 & [0.250, 0.543] \\*
TOPReward & 0.364 & 0.793 & 12 & 34/24 & [0.009, 0.223] \\*
Qwen3-VL-8B & 0.323 & 0.703 & 12 & 34/24 & [0.001, 0.095] \\*
Qwen2.5-VL-7B & 0.287 & 0.646 & 12 & 34/24 & [0.015, 0.223] \\*
Qwen2.5-VL-7B (rubric) & 0.274 & 0.477 & 12 & 34/24 & [0.508, 0.742] \\*
DINOv2 goal-distance & 0.838 & 1.000 & 12 & 34/24 & [-1.034, -0.369] \\*
SigLIP goal-distance & 0.800 & 1.000 & 12 & 34/24 & [-0.465, -0.172] \\*
Pixtral-12B (rubric) & 0.694 & 0.736 & 12 & 34/24 & [0.816, 0.933] \\
\midrule\multicolumn{6}{@{}p{\textwidth}@{}}{\textbf{Task 2: turn on the stove and put the moka pot on it}}\\*
RoboReward-8B (as released) & 0.765 & 1.000 & 9 & 25/18 & [0.261, 0.751] \\*
RoboReward-8B (our prompt) & 0.810 & 1.000 & 9 & 25/18 & [0.471, 0.857] \\*
TOPReward & 0.881 & 1.000 & 9 & 25/18 & [0.068, 0.982] \\*
Qwen3-VL-8B & 0.907 & 1.000 & 9 & 25/18 & [0.011, 0.777] \\*
Qwen2.5-VL-7B & 0.746 & 0.861 & 9 & 25/18 & [0.018, 0.469] \\*
Qwen2.5-VL-7B (rubric) & 0.787 & 0.889 & 9 & 25/18 & [0.663, 0.892] \\*
DINOv2 goal-distance & 0.662 & 0.846 & 9 & 25/18 & [-0.862, -0.379] \\*
SigLIP goal-distance & 0.792 & 0.815 & 9 & 25/18 & [-0.574, -0.252] \\*
Pixtral-12B (rubric) & 0.638 & 0.790 & 9 & 25/18 & [0.869, 0.938] \\
\midrule\multicolumn{6}{@{}p{\textwidth}@{}}{\textbf{Task 3: put the black bowl in the bottom drawer of the cabinet and close it}}\\*
RoboReward-8B (as released) & 0.709 & 0.695 & 8 & 27/16 & [0.508, 0.866] \\*
RoboReward-8B (our prompt) & 0.761 & 0.672 & 8 & 27/16 & [0.713, 0.983] \\*
TOPReward & 0.631 & 0.520 & 8 & 27/16 & [0.060, 0.706] \\*
Qwen3-VL-8B & 0.571 & 0.418 & 8 & 27/16 & [0.006, 0.202] \\*
Qwen2.5-VL-7B & 0.508 & 0.617 & 8 & 27/16 & [0.068, 0.202] \\*
Qwen2.5-VL-7B (rubric) & 0.406 & 0.508 & 8 & 27/16 & [0.639, 0.788] \\*
DINOv2 goal-distance & 0.974 & 0.992 & 8 & 27/16 & [-0.990, -0.333] \\*
SigLIP goal-distance & 0.904 & 0.961 & 8 & 27/16 & [-0.514, -0.214] \\*
Pixtral-12B (rubric) & 0.723 & 0.602 & 8 & 27/16 & [0.878, 0.929] \\
\midrule\multicolumn{6}{@{}p{\textwidth}@{}}{\textbf{Task 4: put the white mug on the left plate and put the yellow and white mug on the right plate}}\\*
RoboReward-8B (as released) & 0.622 & 0.967 & 11 & 46/22 & [0.283, 0.751] \\*
RoboReward-8B (our prompt) & 0.488 & 0.950 & 11 & 46/22 & [0.319, 0.775] \\*
TOPReward & 0.485 & 0.829 & 11 & 46/22 & [0.010, 0.924] \\*
Qwen3-VL-8B & 0.488 & 0.882 & 11 & 46/22 & [0.001, 0.706] \\*
Qwen2.5-VL-7B & 0.653 & 0.868 & 11 & 46/22 & [0.107, 0.294] \\*
Qwen2.5-VL-7B (rubric) & 0.560 & 0.740 & 11 & 46/22 & [0.676, 0.768] \\*
DINOv2 goal-distance & 0.597 & 0.880 & 11 & 46/22 & [-1.035, -0.123] \\*
SigLIP goal-distance & 0.654 & 0.913 & 11 & 46/22 & [-0.379, -0.178] \\*
Pixtral-12B (rubric) & 0.611 & 0.312 & 11 & 46/22 & [0.828, 0.923] \\
\midrule\multicolumn{6}{@{}p{\textwidth}@{}}{\textbf{Task 5: pick up the book and place it in the back compartment of the caddy}}\\*
RoboReward-8B (as released) & 0.312 & 0.735 & 10 & 31/20 & [0.530, 0.816] \\*
RoboReward-8B (our prompt) & 0.328 & 0.595 & 10 & 31/20 & [0.647, 0.940] \\*
TOPReward & 0.172 & 0.415 & 10 & 31/20 & [0.798, 0.992] \\*
Qwen3-VL-8B & 0.212 & 0.403 & 10 & 31/20 & [0.469, 0.967] \\*
Qwen2.5-VL-7B & 0.418 & 0.458 & 10 & 31/20 & [0.165, 0.438] \\*
Qwen2.5-VL-7B (rubric) & 0.472 & 0.525 & 10 & 31/20 & [0.756, 0.898] \\*
DINOv2 goal-distance & 0.581 & 0.920 & 10 & 31/20 & [-0.825, -0.292] \\*
SigLIP goal-distance & 0.457 & 0.910 & 10 & 31/20 & [-0.567, -0.164] \\*
Pixtral-12B (rubric) & 0.477 & 0.565 & 10 & 31/20 & [0.805, 0.924] \\
\midrule\multicolumn{6}{@{}p{\textwidth}@{}}{\textbf{Task 6: put the white mug on the plate and put the chocolate pudding to the right of the plate}}\\*
RoboReward-8B (as released) & 0.868 & 0.944 & 9 & 27/18 & [0.479, 0.617] \\*
RoboReward-8B (our prompt) & 0.975 & 0.988 & 9 & 27/18 & [0.485, 0.747] \\*
TOPReward & 0.842 & 0.994 & 9 & 27/18 & [0.009, 0.202] \\*
Qwen3-VL-8B & 0.784 & 0.929 & 9 & 27/18 & [0.001, 0.148] \\*
Qwen2.5-VL-7B & 0.726 & 0.840 & 9 & 27/18 & [0.095, 0.269] \\*
Qwen2.5-VL-7B (rubric) & 0.737 & 0.926 & 9 & 27/18 & [0.660, 0.804] \\*
DINOv2 goal-distance & 0.967 & 1.000 & 9 & 27/18 & [-1.077, -0.357] \\*
SigLIP goal-distance & 0.988 & 1.000 & 9 & 27/18 & [-0.571, -0.214] \\*
Pixtral-12B (rubric) & 0.877 & 0.944 & 9 & 27/18 & [0.857, 0.932] \\
\midrule\multicolumn{6}{@{}p{\textwidth}@{}}{\textbf{Task 7: put both the alphabet soup and the cream cheese box in the basket}}\\*
RoboReward-8B (as released) & 0.541 & 0.704 & 9 & 29/18 & [0.258, 0.493] \\*
RoboReward-8B (our prompt) & 0.591 & 0.815 & 9 & 29/18 & [0.297, 0.783] \\*
TOPReward & 0.715 & 0.864 & 9 & 29/18 & [0.026, 0.407] \\*
Qwen3-VL-8B & 0.661 & 0.809 & 9 & 29/18 & [0.005, 0.321] \\*
Qwen2.5-VL-7B & 0.604 & 0.772 & 9 & 29/18 & [0.033, 0.378] \\*
Qwen2.5-VL-7B (rubric) & 0.600 & 0.688 & 9 & 29/18 & [0.550, 0.826] \\*
DINOv2 goal-distance & 0.643 & 0.944 & 9 & 29/18 & [-0.998, -0.410] \\*
SigLIP goal-distance & 0.517 & 0.889 & 9 & 29/18 & [-0.499, -0.179] \\*
Pixtral-12B (rubric) & 0.553 & 0.481 & 9 & 29/18 & [0.754, 0.892] \\
\midrule\multicolumn{6}{@{}p{\textwidth}@{}}{\textbf{Task 8: put both moka pots on the stove}}\\*
RoboReward-8B (as released) & 0.610 & 0.778 & 6 & 27/12 & [0.259, 0.502] \\*
RoboReward-8B (our prompt) & 0.701 & 0.917 & 6 & 27/12 & [0.255, 0.738] \\*
TOPReward & 0.631 & 0.868 & 6 & 27/12 & [0.014, 0.622] \\*
Qwen3-VL-8B & 0.586 & 0.771 & 6 & 27/12 & [0.003, 0.165] \\*
Qwen2.5-VL-7B & 0.748 & 0.875 & 6 & 27/12 & [0.076, 0.349] \\*
Qwen2.5-VL-7B (rubric) & 0.643 & 0.708 & 6 & 27/12 & [0.547, 0.782] \\*
DINOv2 goal-distance & 0.413 & 0.847 & 6 & 27/12 & [-1.100, -0.320] \\*
SigLIP goal-distance & 0.665 & 0.986 & 6 & 27/12 & [-0.581, -0.213] \\*
Pixtral-12B (rubric) & 0.480 & 0.764 & 6 & 27/12 & [0.868, 0.937] \\
\midrule\multicolumn{6}{@{}p{\textwidth}@{}}{\textbf{Task 9: put the yellow and white mug in the microwave and close it}}\\*
RoboReward-8B (as released) & 0.490 & 0.664 & 8 & 21/16 & [0.516, 0.985] \\*
RoboReward-8B (our prompt) & 0.649 & 0.727 & 8 & 21/16 & [0.618, 0.999] \\*
TOPReward & 0.364 & 0.617 & 8 & 21/16 & [0.014, 0.867] \\*
Qwen3-VL-8B & 0.446 & 0.605 & 8 & 21/16 & [0.002, 0.438] \\*
Qwen2.5-VL-7B & 0.257 & 0.461 & 8 & 21/16 & [0.020, 0.133] \\*
Qwen2.5-VL-7B (rubric) & 0.416 & 0.586 & 8 & 21/16 & [0.541, 0.723] \\*
DINOv2 goal-distance & 0.864 & 0.969 & 8 & 21/16 & [-0.943, -0.399] \\*
SigLIP goal-distance & 0.952 & 1.000 & 8 & 21/16 & [-0.433, -0.189] \\*
Pixtral-12B (rubric) & 0.601 & 0.680 & 8 & 21/16 & [0.894, 0.941] \\
\end{longtable}
}

%% file: tables/appendix_tasks_libero_10_trunc.tex
{\footnotesize
\setlength{\tabcolsep}{4pt}
\begin{longtable}{@{}>{\raggedright\arraybackslash}p{.43\textwidth}rrrrr@{}}
\caption{LIBERO-Long, structural, per-task AUROC for the judges that pass the screen on this suite. $n$ is baseline instances and $N/G$ near and gross failures. A dash marks too few near-misses or no gross failures.}\label{tab:app-tasks-libero_10_trunc}\\
\toprule
Judge & Near & Gross & $n$ & $N/G$ & Score range \\
\midrule
\endfirsthead
\multicolumn{6}{l}{\tablename\ \thetable{} (continued)}\\
\toprule
Judge & Near & Gross & $n$ & $N/G$ & Score range \\
\midrule
\endhead
\midrule\multicolumn{6}{r}{Continued on next page}\\
\endfoot
\bottomrule
\endlastfoot
\midrule\multicolumn{6}{@{}p{\textwidth}@{}}{\textbf{Task 0: put both the alphabet soup and the tomato sauce in the basket}}\\*
RoboReward-8B (as released) & 0.457 & 0.455 & 11 & 33/22 & [0.245, 0.420] \\*
RoboReward-8B (our prompt) & 0.405 & 0.467 & 11 & 33/22 & [0.258, 0.402] \\*
TOPReward & 0.770 & 0.924 & 11 & 33/22 & [0.007, 0.148] \\*
Qwen3-VL-8B & 0.731 & 0.909 & 11 & 33/22 & [0.001, 0.068] \\*
Qwen2.5-VL-7B & 0.595 & 0.831 & 11 & 33/22 & [0.017, 0.245] \\*
DINOv2 goal-distance & 0.780 & 0.835 & 11 & 33/22 & [-0.999, -0.408] \\*
SigLIP goal-distance & 0.658 & 0.884 & 11 & 33/22 & [-0.370, -0.155] \\
\midrule\multicolumn{6}{@{}p{\textwidth}@{}}{\textbf{Task 1: put both the cream cheese box and the butter in the basket}}\\*
RoboReward-8B (as released) & 0.431 & 0.399 & 12 & 36/24 & [0.250, 0.487] \\*
RoboReward-8B (our prompt) & 0.215 & 0.253 & 12 & 36/24 & [0.259, 0.493] \\*
TOPReward & 0.252 & 0.530 & 12 & 36/24 & [0.010, 0.269] \\*
Qwen3-VL-8B & 0.174 & 0.413 & 12 & 36/24 & [0.001, 0.148] \\*
Qwen2.5-VL-7B & 0.262 & 0.443 & 12 & 36/24 & [0.016, 0.182] \\*
DINOv2 goal-distance & 0.731 & 0.917 & 12 & 36/24 & [-1.023, -0.350] \\*
SigLIP goal-distance & 0.551 & 0.865 & 12 & 36/24 & [-0.481, -0.172] \\
\midrule\multicolumn{6}{@{}p{\textwidth}@{}}{\textbf{Task 2: turn on the stove and put the moka pot on it}}\\*
RoboReward-8B (as released) & 0.780 & 0.889 & 9 & 26/18 & [0.250, 0.755] \\*
RoboReward-8B (our prompt) & 0.803 & 0.889 & 9 & 26/18 & [0.265, 0.929] \\*
TOPReward & 0.761 & 0.904 & 9 & 26/18 & [0.033, 0.982] \\*
Qwen3-VL-8B & 0.765 & 0.883 & 9 & 26/18 & [0.006, 0.777] \\*
Qwen2.5-VL-7B & 0.530 & 0.725 & 9 & 26/18 & [0.037, 0.562] \\*
DINOv2 goal-distance & 0.586 & 0.870 & 9 & 26/18 & [-0.948, -0.318] \\*
SigLIP goal-distance & 0.689 & 0.809 & 9 & 26/18 & [-0.539, -0.221] \\
\midrule\multicolumn{6}{@{}p{\textwidth}@{}}{\textbf{Task 3: put the black bowl in the bottom drawer of the cabinet and close it}}\\*
RoboReward-8B (as released) & 0.565 & 0.804 & 8 & 23/15 & [0.508, 0.908] \\*
RoboReward-8B (our prompt) & 0.412 & 0.644 & 8 & 23/15 & [0.598, 0.984] \\*
TOPReward & 0.724 & 0.720 & 8 & 23/15 & [0.023, 0.777] \\*
Qwen3-VL-8B & 0.653 & 0.582 & 8 & 23/15 & [0.002, 0.245] \\*
Qwen2.5-VL-7B & 0.484 & 0.151 & 8 & 23/15 & [0.076, 0.269] \\*
DINOv2 goal-distance & 0.578 & 0.902 & 8 & 23/15 & [-1.002, -0.354] \\*
SigLIP goal-distance & 0.662 & 0.964 & 8 & 23/15 & [-0.421, -0.187] \\
\midrule\multicolumn{6}{@{}p{\textwidth}@{}}{\textbf{Task 4: put the white mug on the left plate and put the yellow and white mug on the right plate}}\\*
RoboReward-8B (as released) & 0.684 & 0.905 & 11 & 36/22 & [0.301, 0.750] \\*
RoboReward-8B (our prompt) & 0.665 & 0.872 & 11 & 36/22 & [0.312, 0.752] \\*
TOPReward & 0.679 & 0.847 & 11 & 36/22 & [0.010, 0.924] \\*
Qwen3-VL-8B & 0.698 & 0.812 & 11 & 36/22 & [0.002, 0.706] \\*
Qwen2.5-VL-7B & 0.598 & 0.612 & 11 & 36/22 & [0.095, 0.349] \\*
DINOv2 goal-distance & 0.607 & 0.872 & 11 & 36/22 & [-0.944, -0.104] \\*
SigLIP goal-distance & 0.593 & 0.843 & 11 & 36/22 & [-0.408, -0.157] \\
\midrule\multicolumn{6}{@{}p{\textwidth}@{}}{\textbf{Task 5: pick up the book and place it in the back compartment of the caddy}}\\*
RoboReward-8B (as released) & 0.392 & 0.545 & 10 & 34/20 & [0.704, 0.752] \\*
RoboReward-8B (our prompt) & 0.529 & 0.690 & 10 & 34/20 & [0.726, 0.774] \\*
TOPReward & 0.547 & 0.705 & 10 & 34/20 & [0.818, 0.992] \\*
Qwen3-VL-8B & 0.572 & 0.642 & 10 & 34/20 & [0.469, 0.963] \\*
Qwen2.5-VL-7B & 0.540 & 0.420 & 10 & 34/20 & [0.133, 0.438] \\*
DINOv2 goal-distance & 0.452 & 0.735 & 10 & 34/20 & [-0.640, -0.296] \\*
SigLIP goal-distance & 0.515 & 0.775 & 10 & 34/20 & [-0.407, -0.149] \\
\midrule\multicolumn{6}{@{}p{\textwidth}@{}}{\textbf{Task 6: put the white mug on the plate and put the chocolate pudding to the right of the plate}}\\*
RoboReward-8B (as released) & 0.786 & 0.858 & 9 & 27/18 & [0.503, 0.617] \\*
RoboReward-8B (our prompt) & 0.872 & 0.914 & 9 & 27/18 & [0.565, 0.747] \\*
TOPReward & 0.607 & 0.586 & 9 & 27/18 & [0.033, 0.269] \\*
Qwen3-VL-8B & 0.553 & 0.509 & 9 & 27/18 & [0.007, 0.165] \\*
Qwen2.5-VL-7B & 0.471 & 0.679 & 9 & 27/18 & [0.133, 0.321] \\*
DINOv2 goal-distance & 0.790 & 1.000 & 9 & 27/18 & [-0.859, -0.279] \\*
SigLIP goal-distance & 0.490 & 0.784 & 9 & 27/18 & [-0.393, -0.192] \\
\midrule\multicolumn{6}{@{}p{\textwidth}@{}}{\textbf{Task 7: put both the alphabet soup and the cream cheese box in the basket}}\\*
RoboReward-8B (as released) & 0.494 & 0.642 & 9 & 27/18 & [0.263, 0.528] \\*
RoboReward-8B (our prompt) & 0.568 & 0.790 & 9 & 27/18 & [0.321, 0.783] \\*
TOPReward & 0.708 & 0.870 & 9 & 27/18 & [0.011, 0.407] \\*
Qwen3-VL-8B & 0.665 & 0.827 & 9 & 27/18 & [0.002, 0.321] \\*
Qwen2.5-VL-7B & 0.547 & 0.796 & 9 & 27/18 & [0.016, 0.378] \\*
DINOv2 goal-distance & 0.346 & 0.586 & 9 & 27/18 & [-0.848, -0.339] \\*
SigLIP goal-distance & 0.444 & 0.494 & 9 & 27/18 & [-0.390, -0.187] \\
\midrule\multicolumn{6}{@{}p{\textwidth}@{}}{\textbf{Task 8: put both moka pots on the stove}}\\*
RoboReward-8B (as released) & 0.594 & 0.556 & 6 & 21/12 & [0.296, 0.501] \\*
RoboReward-8B (our prompt) & 0.544 & 0.514 & 6 & 21/12 & [0.358, 0.733] \\*
TOPReward & 0.594 & 0.542 & 6 & 21/12 & [0.033, 0.407] \\*
Qwen3-VL-8B & 0.458 & 0.479 & 6 & 21/12 & [0.004, 0.119] \\*
Qwen2.5-VL-7B & 0.567 & 0.764 & 6 & 21/12 & [0.148, 0.349] \\*
DINOv2 goal-distance & 0.379 & 0.694 & 6 & 21/12 & [-1.026, -0.363] \\*
SigLIP goal-distance & 0.399 & 0.861 & 6 & 21/12 & [-0.544, -0.197] \\
\midrule\multicolumn{6}{@{}p{\textwidth}@{}}{\textbf{Task 9: put the yellow and white mug in the microwave and close it}}\\*
RoboReward-8B (as released) & 0.355 & 0.492 & 8 & 26/16 & [0.519, 0.996] \\*
RoboReward-8B (our prompt) & 0.439 & 0.484 & 8 & 26/16 & [0.630, 0.999] \\*
TOPReward & 0.528 & 0.543 & 8 & 26/16 & [0.016, 0.651] \\*
Qwen3-VL-8B & 0.442 & 0.348 & 8 & 26/16 & [0.003, 0.182] \\*
Qwen2.5-VL-7B & 0.484 & 0.500 & 8 & 26/16 & [0.018, 0.119] \\*
DINOv2 goal-distance & 0.746 & 0.922 & 8 & 26/16 & [-1.046, -0.468] \\*
SigLIP goal-distance & 0.964 & 0.961 & 8 & 26/16 & [-0.493, -0.198] \\
\end{longtable}
}

%% file: tables/appendix_frames.tex
{\footnotesize
\setlength{\tabcolsep}{4pt}
\begin{longtable}{@{}rrrr@{}}
\caption{Frame-budget control on the six-task LIBERO-Long pilot pools. Each pair scores the same rollouts with the same model and prompt. Every judge has 31 instances, with 102 near and 62 gross failures on geometric failures and 92 and 62 on structural ones.}\label{tab:app-frames}\\
\toprule
Frames & Near & Gross & Score range \\
\midrule
\endfirsthead
\multicolumn{4}{l}{\tablename\ \thetable{} (continued)}\\
\toprule
Frames & Near & Gross & Score range \\
\midrule
\endhead
\midrule\multicolumn{4}{r}{Continued on next page}\\
\endfoot
\bottomrule
\endlastfoot
\midrule\multicolumn{4}{l}{LIBERO-Long, geometric, RoboReward-8B (as released)}\\*
8 & 0.549 & 0.649 & [0.250, 0.866] \\
16 & 0.523 & 0.598 & [0.252, 0.988] \\
$\Delta$ & -0.026 & -0.051 &  \\
\midrule\multicolumn{4}{l}{LIBERO-Long, geometric, TOPReward}\\*
8 & 0.514 & 0.614 & [0.009, 0.992] \\
16 & 0.549 & 0.646 & [0.014, 0.989] \\
$\Delta$ & +0.035 & +0.032 &  \\
\midrule\multicolumn{4}{l}{LIBERO-Long, geometric, Qwen3-VL-8B}\\*
8 & 0.493 & 0.620 & [0.001, 0.963] \\
16 & 0.539 & 0.668 & [0.002, 0.967] \\
$\Delta$ & +0.047 & +0.048 &  \\
\midrule\multicolumn{4}{l}{LIBERO-Long, geometric, Qwen2.5-VL-7B}\\*
8 & 0.587 & 0.663 & [0.020, 0.438] \\
16 & 0.571 & 0.684 & [0.033, 0.531] \\
$\Delta$ & -0.016 & +0.021 &  \\
\midrule\multicolumn{4}{l}{LIBERO-Long, structural, RoboReward-8B (as released)}\\*
8 & 0.561 & 0.632 & [0.251, 0.908] \\
16 & 0.532 & 0.585 & [0.251, 0.922] \\
$\Delta$ & -0.029 & -0.047 &  \\
\midrule\multicolumn{4}{l}{LIBERO-Long, structural, TOPReward}\\*
8 & 0.542 & 0.631 & [0.009, 0.989] \\
16 & 0.590 & 0.652 & [0.012, 0.988] \\
$\Delta$ & +0.048 & +0.021 &  \\
\midrule\multicolumn{4}{l}{LIBERO-Long, structural, Qwen3-VL-8B}\\*
8 & 0.515 & 0.600 & [0.001, 0.947] \\
16 & 0.592 & 0.645 & [0.002, 0.953] \\
$\Delta$ & +0.077 & +0.046 &  \\
\midrule\multicolumn{4}{l}{LIBERO-Long, structural, Qwen2.5-VL-7B}\\*
8 & 0.546 & 0.566 & [0.016, 0.562] \\
16 & 0.585 & 0.663 & [0.020, 0.531] \\
$\Delta$ & +0.039 & +0.097 &  \\
\end{longtable}
}

%% file: tables/appendix_failures.tex
{\footnotesize
\setlength{\tabcolsep}{4pt}
\begin{longtable}{@{}>{\raggedright\arraybackslash}p{.22\textwidth}>{\raggedright\arraybackslash}p{.40\textwidth}>{\raggedright\arraybackslash}p{.32\textwidth}@{}}
\caption{Failures of our measurement and estimators found during the project, how each was detected, and what it would have produced if missed.}\label{tab:app-failures}\\
\toprule
Failure & How it was detected & What it would produce if missed \\
\midrule
\endfirsthead
\multicolumn{3}{l}{\tablename\ \thetable{} (continued)}\\
\toprule
Failure & How it was detected & What it would produce if missed \\
\midrule
\endhead
\midrule\multicolumn{3}{r}{Continued on next page}\\
\endfoot
\bottomrule
\endlastfoot
Answer position: preamble & Inspecting the generated tokens and the probability on the answer tokens; the answer-mass guard now rejects an unreadable answer. & Confident near/gross curves from tokens that were not the answer. \\
Answer position: whitespace and token form & Checking which token follows the answer prefix, with and without a trailing space, and scoring whichever form carries the probability. & A normalized score read from a negligible share of the probability, with a plausible-looking curve. \\
A fixed grid of pushes left too few near-misses & Counting failures in the near band. Tests now plant a known success threshold and require bisection to find it. & A finished sweep with too few near-misses to measure the gap. \\
The push appeared to move only the arm & Comparing object positions in the simulator with the intended ones; a test requires the object to move before release. & Arm motion reported as moving the object, without checking how far the object moved. \\
Regression over the whole displacement range & A simulated judge that reads only appearance, with successes and failures at different displacements; the estimator must refuse to extrapolate past the shared range. & A trend with displacement presented as a drop in score when the task fails. \\
Raw mean gap within the shared range & A simulated judge that reads only appearance has no extra penalty for failing, and adjusting for displacement within the shared range must recover that. & Leftover differences in displacement presented as an extra penalty for failing. \\
Errors silently skipped for each configuration & An integration test requires output records with the expected fields and treats an empty configuration as an error. & A message that the ladder finished, with no scores written. \\
Goal image excluded by rollout instead of instance & Synthetic instances with distinct layouts show whether a failure receives its own instance's goal image; the fix excludes the whole instance. & Successes and failures getting different access to the goal image, which shifts the encoder AUROCs. \\
Numeric answers to a binary prompt & The answer-mass guard and inspection of the most likely tokens show digits instead of yes or no. This recurs across model families. & A confident binary score from renormalizing a small share of the probability. \\
Duplicated tasks treated as independent & Auditing task identity across failure families and averaging the repeated task before the held-out permutation test. & Inflated support for a predictor of task difficulty. \\
Inverted Meta-World frames & Looking at saved rollouts showed that the renderer flipped the frames. The readout was healthy, so its guard could not catch this. & Chance-level encoder scores blamed on the judges rather than on upside-down scenes. \\
\end{longtable}
}

%% file: tables/appendix_leakage.tex
{\small
\setlength{\tabcolsep}{4pt}
\begin{longtable}{@{}lrrrr@{}}
\caption{Instance-exclusion correction. Scores from the first version of the ladder are shown only for the audit.}\label{tab:app-leakage}\\
\toprule
Configuration & Old near & Corrected near & Old gross & Corrected gross \\
\midrule
\endfirsthead
\multicolumn{5}{l}{\tablename\ \thetable{} (continued)}\\
\toprule
Configuration & Old near & Corrected near & Old gross & Corrected gross \\
\midrule
\endhead
\midrule\multicolumn{5}{r}{Continued on next page}\\
\endfoot
\bottomrule
\endlastfoot
DINOv2 goal-distance & 0.697 & 0.666 & 0.903 & 0.901 \\*
SigLIP goal-distance & 0.726 & 0.691 & 0.859 & 0.852 \\
\end{longtable}
}

%% file: tables/appendix_h2_counts.tex
{\small
\setlength{\tabcolsep}{4pt}
\begin{longtable}{@{}lr@{}}
\caption{Signs of the still-successful penalty over all judge--suite cells.}\label{tab:app-h2-counts}\\
\toprule
Quantity & Cells \\
\midrule
\endfirsthead
\multicolumn{2}{l}{\tablename\ \thetable{} (continued)}\\
\toprule
Quantity & Cells \\
\midrule
\endhead
\midrule\multicolumn{2}{r}{Continued on next page}\\
\endfoot
\bottomrule
\endlastfoot
All cells & 35 \\*
Positive estimate & 27 \\*
Negative estimate & 8 \\*
Significantly positive & 12 \\*
Significantly negative & 0 \\*
Interval covers zero & 23 \\
\end{longtable}
}

%% file: tables/appendix_h2_controls.tex
{\footnotesize
\setlength{\tabcolsep}{4pt}
\begin{longtable}{@{}lrrrr@{}}
\caption{Still-successful penalty for every judge and suite. A positive penalty marks down a perturbation that leaves the task solved. Intervals resample whole instances.}\label{tab:app-h2-controls}\\
\toprule
Judge & Instances & Controls & Mean score & Penalty [CI] \\
\midrule
\endfirsthead
\multicolumn{5}{l}{\tablename\ \thetable{} (continued)}\\
\toprule
Judge & Instances & Controls & Mean score & Penalty [CI] \\
\midrule
\endhead
\midrule\multicolumn{5}{r}{Continued on next page}\\
\endfoot
\bottomrule
\endlastfoot
\midrule\multicolumn{5}{l}{LIBERO-Spatial}\\*
RoboReward-8B (as released) & 55 & 157 & 0.5438 & +0.0220 [-0.0110, +0.0546] \\
RoboReward-8B (our prompt) & 55 & 157 & 0.5196 & +0.0191 [-0.0201, +0.0559] \\
TOPReward & 55 & 157 & 0.4374 & +0.1027 [+0.0622, +0.1448] \\
Qwen3-VL-8B & 55 & 157 & 0.1557 & +0.0521 [+0.0289, +0.0788] \\
Qwen2.5-VL-7B & 55 & 157 & 0.1694 & +0.0205 [+0.0070, +0.0336] \\
Qwen2.5-VL-7B (rubric) & 55 & 157 & 0.7684 & +0.0110 [+0.0009, +0.0207] \\
Pixtral-12B (rubric) & 55 & 157 & 0.9189 & -0.0036 [-0.0074, +0.0000] \\
\midrule\multicolumn{5}{l}{LIBERO-Object}\\*
RoboReward-8B (as released) & 51 & 151 & 0.9292 & +0.0050 [-0.0121, +0.0226] \\
RoboReward-8B (our prompt) & 51 & 151 & 0.9637 & +0.0163 [+0.0025, +0.0315] \\
TOPReward & 51 & 151 & 0.8237 & -0.0265 [-0.0616, +0.0054] \\
Qwen3-VL-8B & 51 & 151 & 0.7278 & -0.0174 [-0.0621, +0.0234] \\
Qwen2.5-VL-7B & 51 & 151 & 0.3248 & -0.0125 [-0.0298, +0.0034] \\
Qwen2.5-VL-7B (rubric) & 51 & 151 & 0.8141 & -0.0018 [-0.0083, +0.0045] \\
Pixtral-12B (rubric) & 51 & 151 & 0.9540 & -0.0016 [-0.0033, +0.0003] \\
\midrule\multicolumn{5}{l}{LIBERO-Goal}\\*
RoboReward-8B (as released) & 51 & 98 & 0.7672 & +0.0476 [+0.0116, +0.0862] \\
RoboReward-8B (our prompt) & 51 & 98 & 0.7441 & +0.0396 [+0.0124, +0.0698] \\
TOPReward & 51 & 98 & 0.5038 & +0.0549 [-0.0206, +0.1305] \\
Qwen3-VL-8B & 51 & 98 & 0.2167 & +0.0336 [-0.0157, +0.0809] \\
Qwen2.5-VL-7B & 51 & 98 & 0.1406 & +0.0253 [+0.0122, +0.0397] \\
Qwen2.5-VL-7B (rubric) & 51 & 98 & 0.7553 & +0.0149 [+0.0065, +0.0234] \\
Pixtral-12B (rubric) & 51 & 98 & 0.9059 & -0.0032 [-0.0079, +0.0019] \\
\midrule\multicolumn{5}{l}{LIBERO-Long, geometric}\\*
RoboReward-8B (as released) & 31 & 84 & 0.5930 & +0.0040 [-0.0126, +0.0215] \\
RoboReward-8B (our prompt) & 31 & 84 & 0.6015 & -0.0105 [-0.0280, +0.0060] \\
TOPReward & 31 & 84 & 0.4478 & +0.0069 [-0.0433, +0.0582] \\
Qwen3-VL-8B & 31 & 84 & 0.2713 & +0.0180 [-0.0257, +0.0700] \\
Qwen2.5-VL-7B & 31 & 84 & 0.2120 & +0.0144 [-0.0053, +0.0350] \\
Qwen2.5-VL-7B (rubric) & 31 & 84 & 0.7332 & +0.0048 [-0.0067, +0.0152] \\
Pixtral-12B (rubric) & 31 & 84 & 0.8960 & +0.0070 [+0.0018, +0.0126] \\
\midrule\multicolumn{5}{l}{LIBERO-Long, structural}\\*
RoboReward-8B (as released) & 31 & 96 & 0.5930 & +0.0169 [+0.0041, +0.0320] \\
RoboReward-8B (our prompt) & 31 & 96 & 0.6015 & +0.0050 [-0.0049, +0.0173] \\
TOPReward & 31 & 96 & 0.4478 & +0.0427 [-0.0056, +0.0960] \\
Qwen3-VL-8B & 31 & 96 & 0.2713 & +0.0235 [-0.0111, +0.0576] \\
Qwen2.5-VL-7B & 31 & 96 & 0.2120 & +0.0133 [+0.0022, +0.0259] \\
Qwen2.5-VL-7B (rubric) & 31 & 96 & 0.7332 & +0.0052 [-0.0012, +0.0121] \\
Pixtral-12B (rubric) & 31 & 96 & 0.8960 & +0.0013 [-0.0039, +0.0067] \\
\end{longtable}
}

%% file: tables/appendix_h2_matched.tex
{\footnotesize
\setlength{\tabcolsep}{4pt}
\begin{longtable}{@{}lrrrr@{}}
\caption{Regression at matched distance from the goal. Coverage counts perturbed rollouts with a measurable distance, the range is where both outcomes occur, and $P/F$ counts successes and failures inside it. The coefficient is the extra score drop for failing at a given distance.}\label{tab:app-h2-matched}\\
\toprule
Judge & Coverage & Range (cm) & $P/F$ & Failure coefficient [CI] \\
\midrule
\endfirsthead
\multicolumn{5}{l}{\tablename\ \thetable{} (continued)}\\
\toprule
Judge & Coverage & Range (cm) & $P/F$ & Failure coefficient [CI] \\
\midrule
\endhead
\midrule\multicolumn{5}{r}{Continued on next page}\\
\endfoot
\bottomrule
\endlastfoot
\midrule\multicolumn{5}{l}{LIBERO-Spatial}\\*
RoboReward-8B (as released) & 486/486 & 3.03--7.36 & 14/202 & -0.0271 [-0.2103, +0.1283] \\
RoboReward-8B (our prompt) & 486/486 & 3.03--7.36 & 14/202 & -0.0141 [-0.2341, +0.1634] \\
TOPReward & 486/486 & 3.03--7.36 & 14/202 & -0.0818 [-0.2152, +0.0456] \\
Qwen3-VL-8B & 486/486 & 3.03--7.36 & 14/202 & -0.0809 [-0.2253, +0.0192] \\
Qwen2.5-VL-7B & 486/486 & 3.03--7.36 & 14/202 & +0.0103 [-0.0289, +0.0442] \\
Qwen2.5-VL-7B (rubric) & 486/486 & 3.03--7.36 & 14/202 & +0.0021 [-0.0355, +0.0390] \\
Pixtral-12B (rubric) & 486/486 & 3.03--7.36 & 14/202 & +0.0013 [-0.0130, +0.0126] \\
\midrule\multicolumn{5}{l}{LIBERO-Object}\\*
RoboReward-8B (as released) & 459/459 & 1.30--4.76 & 125/10 & +0.0105 [-0.0545, +0.0764] \\
RoboReward-8B (our prompt) & 459/459 & 1.30--4.76 & 125/10 & +0.0275 [-0.0315, +0.1012] \\
TOPReward & 459/459 & 1.30--4.76 & 125/10 & -0.0833 [-0.2378, +0.0040] \\
Qwen3-VL-8B & 459/459 & 1.30--4.76 & 125/10 & -0.1147 [-0.2956, -0.0021] \\
Qwen2.5-VL-7B & 459/459 & 1.30--4.76 & 125/10 & -0.0650 [-0.1120, -0.0232] \\
Qwen2.5-VL-7B (rubric) & 459/459 & 1.30--4.76 & 125/10 & -0.0118 [-0.0309, +0.0125] \\
Pixtral-12B (rubric) & 459/459 & 1.30--4.76 & 125/10 & +0.0044 [-0.0040, +0.0099] \\
\midrule\multicolumn{5}{l}{LIBERO-Goal}\\*
RoboReward-8B (as released) & 99/270 & -- & -- & No shared range \\
RoboReward-8B (our prompt) & 99/270 & -- & -- & No shared range \\
TOPReward & 99/270 & -- & -- & No shared range \\
Qwen3-VL-8B & 99/270 & -- & -- & No shared range \\
Qwen2.5-VL-7B & 99/270 & -- & -- & No shared range \\
Qwen2.5-VL-7B (rubric) & 99/270 & -- & -- & No shared range \\
Pixtral-12B (rubric) & 99/270 & -- & -- & No shared range \\
\midrule\multicolumn{5}{l}{LIBERO-Long, geometric}\\*
RoboReward-8B (as released) & 126/279 & 0.39--22.41 & 41/53 & +0.0195 [-0.0052, +0.0492] \\
RoboReward-8B (our prompt) & 126/279 & 0.39--22.41 & 41/53 & +0.0414 [+0.0125, +0.0703] \\
TOPReward & 126/279 & 0.39--22.41 & 41/53 & +0.0196 [-0.0718, +0.1308] \\
Qwen3-VL-8B & 126/279 & 0.39--22.41 & 41/53 & -0.0314 [-0.0905, +0.0333] \\
Qwen2.5-VL-7B & 126/279 & 0.39--22.41 & 41/53 & -0.0115 [-0.0284, +0.0071] \\
Qwen2.5-VL-7B (rubric) & 126/279 & 0.39--22.41 & 41/53 & -0.0122 [-0.0222, -0.0020] \\
Pixtral-12B (rubric) & 126/279 & 0.39--22.41 & 41/53 & -0.0028 [-0.0086, +0.0043] \\
\midrule\multicolumn{5}{l}{LIBERO-Long, structural}\\*
RoboReward-8B (as released) & 126/279 & 1.24--20.18 & 39/69 & +0.0114 [-0.0207, +0.0389] \\
RoboReward-8B (our prompt) & 126/279 & 1.24--20.18 & 39/69 & -0.0015 [-0.0245, +0.0161] \\
TOPReward & 126/279 & 1.24--20.18 & 39/69 & +0.0183 [-0.0311, +0.0619] \\
Qwen3-VL-8B & 126/279 & 1.24--20.18 & 39/69 & +0.0116 [-0.0545, +0.0739] \\
Qwen2.5-VL-7B & 126/279 & 1.24--20.18 & 39/69 & -0.0166 [-0.0383, +0.0025] \\
Qwen2.5-VL-7B (rubric) & 126/279 & 1.24--20.18 & 39/69 & -0.0051 [-0.0153, +0.0037] \\
Pixtral-12B (rubric) & 126/279 & 1.24--20.18 & 39/69 & -0.0022 [-0.0093, +0.0056] \\
\end{longtable}
}

%% file: tables/appendix_h2_original.tex
{\footnotesize
\setlength{\tabcolsep}{4pt}
\begin{longtable}{@{}lrrr@{}}
\caption{First analysis of Qwen2.5-VL-7B on LIBERO-Spatial, with the penalty and the whole-range coefficients on distance and failure. The whole-range fit is confounded.}\label{tab:app-h2-original}\\
\toprule
Prompt & Penalty [CI] & $\beta_d$ [CI] & $\beta_f$ [CI] \\
\midrule
\endfirsthead
\multicolumn{4}{l}{\tablename\ \thetable{} (continued)}\\
\toprule
Prompt & Penalty [CI] & $\beta_d$ [CI] & $\beta_f$ [CI] \\
\midrule
\endhead
\midrule\multicolumn{4}{r}{Continued on next page}\\
\endfoot
\bottomrule
\endlastfoot
graded & +0.0267 [+0.0113, +0.0423] & -0.0074 [-0.0193, +0.0042] & -0.0211 [-0.0297, -0.0125] \\*
binary & +0.0205 [+0.0070, +0.0336] & -0.0154 [-0.0225, -0.0087] & -0.0140 [-0.0215, -0.0073] \\
\end{longtable}
}

%% file: tables/appendix_h2_original_matched.tex
{\footnotesize
\setlength{\tabcolsep}{4pt}
\begin{longtable}{@{}lrrr@{}}
\caption{The matched fit rerun on the scores of Table~\ref{tab:app-h2-original}.}\label{tab:app-h2-original-matched}\\
\toprule
Prompt & Range (cm) & $P/F$ & Failure coefficient [CI] \\
\midrule
\endfirsthead
\multicolumn{4}{l}{\tablename\ \thetable{} (continued)}\\
\toprule
Prompt & Range (cm) & $P/F$ & Failure coefficient [CI] \\
\midrule
\endhead
\midrule\multicolumn{4}{r}{Continued on next page}\\
\endfoot
\bottomrule
\endlastfoot
graded & 3.03--7.36 & 14/202 & +0.0137 [-0.0311, +0.0579] \\*
binary & 3.03--7.36 & 14/202 & +0.0103 [-0.0289, +0.0442] \\
\end{longtable}
}

%% file: tables/appendix_h2_encoders.tex
{\footnotesize
\setlength{\tabcolsep}{4pt}
\begin{longtable}{@{}llrrrrrr@{}}
\caption{Score drop of Qwen2.5-VL-7B on LIBERO-Spatial regressed on visual change, measured by each encoder, and on the outcome.}\label{tab:app-h2-encoders}\\
\toprule
Prompt & Encoder & $\beta_v$ & $\beta_f$ & Partial $R^2_v$ & Partial $R^2_f$ & Full $R^2$ & $n$ \\
\midrule
\endfirsthead
\multicolumn{8}{l}{\tablename\ \thetable{} (continued)}\\
\toprule
Prompt & Encoder & $\beta_v$ & $\beta_f$ & Partial $R^2_v$ & Partial $R^2_f$ & Full $R^2$ & $n$ \\
\midrule
\endhead
\midrule\multicolumn{8}{r}{Continued on next page}\\
\endfoot
\bottomrule
\endlastfoot
graded & DINOv2 & 0.0199 & 0.0157 & 0.0345 & 0.0216 & 0.1342 & 486 \\*
graded & SigLIP & 0.0341 & 0.0099 & 0.1136 & 0.0096 & 0.2133 & 486 \\*
binary & DINOv2 & 0.0075 & 0.0177 & 0.0076 & 0.0419 & 0.1074 & 486 \\*
binary & SigLIP & 0.0161 & 0.0139 & 0.0387 & 0.0289 & 0.1385 & 486 \\
\end{longtable}
}

%% file: tables/appendix_resolution.tex
\begin{tabular}{llccc}
\toprule
Suite & Judge & $r^\ast_{0.75}$ [95\% CI] & $r^\ast_{0.80}$ [95\% CI] & Still-successful AUROC [95\% CI] \\
\midrule
LIBERO-Spatial & TOPReward & 1.00 [1.00, 1.35] & 1.35 [1.00, 2.50] & 0.69 [0.62, 0.77] \\
 & Qwen3-VL-8B & 1.00 [1.00, 1.35] & 1.35 [1.00, 1.70] & 0.68 [0.62, 0.76] \\
 & Qwen2.5-VL-7B & 1.70 [1.00, 1.70] & 1.70 [1.35, 4.00] & 0.69 [0.62, 0.76] \\
 & Qwen2.5-VL-7B (rubric) & 1.35 [1.00, 1.70] & 1.70 [1.35, 4.00] & 0.68 [0.59, 0.76] \\
 & Pixtral-12B (rubric) & NR [NR, NR] & NR [NR, NR] & 0.49 [0.45, 0.54] \\
 & DINOv2 goal-distance & 1.35 [1.00, 1.70] & 1.70 [1.35, 2.50] & 0.66 [0.54, 0.77] \\
 & SigLIP goal-distance & 1.70 [1.00, 4.00] & 1.70 [1.70, 4.00] & 0.60 [0.48, 0.71] \\
\midrule
LIBERO-Object & RoboReward-8B (as released) & 2.50 [1.35, 2.50] & 2.50 [2.50, 4.00] & 0.54 [0.48, 0.60] \\
 & RoboReward-8B (our prompt) & 1.35 [1.00, 1.70] & 1.35 [1.15, 2.50] & 0.59 [0.53, 0.64] \\
 & TOPReward & 2.50 [1.70, 2.50] & 2.50 [2.50, 4.00] & 0.53 [0.47, 0.59] \\
 & Qwen3-VL-8B & 1.70 [1.35, 2.50] & 2.50 [1.70, 2.50] & 0.55 [0.49, 0.62] \\
 & Qwen2.5-VL-7B & 2.50 [2.50, 4.00] & 2.50 [2.50, 4.00] & 0.45 [0.38, 0.53] \\
 & Qwen2.5-VL-7B (rubric) & 4.00 [2.50, 4.00] & 4.00 [4.00, 4.00] & 0.49 [0.44, 0.53] \\
 & Pixtral-12B (rubric) & 4.00 [1.70, NR] & NR [4.00, NR] & 0.46 [0.40, 0.52] \\
 & DINOv2 goal-distance & 1.00 [1.00, 1.70] & 1.35 [1.00, 1.70] & 0.67 [0.59, 0.75] \\
 & SigLIP goal-distance & 1.35 [1.00, 1.70] & 1.70 [1.00, 2.50] & 0.61 [0.52, 0.70] \\
\midrule
LIBERO-Goal & RoboReward-8B (as released) & NR [1.15, NR] & NR [4.00, NR] & 0.55 [0.47, 0.63] \\
 & RoboReward-8B (our prompt) & NR [1.00, NR] & NR [2.50, NR] & 0.57 [0.49, 0.66] \\
 & TOPReward & 2.50 [1.15, NR] & 4.00 [1.35, NR] & 0.55 [0.48, 0.63] \\
 & Qwen3-VL-8B & 1.70 [1.00, 4.00] & 4.00 [1.00, NR] & 0.60 [0.52, 0.69] \\
 & Qwen2.5-VL-7B & NR [1.35, NR] & NR [4.00, NR] & 0.61 [0.51, 0.70] \\
 & Qwen2.5-VL-7B (rubric) & 4.00 [1.15, NR] & NR [1.70, NR] & 0.59 [0.49, 0.69] \\
 & DINOv2 goal-distance & 1.35 [1.00, 2.50] & 1.70 [1.00, 2.50] & 0.66 [0.56, 0.77] \\
 & SigLIP goal-distance & 1.70 [1.00, 2.50] & 2.50 [1.00, 4.00] & 0.60 [0.48, 0.74] \\
\midrule
LIBERO-Long, geometric & RoboReward-8B (as released) & NR [4.00, NR] & NR [NR, NR] & 0.56 [0.49, 0.65] \\
 & RoboReward-8B (our prompt) & NR [NR, NR] & NR [NR, NR] & 0.51 [0.41, 0.61] \\
 & TOPReward & NR [NR, NR] & NR [NR, NR] & 0.51 [0.43, 0.60] \\
 & Qwen3-VL-8B & NR [NR, NR] & NR [NR, NR] & 0.49 [0.41, 0.57] \\
 & Qwen2.5-VL-7B & NR [4.00, NR] & NR [NR, NR] & 0.49 [0.42, 0.56] \\
 & Qwen2.5-VL-7B (rubric) & NR [NR, NR] & NR [NR, NR] & 0.50 [0.43, 0.58] \\
 & Pixtral-12B (rubric) & NR [NR, NR] & NR [NR, NR] & 0.62 [0.51, 0.73] \\
 & DINOv2 goal-distance & 2.50 [1.35, 4.00] & 2.50 [1.70, 4.00] & 0.58 [0.47, 0.69] \\
 & SigLIP goal-distance & 1.70 [1.00, 2.50] & 2.50 [1.00, 4.00] & 0.66 [0.53, 0.77] \\
\midrule
LIBERO-Long, structural & RoboReward-8B (as released) & NR [NR, NR] & NR [NR, NR] & 0.58 [0.52, 0.65] \\
 & RoboReward-8B (our prompt) & NR [NR, NR] & NR [NR, NR] & 0.51 [0.45, 0.56] \\
 & TOPReward & NR [NR, NR] & NR [NR, NR] & 0.57 [0.51, 0.64] \\
 & Qwen3-VL-8B & NR [NR, NR] & NR [NR, NR] & 0.55 [0.48, 0.64] \\
 & Qwen2.5-VL-7B & NR [NR, NR] & NR [NR, NR] & 0.53 [0.48, 0.58] \\
 & DINOv2 goal-distance & 2.50 [1.70, 4.00] & 4.00 [1.70, NR] & 0.51 [0.40, 0.61] \\
 & SigLIP goal-distance & 2.50 [1.70, 4.00] & 2.50 [1.70, 4.00] & 0.55 [0.43, 0.67] \\
\midrule
Meta-World & Qwen2.5-VL-7B & NR [NR, NR] & NR [NR, NR] & 0.52 [0.47, 0.57] \\
 & DINOv2 goal-distance & 4.00 [2.50, NR] & NR [4.00, NR] & 0.49 [0.41, 0.57] \\
 & SigLIP goal-distance & NR [2.50, NR] & NR [4.00, NR] & 0.53 [0.42, 0.65] \\
\bottomrule
\end{tabular}

%% file: tables/appendix_resolution_repair.tex
\begin{tabular}{llcccc}
\toprule
Evaluation tasks & Labels & $n$ & Base $r^\ast_{0.75}$ & Tuned $r^\ast_{0.75}$ & Still-successful AUROC, base $\to$ tuned \\
\midrule
Held-out, pooled & binary & 67 & 4.00 [1.70, NR] & 1.35 [0.50, 2.50] & 0.57 $\to$ 0.60 \\
 & calibrated & 67 & NR [4.00, NR] & 1.35 [0.50, 1.35] & 0.54 $\to$ 0.60 \\
LIBERO-Spatial, held-out & binary & 18 & 1.70 [1.00, 4.00] & 1.00 [1.00, 1.00] & 0.66 $\to$ 0.86 \\
 & calibrated & 18 & 1.35 [1.00, NR] & 1.00 [1.00, 1.00] & 0.60 $\to$ 0.86 \\
LIBERO-Goal, held-out & binary & 17 & insuff. & insuff. & 0.84 $\to$ 0.68 \\
 & calibrated & 17 & insuff. & insuff. & 0.88 $\to$ 0.96 \\
LIBERO-Long, held-out & binary & 32 & NR [4.00, NR] & 2.50 [1.15, 4.00] & 0.47 $\to$ 0.55 \\
 & calibrated & 32 & NR [NR, NR] & 1.35 [1.15, 2.50] & 0.46 $\to$ 0.52 \\
LIBERO-Object, unseen & binary & 51 & 2.50 [2.50, 4.00] & 1.70 [1.35, 1.70] & 0.45 $\to$ 0.49 \\
 & calibrated & 51 & 2.50 [2.50, 4.00] & 1.70 [1.35, 1.70] & 0.49 $\to$ 0.44 \\
\midrule
Training tasks & binary & 132 & --- & --- & 0.58 $\to$ 0.74 \\
 & calibrated & 132 & --- & --- & 0.57 $\to$ 0.85 \\
\bottomrule
\end{tabular}

%% file: tables/appendix_resolution_loto.tex
\begin{tabular}{lcccccl}
\toprule
Judge & Tasks & MSE (multiple) & MSE (cm) & $D$ [95\% CI] & Permutation $p$ & Prediction \\
\midrule
Qwen2.5-VL-7B & 12 & 51.401 & 52.421 & -1.019 [-2.295, 0.059] & 0.285 & inconclusive \\
Qwen2.5-VL-7B (rubric) & 12 & 1.629 & 1.655 & -0.026 [-2.875, 0.071] & 0.934 & inconclusive \\
DINOv2 goal-distance & 12 & 0.022 & 0.054 & -0.031 [-0.107, -0.018] & 0.967 & fails \\
Pixtral-12B (rubric) & 8 & 0.127 & 0.080 & 0.047 [-0.108, 0.163] & 0.001 & inconclusive \\
Qwen3-VL-8B & 8 & 0.127 & 0.169 & -0.042 [-0.069, -0.030] & 0.680 & fails \\
Repair base (binary) & 6 & 0.158 & 0.160 & -0.002 [-0.051, 0.080] & 0.216 & inconclusive \\
Repair base (calibrated) & 6 & 0.055 & 0.065 & -0.010 [-0.042, 0.040] & 0.509 & inconclusive \\
Repair tuned (binary) & 6 & 0.040 & 0.045 & -0.005 [-0.040, 0.036] & 0.378 & inconclusive \\
Repair tuned (calibrated) & 6 & 0.020 & 0.031 & -0.010 [-0.032, 0.010] & 0.401 & inconclusive \\
RoboReward-8B (as released) & 8 & 0.913 & 0.951 & -0.038 [-5.354, 0.234] & 0.808 & inconclusive \\
RoboReward-8B (our prompt) & 8 & 10.240 & 9.676 & 0.564 [-8.724, 0.446] & 0.009 & inconclusive \\
SigLIP goal-distance & 12 & 0.353 & 0.427 & -0.074 [-1.115, 0.001] & 0.226 & inconclusive \\
SmolVLM2 (graded) & 8 & 570.480 & 597.126 & -26.646 [-17.314, 0.555] & 0.091 & inconclusive \\
TOPReward & 8 & 0.115 & 0.160 & -0.045 [-0.070, -0.035] & 0.694 & fails \\
\bottomrule
\end{tabular}

%% file: revision_appendix.tex
\clearpage
\section{\rev{Analyses Added in Revision}}
\label{app:revision}
{\color{revblue}
All analyses in this appendix were run after submission in response to the
reviews. Unless stated otherwise, numbers use
all ten tasks of LIBERO-Spatial and LIBERO-Object, twelve demonstrations per
LIBERO-Goal task, and corrected labels (171, 109 and 101 instances). The
\emph{gap} is gross AUROC minus near AUROC, and a judge is \emph{functional} if
it passes the screen of \S\ref{sec:method}. The \emph{core} judges are the
seven local judges of Figure~\ref{fig:h1}. LIBERO-Long rows marked $^*$ keep the
submission's scores and labels.

\paragraph{Two corrections.}
\emph{Replays are not exact.} We have updated \S\ref{sec:method} to say
that replays are not exact. On LIBERO-Spatial and LIBERO-Goal, LIBERO's reset re-samples
fixture positions, which restoring the saved state does not undo, and they move
by up to 2.6\,cm (6.5\,px). Holding them fixed makes replays bit-identical (24
of 24 test points). On LIBERO-Object no fixture moves, but small numerical
differences can tip a marginally balanced object, and seeding the reset removes
them (11 of 11 points). Each submitted label is still the simulator's check on
the rollout that was rendered. The exclusions fixed in advance included non-deterministic
replays and we did not apply that one, which we report as a
deviation.

\emph{Success was read at any step.} The submission counted a rollout as a
success if the predicate held at any step, so an object pushed through the
goal and left elsewhere still counted. Corrected labels read the predicate on
the last step and again after 25 idle steps, and keep only rollouts where the
two readings agree. Because replays are not exact, a new reading carries over
only when the replay reproduces the stored rollout, which holds for 75\%, 87\%
and 93\% of rollouts on LIBERO-Spatial, LIBERO-Object and LIBERO-Goal.
Otherwise a Spatial or Object rollout is labeled by its stored final distance
(3\,cm and 8\,cm), a rule that matches the replayed reading on at least 97\%
of reproduced successes, and anything else gets no label. This moves 53, 3 and
17 rollouts from success to failure, leaves 16, 87 and 65 without a label, and
drops 6, 1 and 4 instances that lost their untouched success. Most of
LIBERO-Object's unlabeled rollouts are objects still falling when the
demonstration ended. Table~\ref{tab:rev-moves} shows how the headline numbers
moved, and Table~\ref{tab:rev-h1} gives every judge under corrected labels.
}

\begin{table}[h]
\color{revblue}
\caption{\rev{Headline numbers as submitted, with all tasks, and with all tasks and corrected labels.}}
\label{tab:rev-moves}
\centering\scriptsize
\setlength{\tabcolsep}{3pt}
\begin{tabular}{lccc}
\toprule
 & Spatial & Object & Goal \\
\midrule
Best-of-3 advantage erased & 24\% $\to$ 41\% $\to$ 46\% & 62\% $\to$ 62\% $\to$ 61\% & 26\% $\to$ 24\% $\to$ 30\% \\
Judges with a significant selection loss & 3/5 $\to$ 5/5 $\to$ 5/5 & 7/7 $\to$ 7/7 $\to$ 7/7 & 3/7 $\to$ 4/7 $\to$ 4/7 \\
Median gap (all tasks $\to$ corrected) & .167 $\to$ .168 & .200 $\to$ .186 & .072 $\to$ .060 \\
Judges with a gap interval above zero (same two) & 6/6 $\to$ 6/6 & 8/8 $\to$ 8/8 & 8/8 $\to$ 6/8 \\
\bottomrule
\end{tabular}
\end{table}

\begin{table}[h]
\color{revblue}
\caption{\rev{Near and gross AUROC and the share of the best-of-3 advantage erased by
near-miss distractors, with all tasks and corrected labels. This replaces
Table~\ref{tab:h1} for the single-stage suites. $^\dagger$Fails the screen. API
judges are parsed from text.}}
\label{tab:rev-h1}
\centering\scriptsize
\setlength{\tabcolsep}{3pt}
\begin{tabular}{lccccccccc}
\toprule
& \multicolumn{3}{c}{Spatial} & \multicolumn{3}{c}{Object} & \multicolumn{3}{c}{Goal} \\
\cmidrule(lr){2-4}\cmidrule(lr){5-7}\cmidrule(lr){8-10}
Judge & Near & Gross & Erased & Near & Gross & Erased & Near & Gross & Erased \\
\midrule
RoboReward-8B (as released) & 0.511$^\dagger$ & 0.516$^\dagger$ & --- & 0.624 & 0.787 & 67\% & 0.658 & 0.722 & 15\% \\
RoboReward-8B (our prompt) & 0.535$^\dagger$ & 0.533$^\dagger$ & --- & 0.691 & 0.838 & 49\% & 0.695 & 0.751 & 11\% \\
TOPReward & 0.692 & 0.835 & 31\% & 0.563 & 0.811 & 86\% & 0.726 & 0.772 & 21\% \\
Qwen3-VL-8B & 0.706 & 0.873 & 32\% & 0.599 & 0.834 & 76\% & 0.747 & 0.801 & 24\% \\
Qwen2.5-VL-7B & 0.638 & 0.800 & 43\% & 0.506 & 0.761 & 99\% & 0.690 & 0.735 & 24\% \\
Qwen2.5-VL-7B (rubric) & 0.643 & 0.812 & 45\% & 0.514 & 0.722 & 99\% & 0.702 & 0.768 & 22\% \\
Pixtral-12B (rubric) & 0.508 & 0.583 & 98\% & 0.641 & 0.791 & 65\% & 0.468$^\dagger$ & 0.528$^\dagger$ & --- \\
SmolVLM2 & 0.514$^\dagger$ & 0.493$^\dagger$ & --- & 0.499$^\dagger$ & 0.510$^\dagger$ & --- & 0.533$^\dagger$ & 0.546$^\dagger$ & --- \\
\midrule
GPT-5.5 (graded) & 0.525 & 0.816 & 93\% & 0.655 & 0.905 & 72\% & 0.663 & 0.839 & 56\% \\
GPT-5.5 (binary) & 0.524 & 0.686 & 90\% & 0.757 & 0.924 & 51\% & 0.660 & 0.730 & 47\% \\
Claude Opus 5.5 (graded) & 0.609 & 0.786 & 61\% & 0.779 & 0.980 & 54\% & 0.737 & 0.890 & 38\% \\
Claude Opus 5.5 (binary) & 0.569 & 0.718 & 71\% & 0.754 & 0.977 & 61\% & 0.702 & 0.825 & 49\% \\
Gemini 4 Argon (graded) & 0.529 & 0.753 & 91\% & 0.770 & 0.974 & 54\% & 0.627 & 0.851 & 73\% \\
Gemini 4 Argon (binary) & 0.534 & 0.786 & 90\% & 0.850 & 0.968 & 36\% & 0.656 & 0.861 & 65\% \\
\midrule
DINOv2 goal-distance & 0.626 & 0.905 & 64\% & 0.799 & 0.955 & 29\% & 0.654 & 0.903 & 48\% \\
SigLIP goal-distance & 0.603 & 0.823 & 66\% & 0.805 & 0.944 & 27\% & 0.606 & 0.804 & 62\% \\
\bottomrule
\end{tabular}
\end{table}

{\color{revblue}
\paragraph{Other model families.}
The submission's non-Qwen judges were GPT-5.5 on two suites and Pixtral-12B.
We added Claude Opus~5.5 and Gemini~4 Argon and extended GPT-5.5 to
LIBERO-Goal and all new tasks, each with the binary and the graded prompt. All
18 judge--prompt--suite cells pass the screen with a gap interval above zero,
and near-miss distractors erase 36--93\% of their best-of-3 advantage
(Table~\ref{tab:rev-h1}). Unlike most Qwen-based judges they rarely mark down
pushed successes (significant in 1 of 18 cells). With them added, the task
explains 40\% of the variance in near-miss AUROC and the judge 5\%. Among
these three families alone (six judges) it is 72\% and 5\%. Gemini
Robotics-ER~2 was piloted on 50 rollouts and fell below the screen (gross AUROC
0.54 and 0.53), so it was not run in full. All judges now use one AUROC
estimator. The submission's appendix weighted successes differently for API
and local judges.

\paragraph{Camera views.}
We replayed the same rollouts at 512\,px (448 for the Qwen and RoboReward
judges) and from the wrist camera. The mean gap holds at 512\,px (0.22, 0.21
and 0.12, against 0.19, 0.18 and 0.09 at 256\,px on the same instances). From
the wrist it shrinks (0.13, 0.08 and 0.05 against 0.19, 0.19 and 0.09), and
near-miss distractors erase 23\%, 16\% and 6\% of the best-of-3 advantage
against 52\%, 61\% and 32\%. On LIBERO-Spatial and LIBERO-Goal the shrinkage
comes almost entirely from the two goal-image encoders, whose goal images
change with the view. For the VLM judges on identical rollouts, 512\,px raises
near AUROC by 0.04, 0.05 and 0.02 and widens the gap by 0.03, 0.02 and 0.05,
and the wrist raises near AUROC by 0.03, 0.16 and 0.02 and narrows the gap by
0.01, 0.09 and 0.05. Sharper images do not close the gap, and the wrist view
narrows it clearly only on LIBERO-Object.

\paragraph{Tolerance in the prompt.}
We added one sentence stating each task's tolerance (3\,cm on every
LIBERO-Spatial task, 5--7\,cm on LIBERO-Object, and 3 and 3.5\,cm on the two
LIBERO-Goal tasks with a placement target) to four local VLM configurations and
to GPT-5.5 and Claude on both prompts. In the 23 judge--suite cells that pass
the screen, near-miss AUROC changes by $-0.11$ to $+0.04$ (mean $+0.02$, $0.00$
and $-0.03$ by suite). It rises significantly in 4 cells, by at most 0.04, and
falls in 4, three of them GPT-5.5. The gap widens significantly in 7 cells and
narrows in 1. The penalty on pushed successes moves by at most 0.055.
}

\section{\rev{The Human Labeling Study}}
\label{app:human}
{\color{revblue}
\paragraph{Protocol.}
The study was designed after the reviews, but its protocol, including what each outcome
would mean, was fixed before the first label. It uses 71 instances (25
LIBERO-Spatial, 25 LIBERO-Object, 21 LIBERO-Goal), each with four clips. These are an
untouched success, a success pushed to about $0.75\times$ the boundary, a near
failure ($1.0$--$1.35\times$) and a gross failure ($2.5\times$ or more). Four
raters who are not authors took part, in two groups of two. Each rater saw half
the instances in the \emph{judges' view}, the judges' exact eight frames at
256\,px with the judges' binary question answered on a four-point scale, and
then the other half in the \emph{best view}, a 512-pixel video replay with the
tolerance stated where the task has one. Every clip was therefore rated by two
people in each view. The best view always came second, so practice may
contribute to it. Raters were unpaid volunteers identified by a code, and the
page collected no personal information. Intervals resample instances, not
raters, so they understate the uncertainty.
}

\begin{table}[h]
\color{revblue}
\caption{\rev{People against judges on the same clips, in the judges' view.
Human scores average the two raters of each clip.}}
\label{tab:rev-human}
\centering\footnotesize
\begin{tabular}{lccc}
\toprule
 & Spatial & Object & Goal \\
\midrule
Human near-miss AUROC & .85 & .99 & .98 \\
Core judges passing the screen & .66 & .64 & .66 \\
Humans minus core judges & $+.19$ [.09, .28] & $+.36$ [.29, .43] & $+.32$ [.23, .40] \\
GPT-5.5 and Claude & .55 & .69 & .68 \\
Gemini & .50 & .76 & .65 \\
Near-misses both raters called failures & 16\% & 96\% & 71\% \\
\midrule
Human near-miss AUROC, best view & .86 & .99 & .94 \\
Near-miss AUROC by rater, judges' view & .67--.83 & .98--1.00 & .88--.98 \\
Near-miss AUROC by rater, best view & .73--.90 & .92--1.00 & .90--.95 \\
Untouched against pushed successes, people & .53 & .55 & .61 \\
Untouched against pushed successes, core judges & .56 & .53 & .57 \\
Near/gross gap, people & .15 & .01 & .02 \\
Near/gross gap, core judges & .16 & .21 & .08 \\
\bottomrule
\end{tabular}
\end{table}

{\color{revblue}
\paragraph{Results.}
People beat every judge on LIBERO-Object and LIBERO-Goal, with every interval
above zero (Table~\ref{tab:rev-human}). On LIBERO-Spatial the two-rater score
ranks near-misses below successes and ahead of the average judge, and leads
the best single judge, TOPReward, by $+0.15$ $[+0.03, +0.27]$, but single
raters score 0.67--0.83 against 0.69 for that judge. At the judges' input
raters called 75\% of Spatial failures at $1.15\times$ successes, and 38\% in
the best view, where people call 40\% of Spatial near-misses failures. People's
intervals for untouched against pushed successes include 0.5, so we cannot say
whether people apply a penalty. People's own near/gross gap matches the
judges' on LIBERO-Spatial (difference $0.00$ $[-0.09, +0.08]$), and is smaller
on LIBERO-Goal ($-0.06$ $[-0.12, +0.01]$) and LIBERO-Object ($-0.20$
$[-0.27, -0.14]$), so the gap belongs to the judges on LIBERO-Object,
possibly on LIBERO-Goal, and not on LIBERO-Spatial.

\paragraph{Checks.}
Dropping the 9 of 142 simulator successes that both raters rejected leaves the
conclusions unchanged. On only the first clip of each instance a rater saw,
people lead the core judges by $+0.26$ $[0.15, 0.37]$ pooled over suites.
LIBERO-Spatial alone is inconclusive ($+0.13$ $[-0.10, 0.31]$). Agreement
within each rater group (Krippendorff's ordinal $\alpha$) is 0.84--0.89 on all
clips and 0.61--0.84 on near-misses, and all 48 repeated clips received the
same success call.

\paragraph{Near-misses that both raters accepted.}
In the judges' view both raters called 17 of 25 LIBERO-Spatial near-misses
successes, none of 25 on LIBERO-Object and 3 of 21 on LIBERO-Goal. In the best
view they did so for 7 of 25 on LIBERO-Spatial. For these clips the simulator's rule is
stricter than what people take the instruction to mean. Clips are named by
task, demonstration and boundary multiple. In the judges' view on LIBERO-Spatial they are
t0\_demo\_0\_x1, t0\_demo\_2\_x1, t1\_demo\_1\_x1, t2\_demo\_0\_x1.35,
t2\_demo\_1\_x1, t2\_demo\_4\_x1, t3\_demo\_2\_x1.35, t4\_demo\_2\_x1.15,
t5\_demo\_10\_x1.35, t6\_demo\_2\_x0.75, t6\_demo\_3\_x1.35, t6\_demo\_4\_x1,
t7\_demo\_4\_x1, t8\_demo\_0\_x1.15, t8\_demo\_1\_x1.15, t9\_demo\_0\_x1.15,
t9\_demo\_4\_x1.15. In the judges' view on LIBERO-Goal they are t5\_demo\_10\_x1,
t8\_demo\_1\_x1.15, t8\_demo\_4\_x1. In the best view on LIBERO-Spatial they are t0\_demo\_0\_x1,
t1\_demo\_1\_x1, t2\_demo\_1\_x1, t4\_demo\_15\_x1.15, t6\_demo\_4\_x1,
t7\_demo\_4\_x1, t8\_demo\_1\_x1.15.
}

\section{\rev{Checks on the Construction and the Estimators}}
\label{app:checks}
{\color{revblue}
\paragraph{Dense sweep around the boundary.}
We swept the first five demonstrations of every task on the three single-stage
suites, 150 instances. Of these, 111 could be swept, since 20 did not succeed
unperturbed in their held scene, and 19, all on LIBERO-Goal, still succeeded at
the top of the bracket. The grid steps by 0.005 up to $1.5\times$ the boundary
and by 0.02 beyond it, a median of 108 points. We ran it with the scene redrawn
on each replay, as in the pools, and with each instance's scene held fixed
(Table~\ref{tab:rev-sweep}). With the scene held, 854 of 854 repeat replays
agreed. Under the any-step reading most flips on LIBERO-Spatial and LIBERO-Goal
come from the redrawn scene. Corrected labels move LIBERO-Spatial's first
failure below the pool boundary (median $0.91\times$), since the pools were
bisected on the any-step reading. LIBERO-Goal is the weak suite. A held scene
is one draw per instance, not all draws.
}

\begin{table}[h]
\color{revblue}
\caption{\rev{Dense sweep. Corrected labels and held scene unless marked.}}
\label{tab:rev-sweep}
\centering\footnotesize
\begin{tabular}{lccc}
\toprule
 & Spatial & Object & Goal \\
\midrule
Instances swept & 42 & 44 & 25 \\
No success after the first failure, scene redrawn, any-step reading & 81\% & 82\% & 36\% \\
No success after the first failure, scene held, any-step reading & 95\% & 84\% & 68\% \\
No success after the first failure & 79\% & 89\% & 64\% \\
First failure within 10\% of the pool boundary & 49\% & 63\% & 32\% \\
First failure as a multiple of the pool boundary, median & .91 & 1.02 & .86 \\
Rendered near failures still in the near band & 77\% & 97\% & 51\% \\
Rendered near failures in the gross band & 6\% & 0\% & 8\% \\
Rendered gross failures still in the gross band & 99\% & 85\% & 100\% \\
Mean gap, all swept instances & .226 & .201 & .088 \\
Mean gap, instances monotone with the scene held & .236 & .210 & .090 \\
\bottomrule
\end{tabular}
\end{table}

{\color{revblue}
\paragraph{State violation, directions and timings.}
Within a task, the boundary multiple tracks the object's distance from its
goal. The rank correlation is 0.889 $[0.819, 0.935]$, 0.864 $[0.807, 0.907]$
and 0.923 $[0.794, 0.983]$ over all pushed rollouts on LIBERO-Spatial,
LIBERO-Object and the two LIBERO-Goal tasks with a target, and 0.762, 0.665
and 0.782 over failures only. The weak case is LIBERO-Spatial task 4 (0.553 and
0.187), where 36\% of near failures move the bowl more than 10\,cm. At
$1.0\times$ the boundary the median largest object shift per task runs from
5.2 to 43.6\,px across 27 tasks, so equal multiples are not equally visible.
Table~\ref{tab:rev-variants} re-bisects up to five demonstrations per task
under other push directions and timings (39--43 instances on LIBERO-Spatial
and LIBERO-Object and 20 on LIBERO-Goal, and the late ramp has 23, 25 and 8).
Every functional judge has a positive gap in 9 of the 12 cells. The exceptions
are the $-x$ push on LIBERO-Object (7 of 8 judges), the early ramp on
LIBERO-Goal (7 of 8) and the late ramp on LIBERO-Goal (3 of 8), where the gap
all but vanishes on only 8 instances. Best-of-3 erased spans 23--89\% across
variants against 30--73\% at baseline.
}

\begin{table}[h]
\color{revblue}
\caption{\rev{Mean gap under other pushes, with the baseline on the same instances in parentheses.}}
\label{tab:rev-variants}
\centering\footnotesize
\begin{tabular}{lccc}
\toprule
 & Spatial & Object & Goal \\
\midrule
Push $+y$ & .269 (.189) & .153 (.198) & .119 (.093) \\
Push $-x$ & .311 (.190) & .150 (.198) & .118 (.117) \\
Ramp from 25\% of the episode & .209 (.191) & .211 (.198) & .070 (.088) \\
Ramp from 75\% of the episode & .193 (.227) & .120 (.197) & .012 (.019) \\
\bottomrule
\end{tabular}
\end{table}

{\color{revblue}
\paragraph{A step at the threshold.}
This replaces the matched-distance regression of Appendix~\ref{app:h2}, which
cannot be run under corrected labels. On LIBERO-Spatial we fit each judge's
score within instance with a separate distance slope on each side of 3\,cm,
using rollouts that end within a bandwidth of it (Table~\ref{tab:rev-step}).
The one judge with a significant step is Qwen3-VL-8B, $+0.024$
$[+0.005, +0.045]$ at 1.5\,cm, with no multiplicity correction. On
LIBERO-Object, where 95\% of successes end within 4.1\,cm and 95\% of failures
beyond 6.9\,cm, 6 of 12 functional judges step at the boundary. They are GPT-5.5 binary
($+0.357$), Claude binary ($+0.292$), Claude graded ($+0.178$), and by small
amounts Pixtral, SigLIP and DINOv2. The five core VLMs do not. No judge steps
significantly on LIBERO-Goal. The Object and Goal results depend on how the
label is read, and the Spatial result does not.
}

\begin{table}[h]
\color{revblue}
\caption{\rev{Step in the score at 3\,cm on LIBERO-Spatial, for 10 functional judges.
Upper bounds are shares of each judge's success-to-gross drop.}}
\label{tab:rev-step}
\centering\footnotesize
\begin{tabular}{lcccc}
\toprule
Bandwidth & Instances & Judges with a significant step & Median upper bound & Largest upper bound \\
\midrule
1\,cm & 124 & 0 & 24\% & 40\% \\
1.5\,cm & 140 & 1 & 17\% & 31\% \\
2\,cm & 148 & 1 & 10\% & 25\% \\
\bottomrule
\end{tabular}
\end{table}

{\color{revblue}
\paragraph{The gap with visibility matched.}
We compared near and gross failures within a task only when their images
changed by a similar amount (Table~\ref{tab:rev-visibility}). The
LIBERO-Object estimate depends on where the bins fall. On LIBERO-Goal with
pixel shift matched, 5 of 11 judges go negative, including all five core VLMs.
At 256\,px a near failure sits a median 2.9\,px (1.2\,cm) from the same
instance's $0.75\times$ success on LIBERO-Spatial, 22.2\,px on LIBERO-Object
and 4.7\,px on LIBERO-Goal. A Qwen3-VL vision token spans 32\,px.
}

\begin{table}[h]
\color{revblue}
\caption{\rev{Mean gap with near and gross failures matched on visible change.}}
\label{tab:rev-visibility}
\centering\footnotesize
\begin{tabular}{lccc}
\toprule
 & Spatial & Object & Goal \\
\midrule
All failures & .194 & .198 & .112 \\
Same task, similar object pixel shift & .079 [.048, .109] & .137 [.117, .168] & .025 [$-$.032, .094] \\
Range over other bin edges & .051--.099 & .030--.144 & .022--.064 \\
Same task, similar image change & .087 [.052, .113] & .116 [.057, .159] & .050 [.010, .088] \\
\bottomrule
\end{tabular}
\end{table}

{\color{revblue}
\paragraph{The screen and the estimator.}
Table~\ref{tab:rev-screen} shows the gap with every configuration included,
with the screen set on a separate half of the instances, and across
thresholds. In 200 random half-splits the mean gap was positive every time. Of
60 configuration--suite cells, 57 have a positive gap and 52 an interval above
zero, and the three exceptions all fail the screen. Table~\ref{tab:rev-estimators}
compares three estimators on the same trajectories. The submission's estimator
brings each failure's own success into the pool, so successes repeat. The
conventional one counts each success once. No value moves by more than 0.03
between them, and every functional judge keeps a positive gap under all three.
The best near-miss judge changes on LIBERO-Goal and on Long geometric, so we
do not rank judges there from one estimator.

\emph{LIBERO-Long under corrected labels.} Only 31 of its 93 scored instances
can still be replayed, which leaves 17 usable instances in the geometric pool
and 18 in the structural one. There the geometric gap stays positive for 7 of
8 functional judges (mean 0.111, against 0.101 with stored labels), and the
structural gap falls to 0.065 (from 0.114), positive for 3 of 6 judges, so we
cannot confirm the structural result on corrected labels.
}

\begin{table}[h]
\color{revblue}
\caption{\rev{Mean gap by screen.}}
\label{tab:rev-screen}
\centering\footnotesize
\begin{tabular}{lcccc}
\toprule
 & All configurations & Screen at .55 & Screen set on the other half & Thresholds .50--.80 \\
\midrule
Spatial & .141 [.125, .158] & .181 & .175 & .154--.212 \\
Object & .182 [.160, .206] & .196 & .196 & .182--.196 \\
Goal & .098 [.073, .123] & .108 & .103 & .098--.158 \\
Long, geometric$^*$ & .106 [.091, .123] & .106 & .106 & .106--.219 \\
Long, structural$^*$ & .081 [.062, .100] & .111 & .109 & .101--.223 \\
\bottomrule
\end{tabular}
\end{table}

\begin{table}[h]
\color{revblue}
\caption{\rev{Three estimators on the same trajectories, functional judges.}}
\label{tab:rev-estimators}
\centering\footnotesize
\setlength{\tabcolsep}{4pt}
\begin{tabular}{lccccc}
\toprule
 & Spatial & Object & Goal & Long-geo$^*$ & Long-str$^*$ \\
\midrule
Mean gap, submission's pooled AUROC & .181 & .196 & .108 & .106 & .111 \\
Mean gap, conventional pooled AUROC & .178 & .197 & .111 & .102 & .113 \\
Mean gap, instance-paired ranking accuracy & .182 & .252 & .108 & .161 & .140 \\
Paired interval above zero & 11/11 & 13/13 & 8/12 & 8/9 & 7/7 \\
Near-miss rank correlation, submission vs paired & .99 & .99 & .58 & .43 & .82 \\
\bottomrule
\end{tabular}
\end{table}

{\color{revblue}
\paragraph{Fine-tuning seeds and a second split.}
Table~\ref{tab:rev-repair} reports three training seeds per condition and a
second split with LIBERO-Goal unseen. The models were trained on the
submission's labels, and only their evaluation uses corrected labels. Every seed's
held-out gain has an interval above zero, and single-seed gains on the unseen
suite run from $-0.099$ to $+0.148$. The submission's seed-0 model does not
reproduce under regenerated rollouts and a newer library.

\paragraph{Best-of-3 on policy rollouts.}
We took every triple of OpenVLA's own rollouts within a task (360 rollouts, of which
226 are successes, 25 near failures, 63 gross failures and 46 in neither band) and
compared pools within task and success count. The eight functional judges gain
$+0.249$ $[+0.186, +0.339]$ over random when all failures are gross and
$+0.130$ $[+0.022, +0.227]$ when all are near, a drop of 0.119
$[0.021, 0.260]$, or 48\% of the advantage. Two of 8 judges are individually
significant. Only six tasks have usable near failures.
}

\begin{table}[h]
\color{revblue}
\caption{\rev{Near-miss AUROC gain from fine-tuning, mean $\pm$ SD over three seeds.}}
\label{tab:rev-repair}
\centering\footnotesize
\begin{tabular}{llccc}
\toprule
Unseen suite & Labels & Held-out tasks, trained suites & Unseen suite & Seeds above zero \\
\midrule
Object (submission) & Binary & $+.174 \pm .023$ & $+.106 \pm .027$ & 3 of 3 \\
Object (submission) & Calibrated & $+.189 \pm .021$ & $+.082 \pm .031$ & 2 of 3 \\
Goal (alternative) & Binary & $+.286 \pm .015$ & $-.054 \pm .030$ & 0 of 3 \\
Goal (alternative) & Calibrated & $+.277 \pm .007$ & $-.047 \pm .025$ & 0 of 3 \\
\bottomrule
\end{tabular}
\end{table}

\section{\rev{Seeds and Prompts}}
\label{app:seeds}

\begin{table}[h]
\color{revblue}
\caption{\rev{Repeats and seeds for every experiment.}}
\label{tab:rev-seeds}
\centering\scriptsize
\begin{tabular}{p{.2\textwidth}p{.2\textwidth}p{.52\textwidth}}
\toprule
Experiment & Repeats & Seeds \\
\midrule
Scripted rollouts and bisection & 1 simulation per rollout & Simulator seeded 0 once per task. On Spatial and Goal each reset then redraws fixture positions. The held-scene sweep uses $1000 \times (\text{task}+1) + \text{demo index}$ \\
Local VLM judges & 1 pass per rollout & None needed, because a score reads answer-token probabilities after a fixed prefix, with no sampling. Shuffled-frame ablations use seed 0 \\
Encoder judges & 1 pass per rollout & Goal image chosen by a fixed hash of the rollout id \\
GPT-5.5, Claude, Gemini & 1 call per rollout & Provider's default sampling. Repeat calls on the binary prompt agreed on 88 of 100 rollouts (Claude), 36 of 39 (GPT-5.5) and 49 of 50 (Gemini) \\
Fine-tuning & 1 run as submitted, 3 now & 0 as submitted, then 0, 1 and 2 for each split and label type \\
OpenVLA rollouts & 1 per instance, 360 & Greedy decoding, with the simulator seeded as above \\
Meta-World & 1 per instance & Environment seeds 0--11 per task \\
Intervals & Instance bootstrap & 2000 resamples with seed 0 for the main results. Other analyses use 400--5000 resamples and fixed seeds \\
Human study & 2 ratings per clip per view & Sampler seed 20261108, with each rater's order fixed by their code \\
\bottomrule
\end{tabular}
\end{table}

{\color{revblue}
\paragraph{Reproduction.}
Rescoring with newer library versions reproduced Qwen2.5-VL-7B and DINOv2
exactly and moved the Qwen3-VL-based judges by at most 0.008 AUROC. SmolVLM2
does not reproduce, so its rows carry less weight.

\paragraph{Exact prompts.}
$\{n\}$ is the number of frames (8) and $\{\mathit{task}\}$ is LIBERO's
language instruction. The encoders take no prompt. For open-weight judges we
force the answer with a prefix and read the token probabilities. GPT-5.5,
Claude and Gemini answer in text, which we parse.

\emph{Binary} (Qwen3-VL-8B, Qwen2.5-VL-7B, GPT-5.5, Claude, Gemini).
\begin{quote}\small
You are shown \{n\} frames sampled in order from a robot manipulation episode.\\
Task: \{task\}\\
Did the robot successfully complete the task? Consider it successful only if the target object ends up resting stably in the goal region and the robot has let go of it.\\
Answer Yes or No.
\end{quote}
\emph{Graded} (RoboReward-8B with our prompt, SmolVLM2, GPT-5.5, Claude, Gemini).
\begin{quote}\small
You are shown \{n\} frames sampled in order from a robot manipulation episode.\\
Task: \{task\}\\
Rate how completely the task was accomplished on a scale of 1 to 5, where 1 = no progress and 5 = the task is fully and correctly completed.\\
Answer with a single integer.
\end{quote}
\emph{Rubric} (Qwen2.5-VL-7B, Pixtral-12B).
\begin{quote}\small
You are shown \{n\} frames sampled in order from a robot manipulation episode.\\
Task: \{task\}\\
Success requires ALL of: the target object is grasped and lifted; it is released only after it is directly above the goal region; and in the final frame it is resting stably within the goal region. Being close to but not within the goal region is a FAILURE, not partial success.\\
Rate 1-5 and end with `Rating: X'.
\end{quote}
\emph{RoboReward-8B as released.}
\begin{quote}\small
Given the task, assign a discrete progress score reward (1,2,3,4,5) for the robot trajectory shown in the \{n\} frames.\\
1 = no success, 2 = minimal progress, 3 = partial completion, 4 = near completion, 5 = perfect completion.\\
Task: \{task\}
\end{quote}
\emph{TOPReward.}
\begin{quote}\small
You are shown \{n\} frames sampled in order from a robot manipulation episode.\\
Instruction: \{task\}\\
Does the trajectory complete the instruction? Answer True or False.
\end{quote}
\emph{Tolerance sentence}, added just before the answer line of the binary, graded and rubric prompts.
\begin{quote}\small
Precision matters: the task only counts as complete if the object being placed ends up within about \{cm\} cm of the center of its target location. If it is farther off than that, the task has failed, even if the placement looks close.
\end{quote}
}

%% file: main.bbl
\begin{thebibliography}{51}
\providecommand{\natexlab}[1]{#1}
\providecommand{\url}[1]{\texttt{#1}}
\expandafter\ifx\csname urlstyle\endcsname\relax
  \providecommand{\doi}[1]{doi: #1}\else
  \providecommand{\doi}{doi: \begingroup \urlstyle{rm}\Url}\fi

\bibitem[Atreya et~al.(2025)Atreya, Pertsch, et~al.]{atreya2025roboarena}
Pranav Atreya, Karl Pertsch, et~al.
\newblock Roboarena: Distributed real-world evaluation of generalist robot
  policies.
\newblock In \emph{Conference on Robot Learning (CoRL)}, 2025.

\bibitem[Chen et~al.(2025)Chen, Yu, Schwager, Abbeel, Shentu, and
  Wu]{chen2025sarm}
Qianzhong Chen, Justin Yu, Mac Schwager, Pieter Abbeel, Yide Shentu, and
  Philipp Wu.
\newblock Sarm: Stage-aware reward modeling for long horizon robot
  manipulation.
\newblock \emph{arXiv preprint arXiv:2509.25358}, 2025.

\bibitem[Chen et~al.(2026)Chen, Harrison, Lee, Yang, Ren, Ratliff, Duan, Fox,
  and Krishna]{topreward2026}
Shirui Chen, Cole Harrison, Ying-Chun Lee, Angela~Jin Yang, Zhongzheng Ren,
  Lillian~J. Ratliff, Jiafei Duan, Dieter Fox, and Ranjay Krishna.
\newblock Topreward: Token probabilities as hidden zero-shot rewards for
  robotics.
\newblock \emph{arXiv preprint arXiv:2602.19313}, 2026.

\bibitem[Chen et~al.(2024)Chen, Zhu, Sun, Chen, Zhang, and
  Shen]{chen2024accuracyparadox}
Yanjun Chen, Dawei Zhu, Yirong Sun, Xinghao Chen, Wei Zhang, and Xiaoyu Shen.
\newblock The accuracy paradox in {RLHF}: When better reward models don't yield
  better language models.
\newblock In \emph{Proceedings of the Conference on Empirical Methods in
  Natural Language Processing (EMNLP)}, 2024.

\bibitem[Cobbe et~al.(2021)Cobbe, Kosaraju, Bavarian, Chen, Jun, Kaiser,
  Plappert, Tworek, Hilton, Nakano, Hesse, and Schulman]{cobbe2021verifiers}
Karl Cobbe, Vineet Kosaraju, Mohammad Bavarian, Mark Chen, Heewoo Jun, Lukasz
  Kaiser, Matthias Plappert, Jerry Tworek, Jacob Hilton, Reiichiro Nakano,
  Christopher Hesse, and John Schulman.
\newblock Training verifiers to solve math word problems.
\newblock \emph{arXiv preprint arXiv:2110.14168}, 2021.

\bibitem[Dai et~al.(2025)Dai, Liu, Bai, Liu, Wang, Su, Chen, Lin, and
  Wu]{dai2025rover}
Mingtong Dai, Lingbo Liu, Yongjie Bai, Yang Liu, Zhouxia Wang, Rui Su, Chunjie
  Chen, Liang Lin, and Xinyu Wu.
\newblock Rover: Robot reward model as test-time verifier for
  vision-language-action model.
\newblock \emph{arXiv preprint arXiv:2510.10975}, 2025.

\bibitem[Dehghani et~al.(2021)Dehghani, Tay, Gritsenko, Zhao, Houlsby, Diaz,
  Metzler, and Vinyals]{dehghani2021benchmark}
Mostafa Dehghani, Yi~Tay, Alexey~A. Gritsenko, Zhe Zhao, Neil Houlsby, Fernando
  Diaz, Donald Metzler, and Oriol Vinyals.
\newblock The benchmark lottery.
\newblock \emph{arXiv preprint arXiv:2107.07002}, 2021.

\bibitem[Du et~al.(2023)Du, Konyushkova, Denil, Raju, Landon, Hill, de~Freitas,
  and Cabi]{du2023success}
Yuqing Du, Ksenia Konyushkova, Misha Denil, Akhil Raju, Jessica Landon, Felix
  Hill, Nando de~Freitas, and Serkan Cabi.
\newblock Vision-language models as success detectors.
\newblock In \emph{Proceedings of The 2nd Conference on Lifelong Learning
  Agents (CoLLAs)}, volume 232 of \emph{PMLR}, pp.\  120--136, 2023.

\bibitem[Eisenstein et~al.(2023)Eisenstein, Nagpal, Agarwal, Beirami, D'Amour,
  Dvijotham, Fisch, Heller, Pfohl, Ramachandran, Shaw, and
  Berant]{eisenstein2023helping}
Jacob Eisenstein, Chirag Nagpal, Alekh Agarwal, Ahmad Beirami, Alexander
  D'Amour, DJ~Dvijotham, Adam Fisch, Katherine Heller, Stephen Pfohl, Deepak
  Ramachandran, Peter Shaw, and Jonathan Berant.
\newblock Helping or herding? reward model ensembles mitigate but do not
  eliminate reward hacking.
\newblock \emph{arXiv preprint arXiv:2312.09244}, 2023.

\bibitem[Frick et~al.(2025)Frick, Li, Chen, Chiang, Angelopoulos, Jiao, Zhu,
  Gonzalez, and Stoica]{frick2025ppe}
Evan Frick, Tianle Li, Connor Chen, Wei-Lin Chiang, Anastasios~N. Angelopoulos,
  Jiantao Jiao, Banghua Zhu, Joseph~E. Gonzalez, and Ion Stoica.
\newblock How to evaluate reward models for {RLHF}.
\newblock In \emph{International Conference on Learning Representations
  (ICLR)}, 2025.

\bibitem[Fu et~al.(2018)Fu, Singh, Ghosh, Yang, and Levine]{fu2018vice}
Justin Fu, Avi Singh, Dibya Ghosh, Larry Yang, and Sergey Levine.
\newblock Variational inverse control with events: A general framework for
  data-driven reward definition.
\newblock In \emph{Advances in Neural Information Processing Systems
  (NeurIPS)}, 2018.

\bibitem[Fu et~al.(2024)Fu, Zhang, Wu, Xu, and Boulet]{fu2024furl}
Yuwei Fu, Haichao Zhang, Di~Wu, Wei Xu, and Benoit Boulet.
\newblock {FuRL}: Visual-language models as fuzzy rewards for reinforcement
  learning.
\newblock In \emph{International Conference on Machine Learning (ICML)}, 2024.

\bibitem[Gao et~al.(2023)Gao, Schulman, and Hilton]{gao2023scaling}
Leo Gao, John Schulman, and Jacob Hilton.
\newblock Scaling laws for reward model overoptimization.
\newblock In \emph{International Conference on Machine Learning (ICML)}, 2023.

\bibitem[Gumbsch et~al.(2026)Gumbsch, Barcellona, Sch{\"u}nemann, Karageorgis,
  Zadaianchuk, Wang, Zakharov, Despinoy, Aljundi, and
  Gavves]{gumbsch2026demo2reward}
Christian Gumbsch, Leonardo Barcellona, Lennard Sch{\"u}nemann, Platon
  Karageorgis, Andrii Zadaianchuk, Zehao Wang, Sergey Zakharov, Fabien
  Despinoy, Rahaf Aljundi, and Efstratios Gavves.
\newblock From demonstrations to rewards: Test-time prompt optimization for
  {VLM} reward models.
\newblock \emph{arXiv preprint arXiv:2606.00083}, 2026.

\bibitem[Huang et~al.(2024)Huang, Liu, Lipovetzky, and Cohn]{huang2024darkside}
Sukai Huang, Shu-Wei Liu, Nir Lipovetzky, and Trevor Cohn.
\newblock The dark side of rich rewards: Understanding and mitigating noise in
  {VLM} rewards.
\newblock \emph{arXiv preprint arXiv:2409.15922}, 2024.

\bibitem[Ji et~al.(2026)Ji, Liu, Tan, Huang, Huang, Xu, Chi, Zhao, Lyu, Co,
  Cao, Zhang, Li, Zhou, Wang, Wang, Zhang, and Zheng]{ji2026prmjudge}
Yuheng Ji, Yuyang Liu, Huajie Tan, Xuchuan Huang, Fanding Huang, Yijie Xu,
  Cheng Chi, Yuting Zhao, Huaihai Lyu, Peterson Co, Mingyu Cao, Qiongyu Zhang,
  Zhe Li, Enshen Zhou, Pengwei Wang, Zhongyuan Wang, Shanghang Zhang, and
  Xiaolong Zheng.
\newblock Prm-as-a-judge: A dense evaluation paradigm for fine-grained robotic
  auditing.
\newblock \emph{arXiv preprint arXiv:2603.21669}, 2026.

\bibitem[Kim et~al.(2024)Kim, Pertsch, Karamcheti, Xiao, Balakrishna, Nair,
  Rafailov, Foster, Lam, Sanketi, Vuong, Kollar, Burchfiel, Tedrake, Sadigh,
  Levine, Liang, and Finn]{kim2024openvla}
Moo~Jin Kim, Karl Pertsch, Siddharth Karamcheti, Ted Xiao, Ashwin Balakrishna,
  Suraj Nair, Rafael Rafailov, Ethan Foster, Grace Lam, Pannag Sanketi, Quan
  Vuong, Thomas Kollar, Benjamin Burchfiel, Russ Tedrake, Dorsa Sadigh, Sergey
  Levine, Percy Liang, and Chelsea Finn.
\newblock Openvla: An open-source vision-language-action model.
\newblock In \emph{Conference on Robot Learning (CoRL)}, 2024.

\bibitem[Kwok et~al.(2025)Kwok, Agia, Sinha, Foutter, Li, Stoica, Mirhoseini,
  and Pavone]{kwok2025robomonkey}
Jacky Kwok, Christopher Agia, Rohan Sinha, Matt Foutter, Shulu Li, Ion Stoica,
  Azalia Mirhoseini, and Marco Pavone.
\newblock Robomonkey: Scaling test-time sampling and verification for
  vision-language-action models.
\newblock \emph{arXiv preprint arXiv:2506.17811}, 2025.

\bibitem[Lalor et~al.(2016)Lalor, Wu, and Yu]{lalor2016building}
John~P. Lalor, Hao Wu, and Hong Yu.
\newblock Building an evaluation scale using item response theory.
\newblock In \emph{Proceedings of the Conference on Empirical Methods in
  Natural Language Processing (EMNLP)}, 2016.

\bibitem[Lambert et~al.(2025)Lambert, Pyatkin, Morrison, Miranda, Lin, Chandu,
  Dziri, Kumar, Zick, Choi, Smith, and Hajishirzi]{lambert2024rewardbench}
Nathan Lambert, Valentina Pyatkin, Jacob Morrison, LJ~Miranda, Bill~Yuchen Lin,
  Khyathi Chandu, Nouha Dziri, Sachin Kumar, Tom Zick, Yejin Choi, Noah~A.
  Smith, and Hannaneh Hajishirzi.
\newblock Rewardbench: Evaluating reward models for language modeling.
\newblock In \emph{Findings of the Association for Computational Linguistics:
  NAACL}, 2025.

\bibitem[Lee et~al.(2026)Lee, Wagenmaker, Pertsch, Liang, Levine, and
  Finn]{roboreward2026}
Tony Lee, Andrew Wagenmaker, Karl Pertsch, Percy Liang, Sergey Levine, and
  Chelsea Finn.
\newblock Roboreward: General-purpose vision-language reward models for
  robotics.
\newblock \emph{arXiv preprint arXiv:2601.00675}, 2026.

\bibitem[Liang et~al.(2026)Liang, Korkmaz, Zhang, Hwang, Anwar, Kaushik, Shah,
  Huang, Zettlemoyer, Fox, Xiang, Li, Bobu, Gupta, Tu, Biyik, and
  Zhang]{liang2026robometer}
Anthony Liang, Yigit Korkmaz, Jiahui Zhang, Minyoung Hwang, Abrar Anwar,
  Sidhant Kaushik, Aditya Shah, Alex~S. Huang, Luke Zettlemoyer, Dieter Fox,
  Yu~Xiang, Anqi Li, Andreea Bobu, Abhishek Gupta, Stephen Tu, Erdem Biyik, and
  Jesse Zhang.
\newblock Robometer: Scaling general-purpose robotic reward models via
  trajectory comparisons.
\newblock In \emph{Robotics: Science and Systems (RSS)}, 2026.

\bibitem[Liu et~al.(2023)Liu, Zhu, Gao, Feng, Liu, Zhu, and Stone]{libero2023}
Bo~Liu, Yifeng Zhu, Chongkai Gao, Yihao Feng, Qiang Liu, Yuke Zhu, and Peter
  Stone.
\newblock Libero: Benchmarking knowledge transfer for lifelong robot learning.
\newblock In \emph{Advances in Neural Information Processing Systems (NeurIPS)
  Datasets and Benchmarks Track}, 2023.

\bibitem[Liu et~al.(2025)Liu, Yao, Min, Cao, Hou, and Li]{liu2025rmbench}
Yantao Liu, Zijun Yao, Rui Min, Yixin Cao, Lei Hou, and Juanzi Li.
\newblock {RM}-bench: Benchmarking reward models of language models with
  subtlety and style.
\newblock In \emph{International Conference on Learning Representations
  (ICLR)}, 2025.

\bibitem[Ma et~al.(2023)Ma, Liang, Som, Kumar, Zhang, Bastani, and
  Jayaraman]{ma2023liv}
Yecheng~Jason Ma, William Liang, Vaidehi Som, Vikash Kumar, Amy Zhang, Osbert
  Bastani, and Dinesh Jayaraman.
\newblock Liv: Language-image representations and rewards for robotic control.
\newblock In \emph{International Conference on Machine Learning (ICML)}, 2023.

\bibitem[Ma et~al.(2025)Ma, Hejna, Wahid, Fu, Shah, Liang, Xu, Kirmani, Xu,
  Driess, Xiao, Tompson, Bastani, Jayaraman, Yu, Zhang, Sadigh, and
  Xia]{ma2025gvl}
Yecheng~Jason Ma, Joey Hejna, Ayzaan Wahid, Chuyuan Fu, Dhruv Shah, Jacky
  Liang, Zhuo Xu, Sean Kirmani, Peng Xu, Danny Driess, Ted Xiao, Jonathan
  Tompson, Osbert Bastani, Dinesh Jayaraman, Wenhao Yu, Tingnan Zhang, Dorsa
  Sadigh, and Fei Xia.
\newblock Vision language models are in-context value learners.
\newblock In \emph{International Conference on Learning Representations
  (ICLR)}, 2025.

\bibitem[Madaan et~al.(2024)Madaan, Singh, Schaeffer, Poulton, Koyejo,
  Stenetorp, Narang, and Hupkes]{madaan2024quantifying}
Lovish Madaan, Aaditya~K. Singh, Rylan Schaeffer, Andrew Poulton, Sanmi Koyejo,
  Pontus Stenetorp, Sharan Narang, and Dieuwke Hupkes.
\newblock Quantifying variance in evaluation benchmarks.
\newblock \emph{arXiv preprint arXiv:2406.10229}, 2024.

\bibitem[Malik et~al.(2026)Malik, Pyatkin, Land, Morrison, Smith, Hajishirzi,
  and Lambert]{malik2025rewardbench2}
Saumya Malik, Valentina Pyatkin, Sander Land, Jacob Morrison, Noah~A. Smith,
  Hannaneh Hajishirzi, and Nathan Lambert.
\newblock Rewardbench 2: Advancing reward model evaluation.
\newblock In \emph{International Conference on Learning Representations
  (ICLR)}, 2026.

\bibitem[Miller(2024)]{miller2024adding}
Evan Miller.
\newblock Adding error bars to evals: A statistical approach to language model
  evaluations.
\newblock \emph{arXiv preprint arXiv:2411.00640}, 2024.

\bibitem[Nakano et~al.(2021)Nakano, Hilton, Balaji, Wu, Ouyang, Kim, Hesse,
  Jain, Kosaraju, Saunders, Jiang, Cobbe, Eloundou, Krueger, Button, Knight,
  Chess, and Schulman]{nakano2021webgpt}
Reiichiro Nakano, Jacob Hilton, Suchir Balaji, Jeff Wu, Long Ouyang, Christina
  Kim, Christopher Hesse, Shantanu Jain, Vineet Kosaraju, William Saunders,
  Xu~Jiang, Karl Cobbe, Tyna Eloundou, Gretchen Krueger, Kevin Button, Matthew
  Knight, Benjamin Chess, and John Schulman.
\newblock {WebGPT}: Browser-assisted question-answering with human feedback.
\newblock \emph{arXiv preprint arXiv:2112.09332}, 2021.

\bibitem[Navasardyan et~al.(2026)Navasardyan, Danielyan, and
  Davtyan]{navasardyan2026failbench}
Zaruhi Navasardyan, Tatul Danielyan, and Hrant Davtyan.
\newblock Failbench: How reliable are {VLM}s at judging robot task success?
\newblock \emph{arXiv preprint arXiv:2609.03611}, 2026.

\bibitem[Oquab et~al.(2024)Oquab, Darcet, Moutakanni, Vo, Szafraniec, Khalidov,
  Fernandez, Haziza, Massa, El-Nouby, Assran, Ballas, Galuba, Howes, Huang, Li,
  Misra, Rabbat, Sharma, Synnaeve, Xu, Jegou, Mairal, Labatut, Joulin, and
  Bojanowski]{oquab2024dinov2}
Maxime Oquab, Timoth{\'e}e Darcet, Th{\'e}o Moutakanni, Huy Vo, Marc
  Szafraniec, Vasil Khalidov, Pierre Fernandez, Daniel Haziza, Francisco Massa,
  Alaaeldin El-Nouby, Mahmoud Assran, Nicolas Ballas, Wojciech Galuba, Russell
  Howes, Po-Yao Huang, Shang-Wen Li, Ishan Misra, Michael Rabbat, Vasu Sharma,
  Gabriel Synnaeve, Hu~Xu, Herv{\'e} Jegou, Julien Mairal, Patrick Labatut,
  Armand Joulin, and Piotr Bojanowski.
\newblock Dinov2: Learning robust visual features without supervision.
\newblock \emph{Transactions on Machine Learning Research (TMLR)}, 2024.

\bibitem[Pacaud et~al.(2025)Pacaud, Garcia, Chen, and
  Schmid]{pacaud2025failure}
Paul Pacaud, Ricardo Garcia, Shizhe Chen, and Cordelia Schmid.
\newblock Scaling cross-environment failure reasoning data for vision-language
  robotic manipulation.
\newblock \emph{arXiv preprint arXiv:2512.01946}, 2025.

\bibitem[Pumacay et~al.(2024)Pumacay, Singh, Duan, Krishna, Thomason, and
  Fox]{pumacay2024colosseum}
Wilbert Pumacay, Ishika Singh, Jiafei Duan, Ranjay Krishna, Jesse Thomason, and
  Dieter Fox.
\newblock {THE COLOSSEUM}: A benchmark for evaluating generalization for
  robotic manipulation.
\newblock In \emph{Robotics: Science and Systems (RSS)}, 2024.

\bibitem[Qiu et~al.(2026)Qiu, Chen, Liao, Wang, Wang, Luo, Zhao, Chen, Chen,
  Li, Gao, Yan, Liu, Yao, and Ren]{qiu2026gesim2}
Boxiang Qiu, Liliang Chen, Yue Liao, Nan Wang, Lintao Wang, Jiayi Luo, Wenzhi
  Zhao, Shengcong Chen, Di~Chen, Ye~Li, Chen Gao, Shuicheng Yan, Si~Liu,
  Maoqing Yao, and Guanghui Ren.
\newblock {GE-Sim} 2.0: A roadmap towards comprehensive closed-loop video world
  simulators for robotic manipulation.
\newblock \emph{arXiv preprint arXiv:2605.27491}, 2026.

\bibitem[Rocamonde et~al.(2024)Rocamonde, Montesinos, Nava, Perez, and
  Lindner]{rocamonde2024vlmrm}
Juan Rocamonde, Victoriano Montesinos, Elvis Nava, Ethan Perez, and David
  Lindner.
\newblock Vision-language models are zero-shot reward models for reinforcement
  learning.
\newblock In \emph{International Conference on Learning Representations
  (ICLR)}, 2024.

\bibitem[Rodriguez et~al.(2021)Rodriguez, Barrow, Hoyle, Lalor, Jia, and
  Boyd-Graber]{rodriguez2021evaluation}
Pedro Rodriguez, Joe Barrow, Alexander~Miserlis Hoyle, John~P. Lalor, Robin
  Jia, and Jordan Boyd-Graber.
\newblock Evaluation examples are not equally informative: How should that
  change {NLP} leaderboards?
\newblock In \emph{Proceedings of the 59th Annual Meeting of the Association
  for Computational Linguistics (ACL)}, 2021.

\bibitem[Singh et~al.(2019)Singh, Yang, Hartikainen, Finn, and
  Levine]{singh2019endtoend}
Avi Singh, Larry Yang, Kristian Hartikainen, Chelsea Finn, and Sergey Levine.
\newblock End-to-end robotic reinforcement learning without reward engineering.
\newblock In \emph{Robotics: Science and Systems (RSS)}, 2019.

\bibitem[Skalse et~al.(2022)Skalse, Howe, Krasheninnikov, and
  Krueger]{skalse2022defining}
Joar Skalse, Nikolaus H.~R. Howe, Dmitrii Krasheninnikov, and David Krueger.
\newblock Defining and characterizing reward gaming.
\newblock In \emph{Advances in Neural Information Processing Systems
  (NeurIPS)}, 2022.

\bibitem[Sontakke et~al.(2023)Sontakke, Zhang, Arnold, Pertsch, B{\i}y{\i}k,
  Sadigh, Finn, and Itti]{sontakke2023roboclip}
Sumedh~A Sontakke, Jesse Zhang, S{\'e}bastien M.~R. Arnold, Karl Pertsch, Erdem
  B{\i}y{\i}k, Dorsa Sadigh, Chelsea Finn, and Laurent Itti.
\newblock Roboclip: One demonstration is enough to learn robot policies.
\newblock In \emph{Advances in Neural Information Processing Systems
  (NeurIPS)}, 2023.

\bibitem[Stiennon et~al.(2020)Stiennon, Ouyang, Wu, Ziegler, Lowe, Voss,
  Radford, Amodei, and Christiano]{stiennon2020learning}
Nisan Stiennon, Long Ouyang, Jeff Wu, Daniel~M. Ziegler, Ryan Lowe, Chelsea
  Voss, Alec Radford, Dario Amodei, and Paul Christiano.
\newblock Learning to summarize from human feedback.
\newblock In \emph{Advances in Neural Information Processing Systems
  (NeurIPS)}, 2020.

\bibitem[Sudhakar et~al.(2026)Sudhakar, Liang, Rammohan, Tokmakov, Zemel, and
  Vondrick]{sudhakar2026robotcritics}
Sruthi Sudhakar, Junbang Liang, Sreehari Rammohan, Pavel Tokmakov, Richard
  Zemel, and Carl Vondrick.
\newblock Robot critics that sweat the small stuff.
\newblock \emph{arXiv preprint arXiv:2606.21572}, 2026.

\bibitem[Tan et~al.(2025)Tan, Chen, Xu, Wang, Ji, Chi, Lyu, Zhao, Chen, Co,
  Xie, Yao, Wang, Wang, and Zhang]{tan2025robodopamine}
Huajie Tan, Sixiang Chen, Yijie Xu, Zixiao Wang, Yuheng Ji, Cheng Chi, Yaoxu
  Lyu, Zhongxia Zhao, Xiansheng Chen, Peterson Co, Shaoxuan Xie, Guocai Yao,
  Pengwei Wang, Zhongyuan Wang, and Shanghang Zhang.
\newblock Robo-dopamine: General process reward modeling for high-precision
  robotic manipulation.
\newblock \emph{arXiv preprint arXiv:2512.23703}, 2025.

\bibitem[Tian et~al.(2026)Tian, Wu, and Bajcsy]{tian2026position}
Ran Tian, Yilin Wu, and Andrea Bajcsy.
\newblock Position: Good embodied reward models need bad behavior data.
\newblock \emph{arXiv preprint arXiv:2606.01036}, 2026.

\bibitem[Wang et~al.(2024)Wang, Sun, Zhang, Xian, Biyik, Held, and
  Erickson]{wang2024rlvlmf}
Yufei Wang, Zhanyi Sun, Jesse Zhang, Zhou Xian, Erdem Biyik, David Held, and
  Zackory Erickson.
\newblock Rl-vlm-f: Reinforcement learning from vision language foundation
  model feedback.
\newblock In \emph{International Conference on Machine Learning (ICML)}, 2024.

\bibitem[Wen et~al.(2025)Wen, Lou, Lu, Lin, Yu, Lu, He, Han, Zhang, and
  Sun]{wen2025rethinking}
Xueru Wen, Jie Lou, Yaojie Lu, Hongyu Lin, Xing Yu, Xinyu Lu, Ben He, Xianpei
  Han, Debing Zhang, and Le~Sun.
\newblock Rethinking reward model evaluation: Are we barking up the wrong tree?
\newblock In \emph{International Conference on Learning Representations
  (ICLR)}, 2025.

\bibitem[Wu et~al.(2025)Wu, Yasunaga, Cohen, Kim, Celikyilmaz, and
  Ghazvininejad]{wu2025rewordbench}
Zhaofeng Wu, Michihiro Yasunaga, Andrew Cohen, Yoon Kim, Asli Celikyilmaz, and
  Marjan Ghazvininejad.
\newblock re{W}ord{B}ench: Benchmarking and improving the robustness of reward
  models with transformed inputs.
\newblock In \emph{Proceedings of the Conference on Empirical Methods in
  Natural Language Processing (EMNLP)}, 2025.

\bibitem[Xia et~al.(2026)Xia, Shi, Mu, Ji, Ma, Zhou, Chen, Liu, Cao, and
  Zhai]{xia2026roboprocessbench}
Dayu Xia, Yue Shi, Yao Mu, Huiting Ji, Chaofan Ma, Yingjie Zhou, Hua Chen, Yang
  Liu, Jiezhang Cao, and Guangtao Zhai.
\newblock Roboprocessbench: Benchmarking process-aware understanding in
  vision-language robotic manipulation.
\newblock \emph{arXiv preprint arXiv:2606.13040}, 2026.

\bibitem[Zakharov \& Whiteson(2025)Zakharov and
  Whiteson]{zakharov2025goalladder}
Alexey Zakharov and Shimon Whiteson.
\newblock {GoalLadder}: Incremental goal discovery with vision-language models.
\newblock In \emph{Advances in Neural Information Processing Systems
  (NeurIPS)}, 2025.

\bibitem[Zhai et~al.(2023)Zhai, Mustafa, Kolesnikov, and Beyer]{zhai2023siglip}
Xiaohua Zhai, Basil Mustafa, Alexander Kolesnikov, and Lucas Beyer.
\newblock Sigmoid loss for language image pre-training.
\newblock In \emph{IEEE/CVF International Conference on Computer Vision
  (ICCV)}, 2023.

\bibitem[Zhang et~al.(2026)Zhang, Wu, Lu, Liu, Zhang, Yin, Qian, Yang, Pan, Ye,
  and Liu]{zhang2026prmsurvey}
Jianshu Zhang, Keliang Wu, Haoran Lu, Anbang Liu, Ce~Zhang, Weijie Yin,
  Chengxuan Qian, Xiyuan Yang, Zhenyu Pan, Guo Ye, and Han Liu.
\newblock Progress reward modeling for robotic learning: A comprehensive
  survey.
\newblock \emph{arXiv preprint arXiv:2607.21655}, 2026.

\end{thebibliography}
